\documentclass{article} % For LaTeX2e
\usepackage{iclr2027_conference,times}

\usepackage{amsmath,amsfonts,bm}

\def\eqref#1{equation~\ref{#1}}
\def\Eqref#1{Equation~\ref{#1}}
\def\ceil#1{\lceil #1 \rceil}

\def\1{\bm{1}}

\def\rz{{\textnormal{z}}}

\def\rve{{\mathbf{e}}}

\def\rvh{{\mathbf{h}}}
\def\rvu{{\mathbf{i}}}

\def\rvn{{\mathbf{n}}}

\def\rvr{{\mathbf{r}}}

\def\rvu{{\mathbf{u}}}

\def\rvw{{\mathbf{w}}}
\def\rvx{{\mathbf{x}}}
\def\rvy{{\mathbf{y}}}
\def\rvz{{\mathbf{z}}}

\DeclareMathAlphabet{\mathsfit}{\encodingdefault}{\sfdefault}{m}{sl}
\SetMathAlphabet{\mathsfit}{bold}{\encodingdefault}{\sfdefault}{bx}{n}

\def\gD{{\mathcal{D}}}

\def\gF{{\mathcal{F}}}
\def\gG{{\mathcal{G}}}

\def\gL{{\mathcal{L}}}

\def\gN{{\mathcal{N}}}

\def\gP{{\mathcal{P}}}

\def\gT{{\mathcal{T}}}

\def\sR{{\mathbb{R}}}

\newcommand{\E}{\mathbb{E}}

\newcommand{\KL}{D_{\mathrm{KL}}}

\newcommand{\Cov}{\mathrm{Cov}}
\newcommand{\normmax}{L^\infty}

\DeclareMathOperator{\Tr}{Tr}

\usepackage{amsthm}
\newtheorem{theorem}{Theorem}
\newtheorem{lemma}{Lemma}[section]

\usepackage{algorithm}
\usepackage{algpseudocode}

\usepackage{hyperref}
\usepackage{url, booktabs, graphicx, multirow}
\usepackage{wrapfig}
\usepackage{placeins}
\newcommand{\norm}[1]{\left \lVert #1 \right \rVert}

\definecolor{darkgreen}{rgb}{0.0, 0.6, 0.0}

\title{Generative Auto Encoders via Picard \\ Iterated Wasserstein Gradient Flows}

\author{Sai Sanjay Narayanan$^{1,3}$\thanks{Work done while at Google DeepMind.} , \quad Gautham Govind Anil$^{2,3}$\footnotemark[1] , \quad Karthikeya Polisetty$^{3}$, \\
\textbf{Dheeraj Nagaraj$^{3}$, \quad Sanjay Shakkottai$^{1}$, \quad Karthikeyan Shanmugam$^{3}$ }\\[0.4em]
  $^{1}$ The University of Texas at Austin \\ 
  $^{2}$ University of California, Berkeley \\ 
  $^{3}$ Google DeepMind\\ [0.4em]
  \texttt{\{saisanjay, sanjay.shakkottai\}@utexas.edu, gauthamga@berkeley.edu}\\
  \texttt{\{pkarthikeya, dheerajnagaraj, karthikeyanvs\}@google.com}}

\iclrfinalcopy 
\begin{document}
% Keep main-text sections out of the (appendix-only) table of contents.
\addtocontents{toc}{\protect\setcounter{tocdepth}{0}}

\maketitle
\lhead{}
\renewcommand{\headrulewidth}{0pt}

\begin{abstract}

Variational Auto-Encoders are trained to reconstruct inputs accurately from latents and to match the latent distribution to a desired prior (typically standard Gaussian). Due to the tradeoff between reconstruction and prior regularization in ELBO-based training, the latent distribution is far from the desired prior, which can result in poor generative quality. Motivated by the problem of shaping a latent distribution to the Gaussian, we introduce the smoothed KL divergence, a geodesically non-convex functional on the space of probability distributions and consider its Wasserstein Gradient Flow (WGF). This WGF requires only the score function of the smoothed distribution and is easily learned via denoising score matching. We prove that it converges to the target distribution (Gaussian) via a Lyapunov decay argument, bypassing Polyak-{\L}ojasiewicz type conditions usually used in this context. We apply the smoothed KL WGF to derive a novel generative modeling algorithm based on autoencoders, called PC-VAE (Picard-Corrected VAE). Our algorithm introduces a time-parameterized neural network in the latent space to represent trajectories, and during training we iteratively update the entire family of trajectories using Picard iteration, to align them with the WGF. Simultaneously, we adapt the decoder to reconstruct from the end-points of the trajectories using autoencoder reconstruction losses. Once trained, generation requires only a single decoder evaluation on a Gaussian sample. We show theoretical guarantees for convergence of the WGF to Gaussian and convergence of the Picard iterates to the WGF solution, under mild assumptions on the initial latent distribution. We also provide a theoretical guarantee for the robustness of Picard iteration to approximation errors. We empirically establish the efficacy of our method on the unconditional datasets CelebA-HQ, LSUN Church and LSUN Bedroom.

\end{abstract}

\section{Introduction}

Variational Auto-Encoders (VAE) constitute a class of latent generative models \citep{kingma2014autoencoding}. While a regular auto-encoder is only trained to reconstruct accurately (with little to no control over the encoded latent distribution), VAEs are trained to additionally match the latent distribution to a desired prior (e.g., standard Gaussian). This is done by maximizing the Evidence Lower Bound (ELBO) objective, which consists of two terms: a reconstruction term, and a KL regularizer. Once trained, VAEs can be used as generative models by first sampling from the desired latent prior, and then passing it through the decoder.

VAEs, however, face a fundamental issue when maximizing the ELBO objective, which is a lower bound to the actual log-likelihood. The reconstruction loss tends to favour the latent representations being pushed farther apart (to retain as much information about the input as possible), while the KL regularizer tries to bring them closer to match the desired prior. This tension leads to a mismatch between the encoded latent distribution and the desired prior \citep{10.1609/aaai.v33i01.33015885}, which can result in sub-optimal generation quality. Several approaches have been explored in literature to  address this problem. Some prominent approaches include using different regularizers and different weights for the loss terms \citep{tolstikhin2018wasserstein,kolouri2018sliced,makhzani2015adversarial,higgins2017betavae}, using hierarchical VAEs to increase the expressivity of the desired prior and the approximate posterior \citep{NEURIPS2020_e3b21256, child2021very}, or using vector-quantized autoencoders which learn a discrete set of code vectors in the latent space, followed by fitting an autoregressive prior on the latents \citep{3295222.3295378, 9578911, NEURIPS2019_5f8e2fa1}. Despite these successes, the fundamental issue of mismatch between the trained latent distribution and the desired prior still remains.
We instead take an alternate approach by asking the following question: 

\fbox{\parbox{\dimexpr\textwidth-2\fboxsep-2\fboxrule\relax}{Starting from a pre-trained VAE, can we develop a flow-based corrector that transforms the latent distribution into the desired prior (i.e., standard Gaussian)?}}

We address this question by presenting a new approach for learning flows to transform the initial distribution of the VAE into the standard Gaussian, based on {\em Wasserstein gradient flows} (WGF) \citep{santambrogio_euclidean_2017}.
{
Briefly, the WGF framework allows us to construct ODE flows such that a chosen discrepancy (e.g., KL divergence, Sinkhorn divergence) between the marginal distribution at time $t$ and a reference distribution provably decreases with $t$, i.e., the distribution becomes ``closer" to the reference distribution. In our application, the reference distribution is the standard Gaussian, the initial distribution is the latent distribution of the pre-trained VAE, and our chosen discrepancy is the {\em smoothed KL divergence} functional. Our goal is to have a time-parameterized neural network learn the solution of the WGF with respect to the chosen functional.}
Our technical novelty lies in the mechanism used to learn this flow: 

a) {Firstly, }our chosen Wasserstein gradient flow has the advantage that it requires only the score function of the smoothed distribution, instead of the exact score function. The former can be directly learned via the standard Denoising Score Matching (DSM)  (\cite{vincent2011connection}) which underlies standard diffusion-model training (\cite{song2020score}). The latter requires more involved algorithms such as Implicit Score Matching (ISM) or its variants (\cite{hyvarinen2005estimation, song2020sliced}), which are not used due to their complexity.

b) Instead of viewing the flow as a time-dynamic (i.e., iterating over time steps along the flow trajectory to learn the flow), we shift perspectives and view the iteration in {\em trajectory space}. {Unlike traditional numerical ODE solving schemes (such as Euler method) which construct ODE solutions sequentially through discretized time steps, we employ {\em Picard iteration}, which iteratively updates the entire trajectory based on the previous trajectory, i.e., it does fixed point iteration in trajectory space.}
The trajectories are represented by a time-dependent neural network, and after sufficiently many iterations the trajectory provably converges to the constructed WGF flow. Furthermore, standard Picard iteration can result in unstable trajectories over long time horizons, which motivates us to instead develop a more stable {\em semi-implicit} iteration in which the linear term of the velocity field is evaluated at the updated trajectory rather than the previous iterate. Importantly, our approach comes with theoretical guarantees for both convergence of the WGF flow to the desired prior, and convergence of the Picard iterates to the WGF flow, making it a principled VAE corrector algorithm.

While the latent distribution of the VAE is transported toward a Gaussian, we simultaneously adapt the decoder to the end-points of the learned trajectories. This enables us to use the resulting auto-encoder as a one-step generative model, where inference simply consists of applying the adapted decoder on a sampled Gaussian noise. 

Our specific contributions are as follows. 

    \textbf{(1)} We introduce our algorithm PC-VAE (Picard Corrected VAE), which learns the WGF of a smoothed KL functional by iteratively refining trajectories using semi-implicit Picard iteration (Section~\ref{sec:gae-using-picard-iteration}).
    
    \textbf{(2)} We prove that the smoothed KL functional decays as $O(1/t)$ along its WGF (establishing the convergence of the WGF to $\mathcal{N}(0, \mathbf{I})$ in $W_2$), when the initial distribution has a finite KL divergence with respect to standard Gaussian (Theorem~\ref{thm:convergence_to_gaussian}). Our approach constructs the right Lyapunov functional which avoids the need to obtain a Polyak-{\L}ojasiewicz (PL) inequality for the smoothed KL functional.
    
    \textbf{(3)} We prove strong guarantees for the uniform convergence of the semi-implicit Picard iterates in $L^2$ to the WGF solution on every finite time interval (Theorem~\ref{thm:picard_convergence}): we show exponential decay in error for a large class of initial distributions requiring only bounded second moments (without needing an LSI or Poincar\'e-type assumption on the data distribution). Additionally, we prove that semi-implicit Picard iteration is robust to errors in score estimation and trajectory fitting (Theorem~\ref{thm:robustness}).
    
    \textbf{(4)} We evaluate our method on CelebA-HQ, LSUN Church and LSUN Bedroom datasets, and we demonstrate improved generation quality over the pretrained VAE and competitive performance relative to established baselines, while retaining reconstruction capability. \\

\section{Related Work}

\textbf{Generative Models.} Variational autoencoders (VAE) \citep{kingma2014autoencoding} and Generative Adversarial Networks (GAN) \citep{goodfellow2014generative} are among the earliest milestones in deep generative modeling frameworks, which demonstrated the potential for neural networks to generate data. Since then, diffusion models \citep{jonathan2020ddpm, song2020score} and flow matching \mbox{\citep{lipman2023flow}} established themselves as the dominant paradigms; these methods learn a multi-step mapping from noise to data using the framework of stochastic/ordinary differential equations. More recently, few/single-step generative models have garnered interest, including consistency models \citep{3618408.3619743}, and drifting models \citep{deng2026generativemodelingdrifting}. Our work revisits the VAE: rather than introducing a new model family, we aim to correct the mismatch between the VAE latent distribution and the desired prior, thereby improving the generative capabilities of the VAE.

\textbf{Wasserstein gradient flows.} Wasserstein gradient flows (WGF) provide a principled framework for constructing ODEs which converge to a target distribution, by performing gradient descent on an energy functional in probability space \citep{ambrosio2005gradient}. Recent work has connected drifting models to this framework and explored WGF-based one-step generative modeling \citep{gretton2026wassersteingradientflowinterpretation, han2026onestepgenerativemodelingwasserstein}. Our method also uses WGF to transport a pre-trained VAE's latent distribution toward a standard Gaussian, however the main difference is that we learn this flow by iterating in {\em trajectory space} (i.e., we iteratively refine the entire trajectories using Picard iteration), whereas the aforementioned approaches learn the flow by iterating over time steps.

For a detailed comparison with related works, we refer to Appendix~\ref{app:extended-related-works}.

\section{Background and Motivation}
\label{sec:background}
In this section, we give a brief background on Wasserstein gradient flows \citep{ambrosio2005gradient} and Picard's iteration. We then motivate our algorithmic approach based on semi-implicit Picard iteration. A more detailed exposition is present in Appendix~\ref{app:extended-background} and the references contained therein.

Wasserstein gradient flows (WGF) are our primary tool for constructing ODEs which converge to a desired distribution. Let $\gP_2(\sR^d)$ denote the space of probability distributions on $\sR^d $ with finite second moments, and let $\gF : \gP_2 (\sR^d) \rightarrow  \sR$ be a functional on this space. Then, {assuming $\gF$ satisfies standard regularity conditions~\citep{ambrosio2005gradient},} the Wasserstein gradient flow (WGF) with respect to $\gF$ corresponds to the ODE
\begin{align}
    \frac{ d \rvx_t}{dt} = - \nabla_x \frac{\delta \gF}{\delta p_t} (\rvx_t, p_t), \qquad p_t := p_{\rvx_t} = {\rm Law}(\rvx_t).
\end{align}
We note that the velocity field depends on the current \emph{density} $p_t$ (in addition to the \emph{state} $\rvx_t$); such an ODE is called a mean field ODE. Under mild regularity conditions, $\gF(p_t)$ is non-increasing along the WGF. Thus, one recipe to construct a flow whose target is some desired prior $q $ (e.g., standard Gaussian) is to consider the WGF with respect to an appropriate functional $\gF$ which is minimized at $q$, and showing that $\gF(p_t) \rightarrow \gF(q)$ and thus $p_t \to q$.

Once we have an appropriate ODE as defined above, the next step is to solve it on an interval of interest. Picard's iteration solves the ODE by starting from an initial trajectory and then recursively updating the entire trajectory until convergence. For the mean field ODE $ \dot{\rvx_t} = b(t, \rvx_t, p_{\rvx_t})$ with initial condition $\rvx_0 \sim p_0$, Picard's iteration is defined by the recursion $ \frac{d\rvx^{n+1}_t}{dt} = b(t, \rvx^n_t, p_{\rvx^n_t})$, or equivalently in integral form
\begin{align}
\rvx_t^{n+1} = \rvx_0 + \int_0^t b(s,\rvx_s^{n},p_{\rvx^n_s})ds.
\end{align}
Picard's iteration can thus be viewed as a fixed point iteration in trajectory space, where the fixed point trajectory is the solution to the ODE. Note that unlike regular Picard iteration for a standard ODE, here both the state and density arguments on the RHS come from the previous iterate $\rvx^n_t$; this can be viewed as Picard iteration in probability space. Under suitable Lipschitz and regularity conditions, the iterates $\rvx^n$ converge to a fixed point trajectory satisfying the ODE.

If the velocity field has a contractive linear component (i.e., $b(t,x,\mu) = -kx - v(t,x,\mu)$ where $k > 0$), we can also define \emph{semi-implicit} Picard iteration by the recursion $\frac{d\rvx^{n+1}_t}{dt} = - k \rvx^{n+1}_t - v(t, \rvx^n_t, p_{\rvx^n_t})$,
i.e., the linear component is evaluated on the current trajectory $\rvx^{n+1}_t$ instead of $\rvx^n_t$. In integral form (using integrating factor), the iteration is given by
\begin{align}
    \rvx^{n+1}_t = e^{-kt} \rvx_0 - \int_0^t e^{k(s-t)} v(s, \rvx^n_s, p_{\rvx^n_s}) ds.
    \label{eq:semi-implicit-picard-background-integral-form}
\end{align}

\noindent \textbf{Stability of semi-implicit Picard iteration:} When analyzing error propagation using semi-implicit Picard iteration (see Appendix~\ref{app:semi-implicit-subsection} for details), we find that the $e^{k(s-t)}$ term exponentially down-weights the errors arising from portions of the previous trajectory that are not very close to the current time $t$, which leads to better finite-iteration stability compared to standard Picard iteration. Furthermore, in Appendix~\ref{app:semi-implicit-subsection} we also illustrate an example using the WGF of the unsmoothed KL functional, where standard Picard iterates diverge while the semi-implicit Picard iterates converge uniformly on finite time intervals. Since the WGF flow that we are interested in (defined in the next section) contains a linear contractive term, we will henceforth only use semi-implicit Picard iteration for the rest of the paper.

\section{Picard-Corrected VAE (PC-VAE)}
\label{sec:gae-using-picard-iteration}
In this section we provide an outline of the PC-VAE algorithm, followed by the mathematical description required to discuss the algorithm in detail.
\subsection{Algorithm Outline}
\label{sec:algorithm-outline}
Suppose we have a pre-trained autoencoder with encoder $E$ and decoder $D$, and let $p_0$ denote the distribution of the encoded latent $\rvx_0 = E(\rvu_0), \rvu_0 \sim p_{\rm data} $. If we wish to use the autoencoder as a generative model by applying the decoder to a latent $\rvz \sim \gN(0, \mathbf{I})$, then we face a fundamental issue: the decoder is only adapted to the latent distribution $p_0$, which may not be exactly Gaussian. Due to this mismatch, Gaussian samples $\rvz$ can fall in regions of the latent space where the decoder is poorly adapted, resulting in poor generation quality. Therefore, our objective is to adapt the original decoder $D$ into a new decoder $D_\omega$ that can reconstruct data from Gaussian latents. 

To achieve this, our algorithm learns a pair $(\Psi, D_\omega)$, where $\Psi : \sR^d \times [0,T] \rightarrow \sR^d $ is a trajectory map whose starting point is the initial latent $\Psi(\rvx_0, 0) = \rvx_0$ and whose end-point $\Psi(\rvx_0, T) = \widetilde\rvz$, where $\widetilde\rvz$ is close to Gaussian (formal guarantee of closeness as a function of $T$ is present in Theorem~\ref{thm:convergence_to_gaussian}), and $D_\omega$ is the adapted decoder which is trained to reconstruct from the end-point $\widetilde\rvz$ instead of $\rvx_0$. The trajectory map $\Psi$ that we aim to learn is chosen to be an appropriate ODE flow. However, unlike diffusion/score-based approaches which learn the velocity field of the flow, we learn the entire flow trajectories using Picard iteration. Table~\ref{tab:flow-matching-vs-picard} summarizes the key differences between our approach and conventional score-based approaches. In the next section, we develop the mathematical formulation required to describe our algorithm, following which we discuss the algorithm in detail.

\begin{table}[t]
\caption{Conventional score-based approaches vs Picard-iterated Wasserstein Gradient Flow.
}
\label{tab:flow-matching-vs-picard}
\centering
\small
\renewcommand{\arraystretch}{1.15}
\begin{tabular}{@{}p{0.48\linewidth}p{0.48\linewidth}@{}}
\toprule
\textbf{Conventional score-based approaches}
&
\textbf{Our approach: Picard-iterated WGF}
\\
\midrule

\textbf{Learned output.}
A time-dependent score field $s_\phi(y,t) \in \sR^d$, affinely related to the velocity field of the flow.
&
\textbf{Learned output.}
A trajectory map $\Psi_\theta: \sR^d \times [0,T] \rightarrow \sR^d$ representing the
entire family of WGF trajectories, together with an adapted
decoder $D_\omega$.
\\
\midrule

\textbf{Training procedure.}
Learn the score using denoising score matching:
\[
    \min_\phi\;
    \E\!\left[
        \lambda(t)
        \left\|
            s_\phi(\rvx_t,t)+\frac{\rvz}{\sigma_t}
        \right\|^2
    \right],
\]
where $\rvx_t=\alpha_t \rvx_0+\sigma_t\rvz$,
$\rvx_0 \sim p_{\rm data}$, $\rvz\sim\gN(0, \mathbf{I})$ is independent of $\rvx_0$,
$t\sim{\rm Unif}[0,T]$, and $\lambda(t)>0$.
The noise schedule $(\alpha_t,\sigma_t)$ is prescribed.
&
\textbf{Training procedure.}
Alternating three phase procedure
(details in Algorithm~\ref{alg:gae-picard}):

\smallskip
\textbf{1. Vector field estimation.}
Freeze current trajectory map $ \Psi_\theta$ and learn the vector field required for the trajectory update phase.

\smallskip
\textbf{2. Trajectory update.}
Update $\Psi_\theta$ using the semi-implicit Picard
update equation based on the learned vector field.

\smallskip
\textbf{3. Decoder Update.} Adapt the decoder $D_\omega$ to reconstruct from terminal latents $\Psi_\theta (\rvx_0, T)$.
\\
\midrule

\textbf{Inference procedure.}
Discretize the time interval into many time steps; sample Gaussian noise and update the flow along the time steps using the learned velocity field.
&
\textbf{Inference procedure.}
Sample $\rvz\sim\gN(0, \mathbf{I})$ and generate image $\widehat{\rvu}=D_\omega(\rvz)$.
Generation requires only one decoder evaluation.
Neither the learned vector field nor the trajectory map
is evaluated (i.e., a distillation-like procedure).
\\
\bottomrule
\end{tabular}

\end{table}

\subsection{Mathematical Formulation}
\label{sec:mathematical-formulation}
We now mathematically formulate the ODE whose solution supplies the trajectory map $\Psi$ to be learned by our algorithm. The ODE solution must satisfy the property that its target distribution is the standard Gaussian $q = \gN(0, \mathbf{I})$. Following the WGF framework introduced in Section~\ref{sec:background}, we thus seek an appropriate functional whose minimizer is $q$, and we design the ODE to be the WGF of that functional. A natural choice is the KL divergence functional $\gG(p) = \KL(p \| q)$, whose WGF is given by (see Appendix~\ref{app:extended-background} for derivation)
\begin{align}
    \frac{d \rvx_t}{dt} = -\nabla \log \frac{p_t (\rvx_t)}{q(\rvx_t)} = -\rvx_t - \nabla \log p_t (\rvx_t), \qquad p_t := p_{\rvx_t}.
\end{align}
The marginals $p_t$ evolved by the above WGF coincide with that of the Ornstein-Uhlenbeck (OU) process $d\rvx_t = - \rvx_t dt + \sqrt{2} \cdot d\rvw_t$, where $\rvw_t$ denotes the standard Brownian motion (see Appendix~\ref{app:extended-background} for details), for which convergence is well understood using the Gaussian Log-Sobolev inequality (specifically, $p_t \rightarrow q$ exponentially fast in KL). Despite its nice convergence properties, learning the above WGF using Picard's iteration requires the unsmoothed score $\nabla \log p_{\rvx^n_t}$ (where $\rvx^n_t$ refers to the current trajectory) during each iteration, which may be difficult to learn. 

We instead consider the \emph{smoothed} KL functional, $\gF(p) = \KL(p_{\epsilon} \| q) $, where $\epsilon \in (0,1)$ is the smoothing parameter, and $p_\epsilon$ denotes the law of $a \rvx + \sigma \rvz$ where $\rvx \sim p, \rvz \sim q$ are independent, $a := 1-\epsilon$ and $a^2 + \sigma^2 = 1$. Since $q_{\epsilon} = q$ and Gaussian smoothing is injective, $\gF(p)$ is indeed minimized at $p=q$. The corresponding WGF (derived in Appendix~\ref{app:first_derivation}) is given by
\begin{align}
    \label{wgf_ode}
    \frac{d \rvx_t}{dt} = -\nabla \frac{\delta \gF}{\delta p_t}(\rvx_t) = -a^2 \rvx_t - a \cdot \E_{\rvz \sim q} [\nabla \log p_{t,\epsilon}( a\rvx_t + \sigma \rvz ) ], \qquad p_t := p_{\rvx_t},
\end{align}
and its corresponding semi-implicit Picard update is given by
\begin{align}
    \frac{d \rvx^{n+1}_t}{dt} = - a^2 \rvx^{n+1}_t - a \E_{\rvz \sim q} [\nabla \log p_{\rvx^n_t, \epsilon}( a \rvx^n_t + \sigma \rvz ) ], \qquad \rvx^{n+1}_0 = \rvx_0.
    \label{eq:semi_implicit_picard_equation}
\end{align}
We note that the velocity field in \eqref{eq:semi_implicit_picard_equation} requires only the Gaussian smoothed score of the current distribution (i.e., $\nabla \log p_{\rvx^n_t, \epsilon}$), which is the exact population minimizer of the Denoising Score Matching (DSM) objective \citep{vincent2011connection}, making it efficiently learnable using samples from the current trajectory distribution $p_{\rvx^n_t}$.

\subsection{Algorithm Details}
\label{sec:algorithm-details}
Using the mathematical formalism of the WGF and its semi-implicit Picard update defined above, we now discuss the complete training and inference procedure of our algorithm. At a high level, we parameterize the solution $\Psi$ of the chosen ODE using a time-dependent neural network $\Psi_\theta (\rvx_0, t)$, and training involves iteratively refining $\Psi_\theta$ based on semi-implicit Picard iteration. We explain each component in detail below.

\textbf{Trajectory Map Parameterization.} We parameterize trajectories by $\Psi_\theta(\rvx_0,t) = \rvx_0 + t \cdot F_\theta(\rvx_0,t)$ (where $F_\theta$ is a neural network), to ensure that the initial condition is always satisfied as $\Psi(\rvx_0,0) = \rvx_0$, and we initialize $F_\theta \equiv 0$ to represent the initial constant trajectory ($x^0_t = \rvx_0$).

\textbf{Phase 1: Vector Field estimation. } We freeze the current trajectory map $\Psi_\theta$, and train a score network $s_\phi(y,t)$ on the current trajectory $\rvx^n_t = \Psi_\theta(\rvx_0, t)$, using the denoising score matching (DSM) objective 
\begin{align}
    \gL_{\rm score}(\phi) = \E\left[\left\lVert
    s_\phi\big(a \Psi_\theta (\rvx_0, t) +\sigma\rvz,t\big)
    +\frac{\rvz}{\sigma}
    \right\rVert^2\right],
    \label{eq:dsm-loss}
\end{align}
where $\rvx_0\sim p_0$, $t\sim{\rm Unif}[0,T]$, and $\rvz \sim q$ independent of $\rvx_0$. The exact population minimizer of the above loss is $s_\phi(y,t) = \nabla \log p_{\rvx^n_t, \epsilon}(y)$, which is precisely the quantity we need for the semi-implicit Picard update (\eqref{eq:semi_implicit_picard_equation}). 

\textbf{Phase 2: Trajectory Map Update. } We first create a frozen copy $\widehat\theta \gets \theta$, so that $\Psi_{\widehat\theta} (\rvx_0,t)$ represents the current trajectory $\rvx^n_t$ throughout, and we freeze the score network $s_\phi$. Following \eqref{eq:semi_implicit_picard_equation}, we then update $\theta$ by minimizing
\begin{align}
\mathcal L_{\rm flow}(\theta) = \E_{\rvx_0, t, \rvz} \left [ \left \lVert \partial_t \Psi_\theta( \rvx_0, t) - \big( - a^2 \Psi_\theta (\rvx_0, t) - a s_\phi ( a \Psi_{\widehat{\theta}} (\rvx_0, t) + \sigma \rvz , t) \big)  \right \rVert^2 \right ].
\label{eq:flow-loss}
\end{align}
The partial derivative $\partial_t \Psi_\theta( \rvx_0, t) $ is computed efficiently using forward mode auto-differentiation. Since $s_\phi( a \Psi_{\widehat\theta}(\rvx_0,t) + \sigma \rvz, t)$ is an unbiased estimate of its expectation with respect to $\rvz$, minimizing the above loss will result in the correct semi-implicit Picard update.

\textbf{Phase 3: Decoder Update. } We update the decoder $D_\omega$ to reconstruct from the terminal time latents $\Psi_\theta(\rvx_0, T)$; this allows the decoder to adapt to the changing terminal latent distribution, while the original encoder remains fixed.

The three alternating phases are repeated until convergence. The algorithm outputs $(\Psi_\theta, D_\omega)$, where $\Psi_\theta$ represents the solution to the ODE, and $D_\omega$ is the adapted decoder which reconstructs from the end points $\Psi_\theta(\rvx_0,T)$. Algorithm~\ref{alg:gae-picard} summarizes the training procedure. For additional implementation details, we refer to Appendix~\ref{sec: implementation_details}.

\textbf{Inference. }Inference involves evaluating the decoder $D_\omega$ on a sampled noise $\rvz \sim \gN(0, \mathbf{I})$, i.e., it is a one-step generative process. In this sense, our algorithm has similarities with consistency distillation \citep{3618408.3619743}, where a pre-trained velocity field is used to supply numerical ODE steps between neighboring time points, and a consistency network learns to produce matching outputs at the resulting pair, thereby yielding a one-step generator. However a crucial difference is that our algorithm is {\em on-policy}: during each iteration we learn the vector field using samples from the current trajectory map, and this learned vector field is subsequently ``distilled" into the updated trajectory. We require neither a pre-trained flow teacher nor samples from the actual WGF. In fact, in Appendix~\ref{app:cant-distill-pretrained-flow-using-picard} we explain why distilling a pre-trained flow model using Picard's iteration may practically lead to unreliable training.  

\begin{algorithm}[htb!]
    \caption{Picard-Corrected Variational AutoEncoder (PC-VAE) Training Procedure}
    \label{alg:gae-picard}
    \begin{algorithmic}[1]
        \Require Pre-trained VAE with encoder $E$ (frozen) and decoder $D$ with trainable parameters $\omega$; $T > 0$ ; $\epsilon \in (0,1)$; iteration counts $N_{\rm picard}, N_1, N_2, N_3$.
        \State Initialize $\Psi_\theta(x,t)=x+t  F_\theta(x,t)$ with $F_\theta \equiv 0$, and score network $s_\phi(x,t)$.
        \For{$n=0,\ldots,N_{\rm Picard}-1$}
            \State Create a frozen copy $\widehat\theta\gets\theta$
            \For{$k=1,\ldots,N_1$}
                \Comment{\textbf{Phase 1: update the score network}}
                \State Sample a minibatch of images $ \rvu_0$, times $t\in[0,T]$, and $\rvz\sim\gN(0, \mathbf{I})$; set $\rvx_0 = E(\rvu_0)$.
                \State Update $\phi$ using $\gL_{\rm score}(\phi)$ in \eqref{eq:dsm-loss}.
            \EndFor
            \For{$k=1,\ldots,N_2$}
                \Comment{\textbf{Phase 2: update the trajectory}}
                \State Sample a minibatch of images $\rvu_0$, times $t\in[0,T]$, and $\rvz\sim\gN(0, \mathbf{I})$; set $\rvx_0 = E(\rvu_0)$.
                \State Update $\theta$ using $\gL_{\rm flow}(\theta)$ in \eqref{eq:flow-loss}.
            \EndFor
            \For{$k=1,\ldots,N_3$}
                \Comment{\textbf{Phase 3: adapt the decoder}}
                \State Sample a minibatch of images $ \rvu_0$; set $\rvx_0 = E(\rvu_0)$.
                \State Update $\omega$ by minimizing reconstruction losses on the terminal latents $\Psi_\theta (\rvx_0, T) $.
            \EndFor
        \EndFor

        \State \Return $(\Psi_\theta, D_\omega)$.
    \end{algorithmic}
\end{algorithm}

\section{Main Theoretical Results}

In this section, we establish theoretical guarantees for the dynamics underlying the PC-VAE algorithm.
Our first result (stated below and proved in Appendix~\ref{app:proof_of_conv_to_gaussian}) shows that not only does $\mathcal{F}(p_t)$ decrease along the WGF \eqref{wgf_ode}, but that it converges to zero.

\begin{theorem}
    \label{thm:convergence_to_gaussian}
    Let $\rvx_0 \sim p_0$ and consider the Wasserstein gradient flow with respect to $\gF$ (whose ODE is given in \eqref{wgf_ode}). We denote $p_t = p_{\rvx_t}$ to be the law of $\rvx_t$. Under the assumption $\KL(p_0 \| q) < \infty$, we have that $\gF(p_t) \leq \frac{\KL(p_0 \| q)}{2t}$, and hence $\gF(p_t) \rightarrow 0$ as $t \rightarrow \infty$. As a corollary, we have that $W_2 (p_t, q) \rightarrow 0 $ as $t \rightarrow \infty $.
\end{theorem}
\textbf{Proof Sketch of Theorem~\ref{thm:convergence_to_gaussian}:}
The standard approach to prove that $\gF(p_t) \rightarrow 0$ along the WGF is to obtain a PL inequality for the functional $\gF$ (i.e., $\E_{\rvx \sim p} \left [ \norm{\nabla_x \frac{\delta \gF}{\delta p}(\rvx) } ^2 \right ] \geq c \cdot \gF(p)$ for all $p$, for some constant $c > 0$), as this would immediately yield exponential convergence of $\gF(p_t) \leq e^{-ct} \gF(p_0) $. However, in Appendix~\ref{app:proof_of_conv_to_gaussian} we show that such a uniform constant $c > 0$ cannot exist for our smoothed KL functional $\gF$.

Instead, we use the unsmoothed KL divergence $\gG(p_t) := \KL(p_t \| q)$ as the Lyapunov functional to show that $\gF(p_t) \rightarrow 0$ along the WGF. Since the first variation of the KL functional is $\frac{\delta \gG}{\delta p} (x) = \log \frac{p(x)}{q(x)} $, we have $\frac{d}{dt} \gG(p_t) = \int  \log \frac{p_t (x)}{q(x)} \partial_t p_t(x) dx$, and $\partial_t p_t(x) = {\rm div}(p_t(x) \cdot \nabla \frac{\delta \gF}{\delta p_t}(x) )$ from the continuity equation. Upon further simplification using the divergence theorem and properties of the Ornstein–Uhlenbeck (OU) semigroup, we obtain $\frac{d}{dt} \gG(p_t) = - I( p_{t,\epsilon} \| q)$, where $I(p\|q)$ denotes the relative Fisher information between $p$ and $q$. Using the Gaussian log-Sobolev inequality, we then have $\frac{d}{dt} \gG(p_t) \leq - 2 \KL( p_{t,\epsilon} \| q) = -2 \gF(p_t)$, and hence $\gG(p_t) \leq \gG(p_0) - 2\int_0^t \gF(p_s)ds \leq \gG(p_0) - 2t \gF(p_t)$, as $\gF(p_t)$ is non-increasing along the WGF. Since $\gG(p_t) \geq 0$, we conclude that $ \gF(p_t) \leq \frac{\gG(p_0)}{2t}$.

Since $p_{t,\epsilon} \rightarrow q$ in KL, using Talagrand's $T_2$ inequality for the Gaussian measure, we have $p_{t,\epsilon} \rightarrow q$ in $W_2$, which implies that $p_t$ converges weakly to $q$, and the second moments of $p_t$ converge to that of $q$. Hence, $p_t \rightarrow q$ in $W_2$. \hfill $\qed$

Theorem~\ref{thm:convergence_to_gaussian} shows that the WGF ODE \eqref{wgf_ode} flows any distribution (under the stated assumption) to a standard Gaussian, making it a principled flow target for our VAE corrector algorithm. 

Our next result regarding the convergence of semi-implicit Picard's iteration is stated below (and proved in Appendix~\ref{app:improved-picard-convergence-proof}).

\begin{theorem}
    \label{thm:picard_convergence}
    Assume the initial condition $\rvx_0 \sim p_0$ has finite second moment (i.e., $ \E[\norm{ \rvx_0}^2] < \infty$). Let $\rvx^n_t$ denote the semi-implicit Picard iterates, and let $\rvx_t $ denote the fixed point trajectory (i.e., the solution to the Wasserstein gradient flow ODE \eqref{wgf_ode}). Then, for any $T > 0$ we have
    \begin{align}
        \E[ \sup_{0 \leq t \leq T} \norm{  \rvx^n_t - \rvx_t }^2]^{1/2} \leq  \frac{2\sigma}{(1 - \epsilon)} (0.5)^{n}  \text{ for all } n \geq 4eC^2T^2
    \end{align}
    where $C :=  \frac{2(1 - \epsilon)^2}{\sigma^2} \sqrt{2de}$, and consequently, 
    \begin{align}
        \E [ \sup_{t \in [0,T]} \| \rvx^n_t - \rvx_t \|^2 ] \rightarrow 0 \quad \text{as } n \rightarrow \infty,
    \end{align}
    i.e., the semi-implicit Picard iterates converge in $L^2$ to the fixed point trajectory.
\end{theorem}
\textbf{Proof Sketch of Theorem~\ref{thm:picard_convergence}:}
    Denoting $g(x,p) := \E_{\rvz \sim q} [\nabla \log p_{\epsilon} (ax + \sigma \rvz) ]$, the velocity field for the WGF flow is $b(t,x,p) = -a^2 x - a g(x,p) $. The first key step in the proof is to obtain a Lipschitz estimate for $g$, of the form
    \begin{align}
        \E\left[ \norm{g(\rvx, p_{\rvx}) - g(\widetilde\rvx, p_{\widetilde\rvx})}^r \right]^{1/r} \leq L_{r,u} \cdot \E\left[ \norm{\rvx - \widetilde\rvx}^u \right]^{1/u},
    \end{align}
    where $u > r \geq 2$; this is established in Lemma~\ref{lem:joint-estimate-using-higher-moment}.
    
    The next step is to show that the semi-implicit Picard iterates $\rvx^n_t$ converge uniformly in $L^2$ to a trajectory $\rvx_t$ on $[0,T]$, which we establish in Lemma~\ref{lem:picard-iterates-cauchy} as follows: the successive difference between the semi-implicit Picard iterates can be written (using the integral form) as
    \begin{align}
        \rvx^{n+1}_t - \rvx^n_t = -a \int_0^t e^{a^2(s-t)} \left( g(\rvx^n_s, p_{\rvx^n_s} ) - g(\rvx^{n-1}_s, p_{\rvx^{n-1}_s})\right) ds,
    \end{align}
    and hence by applying Minkowski's inequality for the $L^2$ norm, followed by applying the Lipschitz estimate (Lemma~\ref{lem:joint-estimate-using-higher-moment}) through a carefully constructed sequence of increasing moment exponents, we obtain $ \E[ \sup_{0 \leq t \leq T }\norm{\rvx^{n+1}_t - \rvx^n_t}^2 ]^{1/2} \leq O((CT)^n/\sqrt{n!} )$, which is summable in $n$, yielding that the iterates $\rvx^n_t$ are Cauchy in $L^2$, and hence converge to some trajectory $\rvx_t$. Finally, in Lemma~\ref{lem:fixed-point-satisfies-integral-equation} we show that the limiting trajectory $\rvx_t$ satisfies the WGF integral equation. \hfill $\qed$

Theorem~\ref{thm:picard_convergence} is our central result: if we are able to update the trajectories perfectly using Picard's iteration (\eqref{eq:semi_implicit_picard_equation}), then the trajectories will converge to the desired WGF. This leads to a provably correct VAE corrector algorithm based on Picard iteration. Theorem~\ref{thm:picard_convergence} also gives us an explicit rate of convergence, which is exponential decay once $n$ is greater than a certain threshold. Concretely, for a fixed $\epsilon$, if we allow for a uniform $L^2$ error of up to $\delta > 0$, then we would require $O( dT^2 + \log(1/\delta) + 1)$ semi-implicit Picard iterations.

Theorem~\ref{thm:picard_convergence} assumes that the semi-implicit Picard updates are perfect. In a practical implementation, each Picard iteration incurs errors from two sources: one from score estimation, and the other from imperfect trajectory updates. Thus, it is important to know if our algorithm is robust to these errors, and we address this in Theorem~\ref{thm:robustness} (proved in Appendix~\ref{app:robustness_result}).

\textbf{Additional notation and assumptions for Theorem~\ref{thm:robustness}.} Denote $g(x,p) := \E_{\rvz \sim q} [\nabla \log p_{\epsilon} (ax + \sigma \rvz) ]$, and let $\widehat\rvx^n_t$ denote the ``imperfect" semi-implicit Picard trajectories (with corresponding laws $\widehat{p}^n_t$), which are (almost surely) absolutely continuous on $[0,T]$ and satisfy
    \begin{itemize}
    \item $\widehat\rvx^n_0 = \rvx_0$ for all $n$ (i.e., initial condition is $\rvx_0$),
    \item $\widehat\rvx^0_t = \rvx_0$ for all $t \in [0,T]$ (i.e., the initial trajectory is the constant trajectory $\rvx_0$),
    \item $\int_0^T \frac{1}{T} \cdot \E[ \norm{\rvr^n_s}^2] ds \leq \eta^2$, where the residual $\rvr^n_t$ is defined for (almost) every $t \in [0,T]$ as
    \begin{align}
        \rvr^n_t := \frac{d}{dt}\widehat\rvx^n_t - (-a^2 \widehat\rvx^n_t - a \cdot g(\widehat\rvx^{n-1}_t, p_{\widehat\rvx^{n-1}_t}) ) , \quad \forall n\geq 1,
    \end{align}
    i.e., we allow for an average squared residual error of $\eta^2$ on the time interval $[0,T]$.
\end{itemize}

Note that the residual captures both sources of error (i.e., from score estimation and trajectory fitting). Specifically, in iteration $n$, our algorithm replaces $g(\widehat\rvx^{n-1}_t, \widehat p^{n-1}_t)$ by an estimate $\widehat g^n_t := \E_{\rvz \sim q}[ s_\phi(a \widehat\rvx^{n-1}_t + \sigma \rvz, t)]$ obtained from the score network, and hence we can write
\begin{align}
    \rvr^n_t = \underbrace{\left( \frac{d}{dt}\widehat\rvx^n_t + a^2 \widehat\rvx^n_t + a \, \widehat g^n_t \right)}_{\text{trajectory fitting error}} + \, a \underbrace{\left( g(\widehat\rvx^{n-1}_t, \widehat p^{n-1}_t) - \widehat g^n_t \right)}_{\text{score estimation error}}.
\end{align}
Hence, if the average squared norms of these two errors (over $\rvx_0$ and $t \sim {\rm Unif}[0,T]$) are at most $\eta^2_{\rm trajectory}$ and $\eta^2_{\rm score}$ for all $n$, then by the triangle inequality for the $L^2$ norm we have $\left(\int_0^T \frac{1}{T} \cdot \E[ \norm{\rvr^n_s}^2] ds \right)^{1/2} \leq  \eta_{\rm trajectory} + a \, \eta_{\rm score} =: \eta $. Thus, we can control $\eta$ by controlling the two errors $\eta^2_{\rm trajectory}$ and $\eta^2_{\rm score}$ (which are controlled by the training losses \eqref{eq:flow-loss} and \eqref{eq:dsm-loss}, respectively).

\begin{theorem}
    \label{thm:robustness}
    Assume that $\rvx_0 \sim p_0$ has finite second moment. Let $\rvx^n_t$ denote the exact semi-implicit Picard iterates corresponding to the WGF \eqref{wgf_ode} (with corresponding laws $p^n_t$), let $\rvx_t$ denote the solution to the WGF, and let $\widehat\rvx^n_t$ denote the ``imperfect" semi-implicit Picard trajectories, defined above.
    Then, we have
    \begin{align}
        \E\left[ \sup_{0 \leq \tau \leq T} \norm{\widehat\rvx^n_\tau - \rvx^n_\tau}^2\right]^{1/2} \leq f(\eta T),
    \end{align}
    for some function $f$ (that depends on $d,\epsilon$ and $T$, but not $n$) which satisfies $ f(x) \rightarrow 0$ as $x \rightarrow 0$. Consequently, combining with Theorem~\ref{thm:picard_convergence}, we have
    \begin{align}
        \E\left[ \sup_{0 \leq \tau \leq T} \norm{\widehat\rvx^n_\tau - \rvx_\tau}^2\right]^{1/2} \leq f(\eta T) + \frac{2\sigma}{1-\epsilon} (0.5)^n, \quad \text{ for all }n \geq 4eC^2T^2,
    \end{align}
    where $C :=  \frac{2(1 - \epsilon)^2}{\sigma^2} \sqrt{2de}$ as in Theorem~\ref{thm:picard_convergence}.
\end{theorem}

\textbf{Proof Sketch of Theorem~\ref{thm:robustness}:} Using the definition of $\rvr^n_t$, we have
\begin{align}
    \widehat\rvx^{n+1}_t- \rvx^{n+1}_t = - a \int_0^t e^{a^2 (s-t)} ( g(\widehat\rvx^n_s, \widehat{p}^n_s) - g(\rvx^n_s, p^n_s))ds + \int_0^t e^{a^2(s-t)} \rvr^{n+1}_s ds,
\end{align}
and by denoting $\rve^n_t := \sup_{0 \leq \tau \leq t} \norm{\widehat\rvx^n_\tau - \rvx^n_\tau} $ and $\Delta^n_t := \norm{\rve^n_t}_{L^2} $, using Minkowski's inequality for the $L^2$ norm we obtain $\Delta^{n+1}_t \leq a \int_0^t \norm{g(\widehat\rvx^n_s, \widehat{p}^n_s) - g(\rvx^n_s, p^n_s)}_{L^2} ds + \eta T $. Now, if we had a Lipschitz-like property of the form $ \norm{g(\widehat\rvx^n_s, \widehat{p}^n_s) - g(\rvx^n_s, p^n_s)}_{L^2} \leq L \cdot \norm{\widehat\rvx^n_s - \rvx^n_s}_{L^2} $ for some constant $L$ independent of $\eta$, then we would obtain $\Delta^{n+1}_t \leq aL \int_0^t \Delta^n_s ds + \eta T $ and hence by induction $\norm{\rve^n_t}_{L^2} \leq \eta T \cdot \exp(aLt) $, and the RHS goes to $0$ as $\eta \rightarrow 0$. However, such a Lipschitz estimate is not available to us (note that in the proof of Theorem~\ref{thm:picard_convergence}, we only used a Lipschitz estimate of the form $\norm{g(\rvx, p_{\rvx}) - g(\widetilde\rvx, p_{\widetilde\rvx})}_{L^r} \leq L_{r,u} \cdot \norm{\rvx - \widetilde\rvx}_{L^u}$ where $u > r$, and we cannot increase the moment exponents as in Theorem~\ref{thm:picard_convergence} because we only control the second moments of the residuals $\rvr^n_t$.)

We instead use a weaker version of the desired Lipschitz estimate. Specifically, we first show in Lemma~\ref{lem:l2-bound-for-g-difference} that
\begin{align}
    \E\left[ \norm{g(\rvx, p_{\rvx}) - g(\widetilde\rvx, p_{\widetilde\rvx})}^2 \right]^{1/2} \leq \psi\left( \E\left[ \norm{\rvx - \widetilde\rvx}^2 \right]^{1/2} \right),
\end{align}
for some continuous and non-decreasing function $\psi:[0,\infty) \rightarrow [0,\infty)$ which satisfies: 1) $\psi(0) = 0$, and 2) $\psi(x)/x $ is non-increasing and behaves like $o(\log(1/x))$ as $x \rightarrow 0$. With this estimate, we can then show by induction that $\Delta^n_t \leq \eta T \cdot \exp(aT \cdot \psi(\eta T)/(\eta T)) =: f(\eta T) $ for all $t \leq T$, and from the second property of $\psi$ it is evident that $f(x) \rightarrow 0 $ as $x \rightarrow 0 $ (since $\log f(x) = a T \psi(x)/x - \log (1/x) \rightarrow -\infty $). \hfill $\qed$

Theorem~\ref{thm:robustness} tells us that the $L^2$ error between the imperfect Picard iterates and the WGF solution is controlled by the residual error $\eta$; the imperfect Picard iterate can be arbitrarily close to the WGF solution by choosing a large enough $n$ and making $\eta$ sufficiently small.

\section{Experiments}
\label{sec:experiments}
\subsection{Experimental Setup}

We describe the experimental setup shared by our main experiments. A more detailed description can be found in Appendix~\ref{sec: experimental_details} and~\ref{app:additional-benchmarking}.

\textbf{Datasets. }Our main results (Section~\ref{sec:gen_and_recon}) are on CelebA-HQ \citep{karras2018progressivegrowinggansimproved}, LSUN Bedroom, and LSUN Church \citep{yu2016lsunconstructionlargescaleimage} at $256\times256$ resolution. The controlled comparison in Section~\ref{sec:controlled_comparison} uses CelebA-HQ at $256\times256$ resolution, and the comparison with VAE variants in Section~\ref{sec:vae_variants} uses CelebA-HQ at $64\times64$ resolution.

\textbf{Architecture.} For VAE, we use the standard VAE architecture from Stable Diffusion \citep{rombach2021high} with an additional DiT \citep{10377858} bottleneck added to the encoder and decoder. At $256 \times 256 $ resolution, we use VAE latent dimensions $4\times4\times8$ for CelebA-HQ and LSUN Church, and $8\times8\times4$ for the LSUN Bedroom; at $64 \times 64 $ resolution we use latent dimension $4 \times 4 \times 4$. The score and trajectory networks are both DiTs with timestep conditioning.

\textbf{Training.} The VAE is trained using a combination of $L_1$ reconstruction loss, LPIPS perceptual loss, KL loss and adversarial loss (using a PatchGAN discriminator). Once the VAE is trained, the encoder is frozen, and we apply the PC-VAE algorithm. The decoder is trained to reconstruct from the terminal latents $ \Psi(\rvx_0, T)$, using the $L_1$ reconstruction loss, perceptual loss and adversarial loss. We use a batch size of $128$ for training PC-VAE.

\textbf{Generation and Reconstruction.} Once trained, unconditional generation is done by sampling $\rvz \sim \gN(0, \mathbf{I})$ and then applying the decoder to obtain an image $D_\omega(\rvz)$. For generation, we use an exponential moving average (EMA) of
the decoder weights, with decay rate $\beta = 0.9999$. Reconstruction is done by passing an image $\rvu_0$ to the effective encoder $\Psi_\theta(\cdot, T) \circ E$ followed by applying the decoder $D_\omega$, to obtain the reconstructed image $\widehat\rvu_0 = D_\omega\big(\Psi_\theta(E(\rvu_0), T)\big)$.

\textbf{Evaluation.} We measure generation quality using the Fr\'echet inception distance (FID) with $50$K generated images, and reconstruction quality using reconstruction FID. 

\subsection{Main Results: Generation and Reconstruction}
\label{sec:gen_and_recon}

Qualitative examples of images generated using our algorithm are shown in Figure \ref{fig:generation_samples}; more generated images can be found in Appendix~\ref{app:more-generated-samples}.  The main quantitative results are given in Table \ref{tab:generation_benchmarks}, and we report further ablations in Appendix \ref{sec:ablations}. 

\textbf{Baselines. }We compare against the pretrained VAE, flow matching in latent space \citep{dao2023flowmatchinglatentspace}, Shortcut Models \citep{frans2025one}, and Consistency Distillation \citep{3618408.3619743}. The pretrained VAE is used as a reference for assessing the effect of latent correction and decoder adaptation. We retrain and evaluate Shortcut Models using the official implementation on all three datasets. For latent flow matching and Consistency Distillation, we report published results; the latter is only available on LSUN Bedroom among our datasets.

\paragraph{Comparison with pre-trained VAE.} We observe that naive generation using the pre-trained VAE (i.e., sampling $\rvz \sim \gN(0, \mathbf{I})$ in the latent space and applying the decoder) is ineffective and results in poor FID across all datasets. This is consistent with a mismatch between the VAE latent distribution and the Gaussian prior. PC-VAE substantially improves generation quality over all datasets, suggesting that the transported latent distribution is better aligned with the standard Gaussian; additional diagnostics supporting this can be found in Appendix~\ref{sec:latent-diagnostics}. Further, our method retains reconstruction capability, as shown in Table \ref{tab:reconstruction_metrics} where reconstruction FID remains close to that of the pre-trained VAE.

\begin{figure*}[t]
\centering
\setlength{\tabcolsep}{0pt}
\renewcommand{\arraystretch}{0}

\begin{minipage}[b]{0.42\textwidth}
    \centering
    \textbf{CelebA-HQ}\par\vspace{4pt}
    \begin{tabular}{ccc}
        \includegraphics[width=0.333\linewidth]{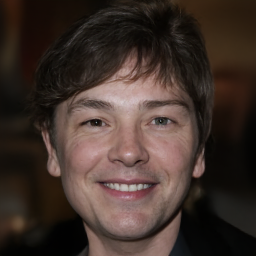} &
        \includegraphics[width=0.333\linewidth]{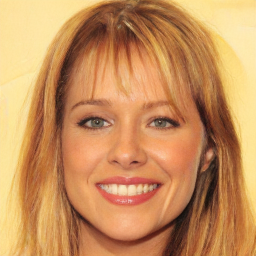} &
        \includegraphics[width=0.333\linewidth]{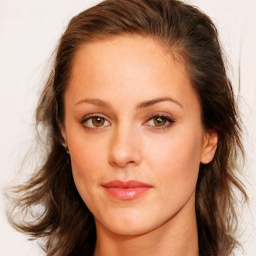} \\
        \includegraphics[width=0.333\linewidth]{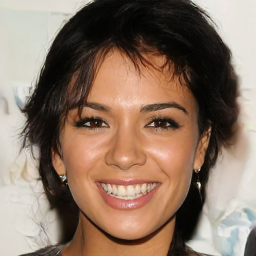} &
        \includegraphics[width=0.333\linewidth]{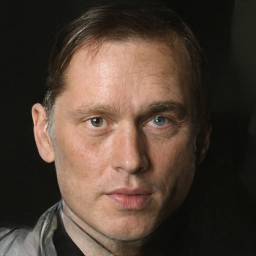} &
        \includegraphics[width=0.333\linewidth]{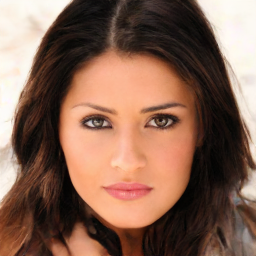}
    \end{tabular}
\end{minipage}
\hfill 
\begin{minipage}[b]{0.27\textwidth}
    \centering
    \textbf{LSUN Bedroom}\par\vspace{4pt}
    \begin{tabular}{cc}
        \includegraphics[width=0.5\linewidth]{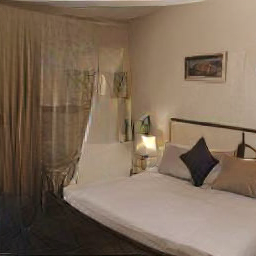} &
        \includegraphics[width=0.5\linewidth]{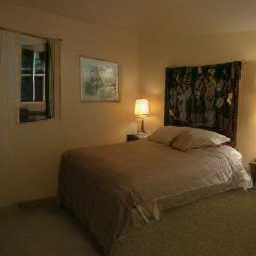} \\
        \includegraphics[width=0.5\linewidth]{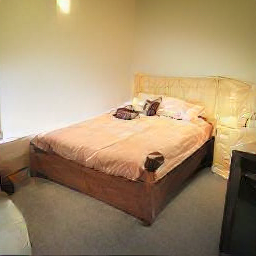} &
        \includegraphics[width=0.5\linewidth]{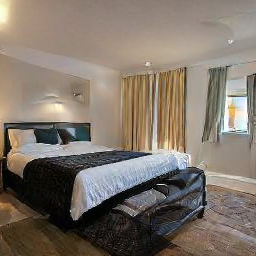}
    \end{tabular}
\end{minipage}
\hfill
\begin{minipage}[b]{0.27\textwidth}
    \centering
    \textbf{LSUN Church}\par\vspace{4pt}
    \begin{tabular}{cc}
        \includegraphics[width=0.5\linewidth]{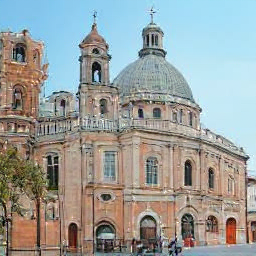} &
        \includegraphics[width=0.5\linewidth]{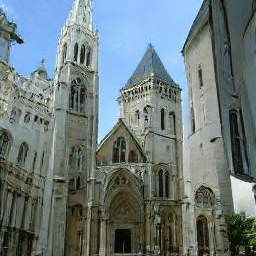} \\
        \includegraphics[width=0.5\linewidth]{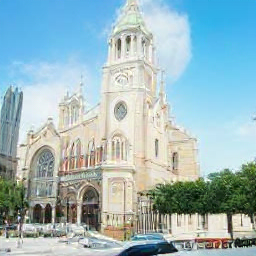} &
        \includegraphics[width=0.5\linewidth]{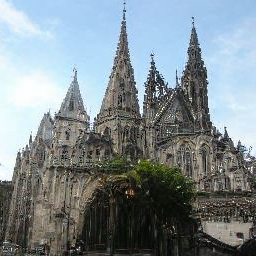}
    \end{tabular}
\end{minipage}

\vspace{6pt}
\caption{Generated images for CelebA-HQ, LSUN Bedroom, and LSUN Church.}
\label{fig:generation_samples}
\end{figure*}

\begin{table}[H]
    \centering
    \small
    \caption{Comparison of VAE and PC-VAE
    reconstruction FID across benchmark datasets.}
    \label{tab:reconstruction_metrics}
    \setlength{\tabcolsep}{4pt}
    \begin{tabular*}{\linewidth}{@{\extracolsep{\fill}}lccc@{}}
        \toprule
        & \multicolumn{3}{c}{\textbf{Dataset}} \\
        \cmidrule(lr){2-4}
        \textbf{Reconstruction FID} $\downarrow$ & \textbf{CelebA-HQ} & \textbf{LSUN Bedroom} & \textbf{LSUN Church} \\
        \midrule
        VAE    & $0.89$ & $3.88$ & $1.68$ \\
        PC-VAE & $2.04$ & $4.17$ & $2.34$ \\
        \bottomrule
    \end{tabular*}
\end{table}

\paragraph{Comparison with baselines. }With a single decoder evaluation, PC-VAE achieves lower FID than both one-step and $4$-step Shortcut Models on all three datasets. It also achieves lower FID than one-step Consistency Distillation on LSUN Bedroom. Further, we achieve comparable generation quality against latent flow matching (which uses an adaptive-step ODE solver) on LSUN Bedroom and Church datasets.

\begin{table*}[htbp]
    \centering
    \caption{Unconditional generation on CelebA-HQ, LSUN Bedroom,
    and LSUN Church at $256 \times 256$ resolution.
    Lower FID is better. Bold indicates best score with 1 NFE. Results marked with $^{*}$ are from our own runs of the official baseline implementation. $^\dagger$NFE is reported for CelebA-HQ only; NFE for
    LSUN Bedroom and Church was not reported.}
    \label{tab:generation_benchmarks}
    \setlength{\tabcolsep}{6pt}
    \renewcommand{\arraystretch}{1.15}
    \resizebox{\textwidth}{!}{%
    \begin{tabular}{@{}lcccc@{}}
        \toprule
        & & \multicolumn{3}{c}{\textbf{FID} $\downarrow$} \\
        \cmidrule(lr){3-5}
        \textbf{Method} & \textbf{NFE} $\downarrow$
        & \textbf{CelebA-HQ} & \textbf{LSUN Bedroom} & \textbf{LSUN Church} \\
        \midrule
        FM in Latent Space (DiT-L/2) \citep{dao2023flowmatchinglatentspace} & $89^\dagger$
        & $5.26$ & $4.92$ & $5.54$ \\
        Shortcut Models \citep{frans2025one} & $32$ & $8.40^{*}$ & $6.36^{*}$ & $6.65^{*}$ \\
        Shortcut Models  & $4$ & $13.67^{*}$ & $9.08^{*}$ & $9.17^{*}$ \\
        Consistency Distillation \citep{3618408.3619743} & $2$ & -- & $5.22$ & -- \\
        \midrule
        Pretrained VAE & 1
        & $136.50$ & $139.13$ & $69.77$ \\
        {Shortcut Models}  & 1
        & $22.08^{*}$ & $21.78^{*}$ & $24.94^{*}$ \\
        Consistency Distillation & 1
        & --  & $7.80$  & --  \\
        \textbf{PC-VAE} & 1
        & $\mathbf{{9.95}}$ & $\mathbf{{6.04}} $& $\mathbf{{6.49}}$ \\
        \bottomrule
    \end{tabular}%
    }
\end{table*}

\subsection{Controlled Comparison in a Shared Latent Space}
\label{sec:controlled_comparison}
\paragraph{Same latent space and backbone.} In Table~\ref{tab:celeba_fid_v2}, we report generation FID comparisons between PC-VAE and selected baselines (Shortcut Model, MeanFlow \citep{geng2025mean}, latent flow matching), on CelebA-HQ $256 \times 256$. All compared methods operate in a $4\times 4\times 8$ latent space of the same pre-trained VAE, and employ the same DiT architecture as the score network in PC-VAE (see Appendix~\ref{sec: experimental_details}). The baselines are all trained for $4$M steps (compared to around $2$M steps for PC-VAE, including all score, trajectory and decoder steps), and we report the best FID observed across several checkpoints. Appendix~\ref{app:controlled-comparison-details} contains the configurations. We observe PC-VAE outperforms the baselines in this controlled setup.

\begin{table}[htbp]
    \centering
    \small
    \caption{Generation FID on CelebA-HQ at $256\times256$ resolution; all methods operate on a $4 \times 4 \times 8$ latent space, and share the same DiT backbone as PC-VAE's score network.}
    \label{tab:celeba_fid_v2}
    \begin{tabular}{lcc}
        \toprule
        Method & NFE & FID $\downarrow$ \\
        \midrule
        PC-VAE ($\epsilon = 0.05, T=5$) & 1 & \textbf{9.95} \\
        \midrule
        Flow Matching & 50  & 18.25 \\
                      & 100 & 17.25 \\
        \midrule
        Shortcut & 1 & 26.77 \\
                 & 2 & 24.78 \\
                 & 4 & 24.93 \\
                 & 8 & 24.40 \\
        \midrule
        MeanFlow & 1 & 25.46 \\
                 & 2 & 22.25 \\
                 & 4 & 17.59 \\
                 & 8 & 10.68 \\
        \bottomrule
    \end{tabular}
\end{table}

\newpage
\paragraph{Comparison with rectified flow inversion.} 
We consider another baseline for transporting the latent distribution to standard Gaussian, where we use the trained flow model from Table~\ref{tab:celeba_fid_v2} (based on rectified flow) to generate coupled latent-to-noise pairs $(\rvx, \rvz)$ by numerically simulating the reversal of the flow (with $100$ Euler steps) starting from the exact latent $\rvx$ (i.e., $t_0 = 1$), and we adapt the decoder on $\rvz$. The generation and reconstruction FIDs are shown in Table~\ref{tab:flow_decoder_adaptation}. We observe that initializing from exact latents degrades generation quality significantly. We also perform an additional variant, where we instead generate pairs starting from {\em noised} latents, i.e., $0.9 \rvx + 0.1 \rvn$, $\rvn \sim \gN(0, \mathbf{I})$, and simulate the flow reversal from $t_0 = 0.9$ instead of $1$. We observe that this variant improves generation FID at the expense of poorer reconstruction.

\begin{table}[htbp]
    \centering
    \small
    \caption{Generation and reconstruction FID on CelebA-HQ at
    $256\times256$ resolution for rectified flow inversion with decoder
    fine-tuning (adapted for $300$K additional steps), and PC-VAE.}
    \label{tab:flow_decoder_adaptation}
    \begin{tabular}{lcc}
        \toprule
        Method & Generation FID $\downarrow$
               & Reconstruction FID $\downarrow$ \\
        \midrule
        Rectified flow inversion + decoder fine-tuning & & \\
        \quad $t_0 = 1$   & 67.51 & \textbf{1.11} \\
        \quad $t_0 = 0.9$ & 12.16 & 10.97 \\
        \midrule
        PC-VAE (Ours) & \textbf{9.95} & 2.04 \\
        \bottomrule
    \end{tabular}
\end{table}

A possible reason for the above observation is that, near $t_0=1$ (i.e., near the data distribution), the velocity field, which is affinely related to the score, is much more difficult to learn (and more ill-behaved). This may lead to accumulation of errors early on during flow reversal, resulting in off-policy samples for later time-steps and eventually leading to a distribution that is not well Gaussianized. 
Table~\ref{tab:latent-code-statistics} reports various empirically measured latent metrics (sliced $W_2$ and squared MMD to $\gN(0, \mathbf{I})$, mean Euclidean norm, and variance per dimension).
The metrics for $t_0=1$ show substantially greater deviation from $\gN(0, \mathbf{I})$ than for $t_0=0.9$. The reconstruction for $t_0 = 0.9$ is worse because by noising the latent first, we lose some information of the initial latent.

\begin{table}[htbp]
    \centering
    \small
    \caption{Comparison of latent statistics obtained by numerical simulation of flow reversal, starting from $t_0=1$ and $t_0=0.9$. Squared MMD is computed using a Gaussian kernel with variance $256$.}
    \label{tab:latent-code-statistics}
    \setlength{\tabcolsep}{5pt}
    \begin{tabular}{lccc}
        \toprule
        Metric
        & \shortstack{$\mathcal{N}(0, \mathbf{I})$ floor}
        & \shortstack{$t_0=1$}
        & \shortstack{$t_0=0.9$} \\
        \midrule
        Sliced $W_2$ to $\gN(0, \mathbf{I})$
        & 0.016 & 0.559 & 0.040 \\
        $\mathrm{MMD}^2$ to $\gN(0, \mathbf{I})$
        & $3\times10^{-6}$ & 0.031 & $2.1\times10^{-4}$ \\
        Mean $\lVert z\rVert$
        & 11.29 & 4.98 & 10.87 \\
        \shortstack[l]{Variance per dimension}
        & 1.000 & 0.195 & 0.927 \\
        \bottomrule
    \end{tabular}
\end{table}

\FloatBarrier
\subsection{Comparison with VAE Variants on CelebA-HQ ($64 \times 64$)}
\label{sec:vae_variants}
In Table~\ref{tab:vae-baselines}, we compare the generation and reconstruction quality of PC-VAE with two other VAE variants: WAE-MMD~\citep{tolstikhin2018wasserstein} and VampPrior~\citep{pmlr-v84-tomczak18a}. All methods are trained on CelebA-HQ at $64\times64$ resolution, and start from the same pre-trained autoencoder with a $4\times4\times4$ latent space ($d = 64$), whose architectural details are in Table~\ref{tab:vae}. To ensure fairness, every method uses the $L_1$, LPIPS and PatchGAN adversarial loss as the reconstruction loss. We note that PC-VAE freezes the pre-trained encoder, while the other variants jointly train the encoder and decoder. Table~\ref{tab:hparams-methods} lists the hyperparameters for the methods.

\begin{table}[htbp]
  \centering
  \caption{Generation and reconstruction FID on CelebA-HQ at $64\times64$ resolution.
    All methods start from the same pretrained autoencoder with a $4\times4\times4$ latent.}
  \label{tab:vae-baselines}
  \begin{tabular}{lcc}
    \toprule
    Method & Generation FID $\downarrow$ & Reconstruction FID $\downarrow$ \\
    \midrule
    VAE & 52.25 & 1.54 \\
    WAE-MMD & 13.81 & 1.15 \\
    VampPrior & 14.01 & 0.98 \\
    \midrule
    \multicolumn{3}{l}{PC-VAE (ours)} \\
    \quad after 5 iterations & 12.11 & 8.73 \\
    \quad after 10 iterations & 6.77 & 3.08 \\
    \quad after 20 iterations & \textbf{5.47} & 1.68 \\
    \quad after 20 iterations + 10k final decoder steps & 5.67 & 1.40 \\
    \bottomrule
  \end{tabular}
\end{table}

We observe that PC-VAE (after 20 Picard iterations) has significantly better generation FID with only a modestly higher reconstruction FID compared to the baselines. 

\begin{figure}[htb!]
    \centering
    \includegraphics[width=\linewidth]{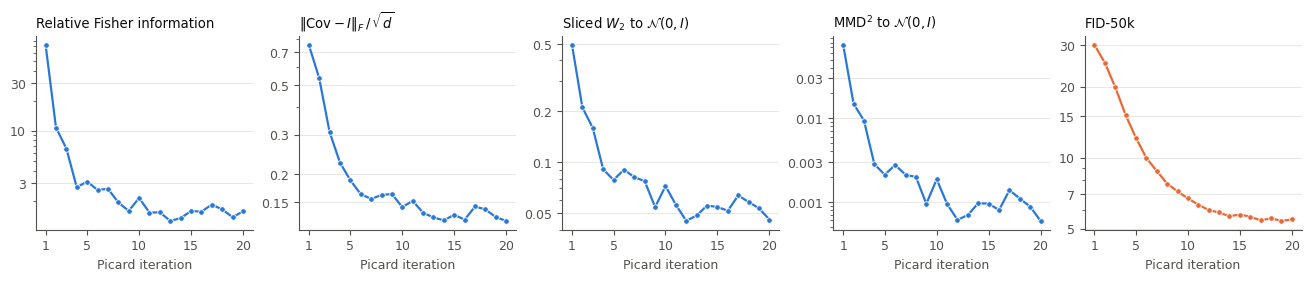}
    \caption{Plots for latent discrepancy metrics (closeness to $\gN(0, \mathbf{I})$) and FID, across Picard iterations (trained on CelebA-HQ ($64\times 64$)). See Appendix~\ref{sec:latent-diagnostics} on how relative Fisher information is computed. Squared MMD is computed using Gaussian kernel with variance $64$.}
    \label{fig:metrics-and-fid}
\end{figure}

\paragraph{Latent alignment across Picard iterations.}In Figure~\ref{fig:metrics-and-fid}, we additionally track various latent discrepancy metrics with respect to $\gN(0, \mathbf{I})$ (including sliced Wasserstein and Maximum Mean Discrepancy) and FID as Picard iterations progress, and we observe a correlation between the reduction in the discrepancy metrics and improvement in generation FID, which is consistent with the improvement in quality being due to the latent distribution matching closer to $\gN(0, \mathbf{I})$.

\FloatBarrier
\section{Conclusions}

We introduced PC-VAE, a method for correcting the mismatch between a pre-trained VAE's latent distribution and the desired latent prior (standard Gaussian). We formulate the transport from the initial distribution to the Gaussian as the Wasserstein gradient flow of a smoothed KL functional, and we learn this flow in trajectory space using semi-implicit Picard iteration, while adapting the decoder to the transported latents. We show theoretical guarantees for the convergence of the underlying flow to Gaussian and the convergence of the semi-implicit Picard iterates to the limiting flow, and we further show that the semi-implicit Picard iteration is robust to errors in score estimation and trajectory fitting. We empirically demonstrate improved generation quality over the pretrained VAE and competitive performance against the evaluated generative baselines, while retaining reconstruction capability.

\textbf{Limitations and Future Work.} Our emphasis has been more on the algorithmic and theoretical developments, with relatively small-scale experiments performed on unconditional image datasets. It would be of interest to scale PC-VAE to larger architectures and datasets.

\section*{Acknowledgments}
The research of Sanjay Shakkottai and Sai Sanjay Narayanan have been partially supported by NSF Grants 2505865 (IFML) and 2112471 (AI-EDGE), and computing support through the Center for Generative AI (CGAI), Texas Advanced Computing Center (TACC), and the Machine Learning Lab (MLL) at UT Austin.

\newpage

\section*{AI use statement}

In this work, we used generative AI tools for providing critical ingredients for proving mathematical claims, assisting in the writing of proofs (verifying derivations, identifying and correcting errors), and for implementing methods used in our experiments.
We have not used generative AI tools to formulate mathematical claims, to help develop theoretical models and conceptual frameworks, to propose or refine hypotheses, to design or provide feedback on research methodology or experiments, or to interpret results.
Generating synthetic data sets, assisting with translation, cleaning and reformatting dataset, and qualitative or thematic data analysis are not applicable to this work.
Additionally, we used generative AI tools to edit the paper for readability, to draft parts of the text, to create and edit software code, to identify relevant literature, and to check and format references. We have reviewed all AI-assisted work: every line of the paper has been examined and revised by the authors, and AI generated codes have been checked for correctness. We take responsibility for the final content of this work,
including text, claims or artifacts produced with the aid of generative AI.

\bibliography{iclr2027_conference}
\bibliographystyle{iclr2027_conference}

\appendix
\newpage

% Appendix table of contents: generated automatically from the (sub)sections below.
% Increase the 2 to 3 to also list subsubsections.
\addtocontents{toc}{\protect\setcounter{tocdepth}{2}}
\begingroup
\renewcommand{\contentsname}{Appendix Contents}
% Blue, unboxed links for this page only (hyperref ignores colorlinks after \begin{document}).
\hypersetup{pdfborder={0 0 0}}
\makeatletter\def\Hy@colorlink#1{\begingroup\color{blue}}\makeatother
\tableofcontents
\endgroup
\setcounter{tocdepth}{3} % restore the default, which hyperref uses for PDF bookmarks
\newpage

\section{Extended Related Work}
\label{app:extended-related-works}
\textbf{Variational autoencoders.} Variational autoencoders (VAEs) were originally introduced as a method for performing variational inference \citep{kingma2014autoencoding}. Classical VAE training minimizes the sum of a reconstruction loss and a KL regularizer, corresponding to the negative evidence lower bound, with the aim of encouraging the latent distribution to match a desired prior (typically a standard Gaussian). Since then, numerous methods have been proposed to encourage the latent distribution of an autoencoder to match a desired prior. Notable examples include the use of the Wasserstein distance for latent regularization \citep{tolstikhin2018wasserstein,kolouri2018sliced}, adversarial losses in the latent space \citep{makhzani2015adversarial}, and an increased weight on the KL term \citep{higgins2017betavae}. { Other methods involve fitting a more expressive prior on the latent space, such as a second stage VAE on the latent space of the original VAE~\citep{dai2018diagnosing}, diffusion and score based priors~\citep{wehenkel2021diffusionpriorsvariationalautoencoders, NEURIPS2021_5dca4c6b}. }
Our method differs from these approaches in that we do not directly regularize the latent distribution. Instead, we freeze a pretrained encoder and learn an additional transport network in the latent space that maps the encoder's latent distribution to the desired distribution (standard Gaussian).

\textbf{Normalizing Flows.} Normalizing Flows (NF) learn an invertible mapping between the data distribution and a noise distribution \citep{pmlr-v37-rezende15, zhai2025normalizing}. The mapping is learnt by maximizing the log likelihood of the samples, which is evaluated using the change of variables formula. Once learnt, inference is done by sampling the noise and then applying the inverse of the learnt mapping. NF can also be applied in the latent space \citep{xiao2019generativelatentflow, boehm2022probabilistic}. NF necessarily requires the use of an invertible architecture.

\textbf{Drifting Models.} Drifting models \citep{deng2026generativemodelingdrifting} is a recent paradigm for one-step generative modeling. The main principle is to evolve the generator's distribution during training by moving the samples along a suitably constructed drift field, and updating the generator by matching it to the drifted samples. In \citet{deng2026generativemodelingdrifting}, the drift field is constructed as the difference between an attraction field and a repulsive field. The attraction field is computed using a kernel-weighted average over the target distribution, while the repulsive field is computed analogously for the current distribution. Under a Gaussian kernel, it has been established that the drift field is precisely the (smoothed) score difference between the target and current distributions \citep{turan2026generativedriftingsecretlyscore}. By noting that the score difference is equal to the Wasserstein gradient of the KL divergence functional \citep{gretton2026wassersteingradientflowinterpretation}, drifting models can be interpreted as simulating a Wasserstein Gradient flow from an initial distribution (such as Gaussian) toward the data distribution during training. Different drift fields can be constructed by computing the Wasserstein gradient of different functionals \citep{han2026onestepgenerativemodelingwasserstein}.
Our work is related to this line of research, but differs in two ways. First, drifting models typically learn the flow by viewing it as a time-dynamic (i.e., by iterating over many time steps along the trajectory), whereas we interpret the dynamic in the trajectory-space, and learn the flow by updating the entire trajectory using Picard iteration. Second, we flow from the data distribution toward noise, whereas drifting models flow in the opposite direction. Flowing toward a Gaussian allows us to obtain theoretical convergence guarantees, whereas analogous guarantees cannot generally be obtained for an arbitrary target distribution. Moreover, flowing toward noise allows us to use powerful reconstruction losses through the decoder.

\textbf{Wasserstein Gradient Flows.} Wasserstein gradient flows describe gradient descent with respect to a functional on the space of probability distributions, and WGF based generative models attempt to solve these flows directly in the distribution space \citep{ambrosio2005gradient}. A classical discretization scheme is the Jordan--Kinderlehrer--Otto (JKO) scheme \citep{doi:10.1137/S0036141096303359}, which constructs a sequence of distributions through implicit updates. Each JKO step involves solving an optimization problem over the distribution space \citep{mokrov2021largescale, pmlr-v162-fan22d}. In contrast, we formulate the flow as a mean field ODE and approximate its entire continuous-time trajectory using Picard iteration, rather than through successive JKO steps. 

\textbf{Picard Iteration.} Explicit Picard iteration has recently been used in generative modeling to parallelize sampling in diffusion models \citep{shih2023parallel, So_2025_CVPR, 3737916.3742164}. While usual inference in diffusion/flow models involves flowing along the learnt trajectory by starting from noise and iteratively denoising over many time steps, inference can also be done by using Picard’s iteration to iteratively update the trajectory until convergence. Each trajectory update step involves evaluation of the velocity field on discretized time-steps along the trajectory, whose computation can be parallelized. To our knowledge, our work is the first to use Picard iteration itself as a training procedure for learning the target flow.

\textbf{Score Matching.} Score matching refers to estimating the gradient of the log-density of a distribution from its samples. It was introduced in \citet{hyvarinen2005estimation} with an algorithm commonly called Implicit Score Matching, which does not require knowing the data density or its score. Denoising Score Matching (DSM) learns the score of a Gaussian-perturbed distribution using an $L_2$ regression objective based on Tweedie's formula \citep{vincent2011connection}, and is widely used to train score-based diffusion models \citep{song2020score}. Other score matching approaches include Sliced Score Matching \citep{song2020sliced} which uses projections along random vectors to reduce computational cost compared to Implicit Score Matching. Our method uses DSM to estimate the smoothed scores required by the WGF (elaborated in Section~\ref{sec:gae-using-picard-iteration}).

\textbf{Consistency models and Flow Maps.} Consistency models \citep{3618408.3619743} are trained to map points on the same probability-flow ODE trajectory to a common endpoint, enabling one-step generation. They can either be trained from scratch or by distilling a pre-trained diffusion model. This idea can be extended to mappings between any two arbitrary times \citep{kim2024consistency, boffi2025flow}, enabling both single and multi-step generation. Related approaches include shortcut models \citep{frans2025one} and MeanFlow \citep{geng2025mean}, with shortcut models trained on a self-consistency objective that matches one large time step with two successive time steps, while MeanFlow parameterizes the average velocity between two times and learns it through an identity relating the average and instantaneous velocities. Our method also shares a similar goal of learning the trajectories of an appropriate ODE, however our training dynamics is different: rather than using consistency-based losses, we iteratively refine trajectories by first learning a vector field using samples from the current trajectory, followed by updating trajectories using this vector field (based on Picard iteration). Additionally, our method is {\em on-policy}: we do not require samples from the actual ODE trajectories.

\section{Extended Background}
\label{app:extended-background}

\subsection{Wasserstein Gradient Flows}
\label{app:extended-background-wgf}

The following is an informal discussion on the key ideas of Wasserstein Gradient Flows which are relevant for us. For a rigorous treatment on Wasserstein Gradient Flows, we refer the reader to \citet{ambrosio2005gradient} and \citet{santambrogio_euclidean_2017}.

Let $\gP_2(\sR^d)$ denote the space of probability distributions on $\sR^d $ with finite second moments, and let $\gF : \gP_2 (\sR^d) \rightarrow  \sR$ be a functional on this space.

For a given $p \in \gP_2(\sR^d)$, the first variation of $\gF$ at $p$, if it exists, is a function $\frac{\delta \gF}{\delta p} : \sR^d \rightarrow \sR$ which is determined by the following relation (up to an additive constant)
\begin{align}
    \frac{d}{dh} \gF(p + h \chi)  \Big|_{h=0} =  \int_{\sR^d} \frac{\delta \gF}{\delta p}(x) \cdot \chi(x) dx, 
\end{align}
for any mass-preserving perturbation $ \chi$ (i.e., $\int_{\sR^d} \chi(x) dx = 0 $). Intuitively, the first variation is a notion of derivative of $\gF$ at $p$: if $p$ is slightly perturbed by $\Delta p$, then $\gF(p + \Delta p) \approx \gF(p) + \int \frac{\delta \gF}{\delta p}(x) \cdot \Delta p(x) dx$.

Now, the Wasserstein Gradient Flow with respect to the functional $\gF $ (with initial condition $p_0$) is given by the continuity equation
\begin{align}
    \partial_t p_t(x) = {\rm div} \left( p_t(x) \cdot \nabla \frac{\delta \gF}{\delta p_t}(x) \right),
\end{align}
which corresponds to the particle ODE
\begin{align}
    \frac{ d \rvx_t}{dt} = - \nabla \frac{\delta \gF}{\delta p_t} (\rvx_t), \qquad p_t := p_{\rvx_t} = {\rm Law}(\rvx_t)
\end{align}
with initial condition $\rvx_0 \sim p_0$. The velocity field depends on both the particle’s current state ($\rvx_t$) and its current law ($p_{\rvx_t}$), making this a mean field ODE. Intuitively, this can be interpreted as the dynamics of a given particle being affected by the entire ensemble of particles.

We illustrate this with a simple but important example. Consider the KL divergence functional $\gF(p) = \KL(p \| q) = \int \log \frac{p(x)}{q(x)} dp(x)$, where $q$ is a reference distribution. Then, for any perturbation $\chi$ we have (ignoring technicalities)
\begin{align}
    \frac{d}{dh} \gF(p + h \chi) \Big|_{h=0} &= \frac{d}{dh} \left( \int \log\frac{p(x) + h \chi(x)}{q(x)} d(p + h \chi)(x) \right) \Bigg|_{h=0}\\
    &= \lim_{h \rightarrow 0} \frac{1}{h} \left( \int \log\frac{p(x) + h \chi(x)}{q(x)} d(p + h \chi)(x) - \int \log \frac{p(x)}{q(x)} dp(x) \right) \\
    &= \lim_{h \rightarrow 0} \frac{1}{h} \left( \int \log\frac{p(x) + h \chi(x)}{p(x)} dp(x) + h \cdot \int \log \frac{p(x) + h \chi(x)}{q(x)} \chi(x) dx \right) \\
    &= \int \lim_{h \rightarrow 0} \left(  \frac{1}{h} \log\frac{p(x) + h \chi(x)}{p(x)} \right) dp(x) + \int \log \frac{p(x)}{q(x)} \chi(x) dx \\
    &= \int \chi(x) dx + \int \log \frac{p(x)}{q(x)} \chi(x) dx = \int \left( \log \frac{p(x)}{q(x)} + 1 \right) \chi(x) dx,
\end{align}
and hence $\frac{\delta \gF}{\delta p} = \log \frac{p(x)}{q(x)} + 1$. Thus, its WGF is given by
\begin{align}
    \frac{d \rvx_t}{dt} = - \nabla \frac{\delta \gF}{\delta p_t}(\rvx_t) = -\nabla \log \frac{p_t(\rvx_t)}{q(\rvx_t)}, \qquad p_t := p_{\rvx_t}.
\end{align}
We now consider the density evolution of the above WGF:
\begin{align}
    \partial_t p_t(x) &= {\rm div}\left( p_t(x) \cdot \nabla \frac{\delta \gF}{\delta p_t}(x) \right) \\
    &=  {\rm div}\left( p_t(x) \cdot (-\nabla \log q(x) + \nabla \log p_t(x)) \right) \\
    &= -{\rm div}\left( p_t(x) \cdot \nabla \log q(x) \right) + {\rm div}\left( p_t(x) \cdot \nabla \log p_t(x) \right) \\
    &=  -{\rm div}\left( p_t(x) \cdot \nabla \log q(x) \right) +  {\rm div}\left( \nabla p_t(x) \right) \\
    &=  -{\rm div}\left( p_t(x) \cdot \nabla \log q(x) \right) +  \Delta p_t(x), 
\end{align}
which is precisely the Fokker-Planck equation for the density evolution of the Langevin dynamics $d \rvx_t = \nabla \log q(\rvx_t) dt + \sqrt{2} \cdot d\rvw_t$ (where $\rvw_t$ is the standard Brownian motion). { In particular, when $q = \gN(0, \mathbf{I})$, we obtain the Ornstein-Uhlenbeck (OU) process $d\rvx_t = - \rvx_t dt + \sqrt{2} d \rvw_t$, for which it is well known that $p_t = {\rm Law}(e^{-t} \rvx_0 + \sqrt{1 - \exp{(-2t)}} \rvz)$ where $\rvx_0 \sim p_0, \rvz \sim \gN(0, \mathbf{I}) $ are independent, and hence $p_t$ admits a smooth, strictly positive density for $t > 0$.}

An important fact about the WGF with respect to any functional $\gF$ is that $\gF(p_t) $ is non-increasing in $t$. This can be shown using the continuity equation and divergence theorem as follows:
\begin{align}
    \frac{d}{dt} \gF(p_t) &= \int \frac{\delta \gF}{\delta p_t} (x) \cdot \partial_t p_t(x) dx \\
    &= \int  \frac{\delta \gF}{\delta p_t} (x)  \cdot {\rm div} \left( p_t(x) \cdot \nabla \frac{\delta \gF}{\delta p_t}(x)\right) dx \\
    &= - \int \langle \nabla \frac{\delta \gF}{\delta p_t}(x), \nabla \frac{\delta \gF}{\delta p_t}(x) \rangle \cdot p_t(x) dx = -\E \left[ \norm{\nabla \frac{\delta \gF}{\delta p_t}(\rvx_t)}^2 \right] \leq 0.
\end{align}

\subsection{Picard's Iteration}

Picard's iteration solves an ODE by recursively updating the entire trajectory using the current trajectory. Consider an ODE
\begin{align}
\frac{dx_t}{dt}=f(t,x_t),
\qquad x_0=\bar x.
\end{align}
If $x_t$ is a solution to the above ODE in a specified time interval $[0,T] $, then it is equivalently a fixed point of the trajectory-valued operator
\begin{align}
(\gT x)_t
:=
\bar x+\int_0^t f(s,x_s)ds.
\end{align}
Starting from the constant trajectory $x_t^0=\bar x$, Picard iteration successively defines $x^{n+1}_t = (\gT x^n)_t $, or equivalently,
\begin{align}
\frac{dx_t^{n+1}}{dt}
=
f(t,x_t^n),
\qquad x_0^{n+1}=\bar x.
\end{align}
Each Picard step thus updates the entire trajectory $t\mapsto x_t^n$ on the interval of interest using the previous trajectory. Under certain Lipschitz and regularity conditions, the Picard iterates converge in the $\normmax $ norm to the fixed point trajectory, and this trajectory is the unique solution to the ODE.

The same fixed-point construction can be extended to the mean field ODE
\begin{align}
\frac{d\rvx_t}{dt}
=
b(t,\rvx_t,p_t),
\qquad
p_t:=p_{\rvx_t},
\end{align}
with initial condition $\rvx_0 \sim p_0 $.

Let $\rvx_t^0=\rvx_0$ and write $p_t^n:=p_{\rvx_t^n}=\operatorname{Law}(\rvx_t^n)$. Then, Picard's iteration is
\begin{align}
\frac{d\rvx_t^{n+1}}{dt}
=
b(t,\rvx_t^{n},p_t^{n}),
\end{align}
where each iterate shares the same initial starting state ($\rvx^n_0 = \rvx_0$ for all $n$). Equivalently in integral form,
\begin{align}
\rvx_t^{n+1}
=
\rvx_0+
\int_0^t
b(s,\rvx_s^{n},p_s^{n})ds.
\end{align}
We note that both the state and measure arguments on the right hand side are evaluated on the previous trajectory $x^n_t$.
Under suitable Lipschitz assumptions in both the state and measure arguments, the iterates converge to the fixed point solution.

\subsection{Semi-Implicit Picard Iteration}
\label{app:semi-implicit-subsection}
In this section we introduce \emph{semi-implicit} Picard iteration, where the contractive linear component of the velocity field, if it exists, is evaluated on the current (updated) trajectory rather than the previous trajectory, unlike standard Picard iteration where the entire velocity field is evaluated on the previous trajectory. We then explain our motivation through an illustrative error-propagation analysis, followed by an example where a standard Picard iterate blows up in finite time while semi-implicit Picard iterates converge to the solution uniformly on all finite intervals. 

Consider an ODE
\begin{align}
    \frac{dx_t}{dt} = f(t,x_t)= - kx_t - v(t, x_t), \qquad x_0 = \bar{x}, k >0,
\end{align}
i.e., the velocity field consists of a contractive linear component. Let $x_t$ denote the solution to the above ODE in a specified time interval (say, $[0,T]$). Now, standard Picard iteration as described in the previous section is given by the recursion
\begin{align}
    &\frac{dx^{n+1}_t}{dt} = - k x^n_t - v(t,x^n_t), \qquad x^{n+1}_0 = \bar{x} \\
    \Longleftrightarrow \quad &x^{n+1}_t = \bar{x} + \int_0^t (-k x^n_s - v(s, x^n_s) )ds,
\end{align}
whereas semi-implicit Picard iteration is given by the recursion
\begin{align}
    &\frac{dx^{n+1}_t}{dt} = - k x^{n+1}_t - v(t, x^n_t), \qquad x^{n+1}_0 = \bar{x},
\end{align}
i.e., the linear component of the velocity field is evaluated on the current trajectory ($x^{n+1}_t$) rather than the previous trajectory ($x^n_t$). Using integration factor, we can rewrite this recursion as $\frac{d}{dt}(e^{kt} x^{n+1}_t) = -e^{kt} v(t,x^n_t)$, or equivalently in integral form,
\begin{align}
    x^{n+1}_t = e^{-kt} \bar{x} - \int_0^t e^{k(s-t)} v(s, x^n_s) ds.
\end{align}

\paragraph{Illustrative Error Analysis.} For illustration, assume that the velocity field $v(t, x)$ is globally $L-$Lipschitz in $x$, for all $t \in [0, T]$. We denote the $L_\infty$ norm of a trajectory $\{ y_t \}_{t \in [0,T]}$ by $\norm{y}_\infty := \sup_{0 \leq t \leq T} \norm{y_t}$.

For standard Picard iteration, we analyze the error in the updated trajectory as
\begin{align}
    \| x^{n+1}_t - x_t \| &= \left \lVert \left( \bar{x} - \int_0^t (kx^n_s + v(s, x^n_s)) ds \right) - \left( \bar{x} - \int_0^t (kx_s + v(s, x_s)) ds \right) \right \rVert \\
    &\leq \int_0^t k \| x^n_s - x_s \|ds + \int _0^t \|v(s,x^n_s)-v(s,x_s) \| ds \\
    &\leq \int_0^t (k + L) \cdot \norm{x^n_s - x_s} ds \\
    &\leq (k+L)t \cdot \sup_{0 \leq s \leq t} \norm{x^n_s - x_s} \\
    \implies \norm{x^{n+1} - x}_\infty &\leq (k+L)T \cdot \norm{x^n - x}_\infty ,
    \label{eq:vanilla-picard-error-analysis}
\end{align}
whereas for semi-implicit Picard iteration, we have
\begin{align}
    \| x^{n+1}_t - x_t \| &= \left \lVert \left( e^{-kt} \bar{x} - \int_0^t e^{k(s-t)} v(s, x^n_s) ds \right) - \left(  e^{-kt} \bar{x} - \int_0^t e^{k(s-t)} v(s, x_s) ds\right) \right \rVert \\
    &\leq \int _0^t e^{k(s-t)} \cdot\|v(s,x^n_s)-v(s,x_s) \|ds \\
    &\leq \int_0^t e^{k(s-t)} \cdot L \norm{x^n_s - x_s} ds \\
    &\leq \frac Lk \left( 1 - e^{-kt} \right) \cdot \sup_{0 \leq s \leq t} \norm{x^n_s - x_s} \\
    \implies \norm{x^{n+1} - x}_\infty &\leq  \frac Lk \left( 1 - e^{-kT} \right) \cdot \norm{x^n - x}_\infty.
    \label{eq:semi-implicit-picard-error-analysis}
\end{align}
We thus note that the semi-implicit Picard iteration yields a smaller error propagation factor compared to standard Picard iteration (since $ \frac Lk (1-e^{-kT}) \leq \frac Lk (kT) < (L + k)T$), and moreover, using the inequality $1 - e^{-kT} \leq 1$, we observe that the multiplicative factor in semi-implicit Picard iteration admits an upper bound that does not depend on $T$, unlike in standard Picard iteration where it scales linearly in $T$.
Intuitively, this happens because the factor $e^{k(s-t)}$ exponentially down-weights the errors arising from portions of the previous trajectory that are not very close to the current time $t$; such a down-weighting term is absent in \eqref{eq:vanilla-picard-error-analysis}. 
This exponential damping results in a more favorable mechanism for propagating errors compared to standard Picard iteration, thereby leading to improved finite-iteration stability. We illustrate this stability advantage numerically with a scalar ODE in Figure~\ref{fig:vanilla_vs_semi-implicit}.

\begin{figure}[h]
    \centering
    \includegraphics[width=1.0 \linewidth]{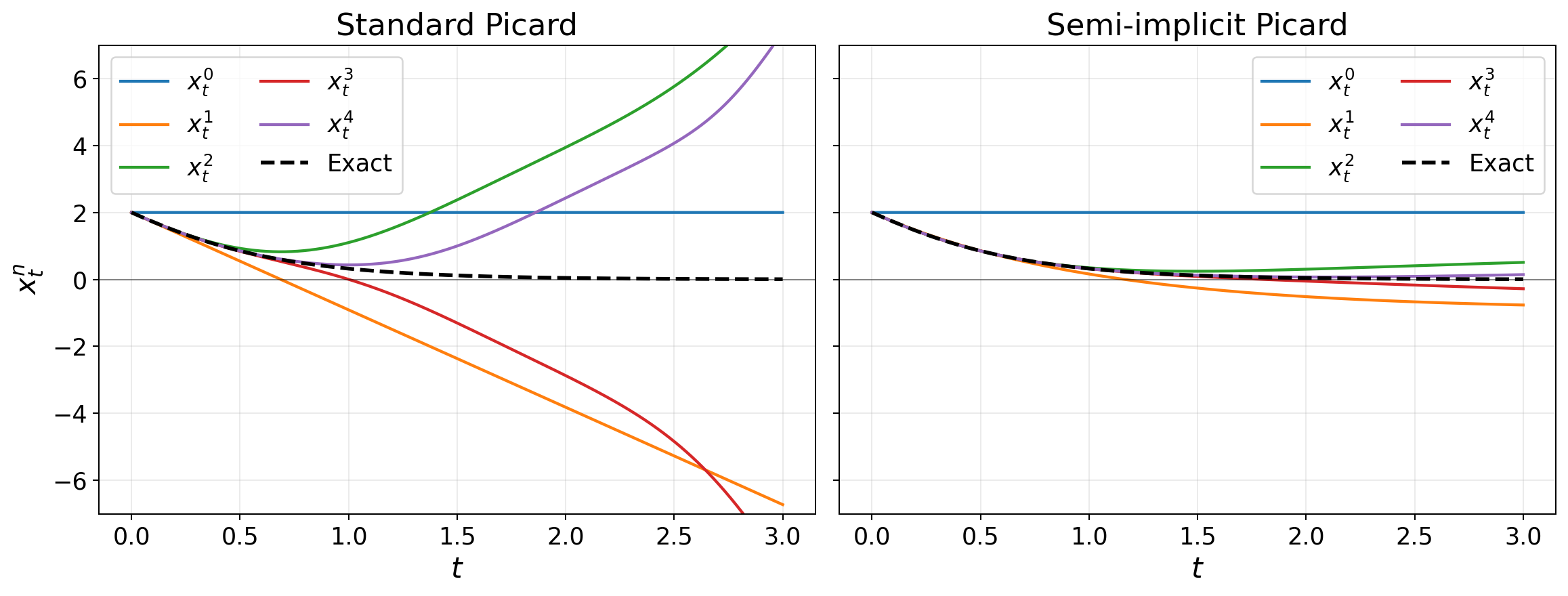}
    \caption{Standard versus semi-implicit Picard iteration for a scalar ODE $\frac{dx_t}{dt} = -x_t - \sin (x_t) $ with initial condition $x_0 = 2$. The dashed curve denotes the exact solution.}
    \label{fig:vanilla_vs_semi-implicit}
\end{figure}

\paragraph{Example of divergence of Standard Picard Iteration.} We highlight an example where standard Picard iteration in fact diverges (i.e., it blows up in finite time) whereas semi-implicit Picard iteration converges.

We consider the exact (unsmoothed) KL functional $\gG(p) = \KL(p \| q)$ where $q = \gN(0, \mathbf{I})$ is the standard Gaussian. Its WGF is given by
\begin{align}
    \frac{d \rvx_t}{dt} = - \nabla \frac{\delta \gG}{\delta p_t}(\rvx_t) = - \rvx_t - \nabla \log p_t(\rvx_t), \qquad p_t := p_{\rvx_t}.
\end{align}
We consider a Gaussian initial condition $\rvx_0 \sim p_0$ where $p_0 = \gN(0, s^2 \mathbf{I})$, $s > 1$. Since the score of the Gaussian $\gN(0, v\mathbf{I})$ evaluated at $x$ is $-x/v $ (linear in $x$), it is easy to see that the Gaussian structure is preserved along this WGF, i.e., we may write $\rvx_t = c_t \cdot \rvx_0$ for a scalar function $c_t$. Then, the equivalent ODE for $c_t$ is given by
\begin{align}
    \frac{d c_t}{dt} = - c_t + \frac{c_t}{c_t^2 s^2} = -c_t + \frac{1}{c_t s^2}, \qquad c_0 = 1.
\end{align}
The solution to the above ODE can be explicitly computed as $c_t = \sqrt{\frac{1}{s^2} + e^{-2t} \left(1 - \frac{1}{s^2}\right)}$ for all $t \geq 0$. As a sanity check, $c_t \rightarrow \frac{1}{s}$ as $t \rightarrow \infty$, which means $\rvx_t \rightarrow \frac{1}{s} \rvx_0 \sim \gN(0, \mathbf{I})$.

We now show that the standard Picard iteration for the above ODE will diverge. Starting with the initial trajectory $c^0_t = 1$ for all $t$ (where the superscript denotes the iteration index), we have
\begin{align}
    &\frac{dc^1_t}{dt} = - c^0_t + \frac{1}{c^0_t s^2}= -1 + \frac{1}{s^2}, \qquad c^1_0 = 1 \\
    \implies &c^1_t = 1 + t\cdot \left(  -1 + \frac{1}{s^2} \right).
\end{align}
In particular, we note that $c^1_t = 0$ when $t = \frac{1}{1 - \frac{1}{s^2}}$. Now, when solving for the next iterate $dc^2_t /dt = -c^1_t + \frac{1}{c^1_t s^2}$, we obtain
\begin{align}
    c^2_t = 1 - \left(t - \frac{t^2}{2}A \right) - \frac{1}{As^2} \log(1 - At), \qquad A := 1 - \frac{1}{s^2},
\end{align}
and hence the second iterate $c^2_t$ blows up to $+\infty$ as $t \uparrow A^{-1}$, even though the actual solution $c_t = \sqrt{\frac{1}{s^2} + e^{-2t} \left(1 - \frac{1}{s^2}\right)}$ is well defined and bounded for all $t \geq 0$. Consequently, standard Picard iteration cannot be carried out beyond the second iterate on an interval $[0,T]$ where $T > A^{-1}$. 

We contrast this with semi-implicit Picard iteration for the same ODE, which is given by
\begin{align}
    &\frac{d c^{n+1}_t}{dt} = - c^{n+1}_t + \frac{1}{c^n_t s^2}, \qquad c^{n+1}_0 = 1 \\
    \Longleftrightarrow &c^{n+1}_t = e^{-t} + \int_0^t e^{\tau - t} \cdot \frac{1}{c^n_\tau s^2} d\tau.
\end{align}
We will show that the semi-implicit Picard iterates (with initial trajectory $c^0_t = 1$ for all $t \geq 0$) will converge uniformly to the solution $c_t$ on any interval $[0,T]$. 

Firstly, we can show by induction that $c^n_t \in [s^{-2} , 1]$ for all $t \geq 0$ and for all $n \geq 0$. The base case $n=0$ is trivial. For the induction step, assume $c^n_t \in [s^{-2}, 1]$ for all $t \geq 0$. Then, $\frac{1}{c^n_t s^2} \in [s^{-2}, 1]$ for all $t \geq 0$, and hence
\begin{align}
    &e^{-t} + \frac{1}{s^2} \int_0^t e^{\tau - t} d\tau \leq c^{n+1}_t \leq e^{-t} + \int_0^t e^{\tau - t} d\tau \\
    \implies & e^{-t} + \frac{1}{s^2} (1 - e^{-t}) \leq c^{n+1}_t \leq e^{-t} + (1 - e^{-t}) \\
    \implies & \frac{1}{s^2} \leq c^{n+1}_t \leq 1.
\end{align}
Hence $c^n_t \in [s^{-2}, 1]$ for all $n$, and similarly the solution $c_t \in [s^{-2},1]$. By noting that the map $u \mapsto 1/u$ is $s^4-$Lipschitz on $[s^{-2},1]$, we have
\begin{align}
    | c^{n+1}_t - c_t | &\leq \int_0^t e^{\tau - t} \left \lvert \frac{1}{c^n_\tau s^2} - \frac{1}{c_\tau s^2} \right \rvert d\tau \\
    &\leq s^2 \int_0^t e^{\tau - t} |c^n_\tau - c_\tau | d \tau \\
    &\leq s^2 \int_0^t  |c^n_\tau - c_\tau | d \tau \\
    &\leq s^2 \int_0^t  \sup_{0 \leq t' \leq \tau}|c^n_{t'} - c_{t'} | d \tau \\
    \implies \sup_{0 \leq t' \leq t} |c^{n+1}_{t'} - c_{t'}| &\leq s^2 \int_0^t  \sup_{0 \leq t' \leq \tau}|c^n_{t'} - c_{t'} | d \tau.
\end{align}
By repeated integration and noting that $|c^0_t - c_t| \leq 1$ for all $t \geq 0$ we obtain
\begin{align}
    \sup_{0 \leq t' \leq t} |c^{n}_{t'} - c_{t'}| \leq \frac{(s^2 t)^n}{n!} \rightarrow 0 \qquad \text{ as }n \rightarrow \infty,
\end{align}
and since $t$ is arbitrary, we thus have that $c^n_t \rightarrow c_t$ uniformly on any finite time interval $[0,T]$.

\section{WGF of $\gF(p) = \KL(p_\epsilon \| q)$}
\label{app:first_derivation}

Let $a := 1- \epsilon$, and $p_\epsilon$ denote the law of $(1-\epsilon)\rvx+\sigma\rvz$, where $\rvx \sim p$ and $\rvz\sim q = \gN(0, \mathbf{I})$ is independent of $\rvx$. For convenience, let $\bar p$ denote the law of $(1-\epsilon)\rvx$. Also, let $\phi_\sigma$ denote the density of $\gN(0,\sigma^2\mathbf{I})$. We have
\begin{align}
    p_\epsilon(x)
    &=\int\phi_\sigma(x - y)d\bar{p}(y) \\
    &= \int \phi_\sigma(x - au) dp(u).
    \label{eq:noised-density-convolution}
\end{align}

Now suppose we perturb $p$ in an { admissible perturbation} $\delta p$, so that $\int d(\delta p)(u)=0$, {and $p + \tau \delta p$ is a valid probability measure for all sufficiently small $\tau > 0$}. The corresponding perturbation of $p_\epsilon$ is
\begin{align}
    \delta p_\epsilon(x)
    &=\int\cdot \phi_\sigma(x-au)d(\delta p)u.
    \label{eq:noised-density-perturbation}
\end{align}

Let $p^\tau:=p+\tau\delta p$. Then,
\begin{align}
    \left.\frac{d}{d\tau}\gF(p^\tau)\right|_{\tau=0}
    &=\int\left(\log\frac{p_\epsilon(x)}{q(x)}+1\right)
    \delta p_\epsilon(x)dx \\
    &=\int\log\frac{p_\epsilon(x)}{q(x)}
    \delta p_\epsilon(x)dx \\
    &=\int\int\log\frac{p_\epsilon(x)}{q(x)}
    \phi_\sigma(x-au)d(\delta p)(u)\,dx \\
    &=\int d(\delta p)(u)\,
    \left(\int\log\frac{p_\epsilon(x)}{q(x)}
    \phi_\sigma(x-au)dx\right) \\
    &=\int d(\delta p)(u)\,
    \left(\int\log\frac{p_\epsilon(y+au)}
    {q(y+au)}\phi_\sigma(y)dy\right) \\
    &=\int d(\delta p)(u)\,
    \E_{\rvy\sim\gN(0,\sigma^2\mathbf{I})}\left[
    \log\frac{p_\epsilon(\rvy+au)}
    {q(\rvy+au)}\right].
    \label{eq:first-variation-directional-derivative}
\end{align}
In the second line, we used $\int\delta p_\epsilon(x)dx=0$. Hence, up to an additive constant, the first variation is
\begin{align}
    \frac{\delta\gF}{\delta p}(x)
    &=\E_{\rvy\sim\gN(0,\sigma^2\mathbf{I})}\left[
    \log\frac{p_\epsilon(\rvy+ax)}
    {q(\rvy+ax)}\right] \\
    &=\E_{\rvz\sim\gN(0, \mathbf{I})}\left[
    \log\frac{p_\epsilon(ax + \sigma\rvz)}
    {q(ax + \sigma\rvz)}\right].
    \label{eq:first-variation-smoothed-kl}
\end{align}

Taking the gradient with respect to $x$ and noting that $q(y) = (2\pi)^{-d/2} \cdot \exp(-\norm{y}^2/2)$ gives
\begin{align}
   \nabla \frac{\delta\gF}{\delta p}(x) &=  - a \cdot \E[ \nabla \log q (ax + \sigma \rvz)] + a \cdot \E[ \nabla \log p_{\epsilon} (ax + \sigma \rvz)] \\
   &= -a \cdot \E[ -(ax + \sigma \rvz)] + a \cdot \E[ \nabla \log p_{\epsilon} (ax + \sigma \rvz)] \\
   &= a^2 x + a \cdot \E[ \nabla \log p_{\epsilon} (ax + \sigma \rvz)].
\end{align}

\section{Incompatibility between Picard iteration and Distillation}
\label{app:cant-distill-pretrained-flow-using-picard}
The goal of distillation here is to learn a trajectory map $\Psi(\rvx_0,t)$ which approximates the state $\rvx_t$ obtained by integrating the velocity field of an ODE till time $t$ (where the velocity field is supplied by a pre-trained model), starting from $\rvx_0$. Once trained, $\rvx_t$ can be generated from $\rvx_0$ using a single neural network call, rather than having to integrate the velocity field which requires multiple evaluations of the pre-trained model.
Here, we explain briefly why distilling a pre-trained flow or diffusion model using Picard iteration can lead to a distribution mismatch which may lead to unreliable training in practice. 

We illustrate this with the WGF of exact KL functional $\gG(p) = \KL(p \| q)$, which is given by
\begin{align}
    \frac{d \rvx_t}{dt} = - \rvx_t - \nabla \log p_t (\rvx_t), \qquad p_t := p_{\rvx_t}.
\end{align}

As shown in Appendix~\ref{app:extended-background-wgf}, the marginals of this WGF coincide with those of the OU process, $d \rvx_t = - \rvx_t dt + \sqrt{2} \cdot d\rvw_t$ (where $\rvw_t$ is the standard Brownian motion), and the OU marginals can be described explicitly as
\begin{align}
    p_t = {\rm Law}( e^{-t} \rvx_0 + \sqrt{1 - e^{-2t}} \rvz), 
\end{align}
where $\rvx_0 \sim p_0, \rvz \sim q = \gN(0, \mathbf{I})$ are independent. That is, $\rvx_t$ is marginally equivalent to a Gaussian smoothed version of the initial random vector $\rvx_0$. Thus, as is typically done in diffusion model training, we learn $\nabla \log p_t$ using the DSM loss, based on Tweedie's formula
\begin{align}
    \gL_{\rm DSM}(\phi) = \E_{\rvx_0, t, \rvz} \left[ \norm{s_\phi( \widetilde\rvx_t, t) + \frac{\rvz}{\sqrt{1-e^{-2t}}}}^2 \right], \qquad \widetilde\rvx_t = e^{-t}\rvx_0 + \sqrt{1 - e^{-2t}} \rvz. 
\end{align}
The exact population minimizer of $\gL_{\rm DSM}(\phi)$ will yield $s_\phi(x, t) = \nabla \log p_t (x)$ for all $x, t$. In practice, the empirical version of the above loss is minimized using finitely many samples. Thus, for a given $t$, $s_\phi(x,t)$ is a good approximation to $\nabla \log p_t(x)$ when $x$ belongs to high-probability regions under $p_t$, and the approximation may not be good in low probability regions. More generally, a small $L^2$ error need not imply that the point-wise errors are small.

Now, if we replace $\nabla \log p_t $ with $s_\phi(\cdot, t)$, then the ODE becomes
\begin{align}
    \frac{d \rvx_t}{dt} = - \rvx_t - s_\phi(\rvx_t, t),
\end{align}
i.e., this is no longer a mean field ODE, since the velocity field has no explicit dependence on the distribution of $\rvx_t$. Therefore, semi-implicit Picard iteration is now given by
\begin{align}
    \frac{d \rvx^{n+1}_t}{dt} = - \rvx^{n+1}_t - s_\phi(\rvx^n_t, t),
\end{align}
and hence, when implementing semi-implicit Picard iteration using the trajectory map $\Psi_\theta$, we minimize the loss
\begin{align}
    \gL_{\rm flow}(\theta) = \E \left[ \norm{\partial_t \Psi_\theta(\rvx_0,t) - \left( - \Psi_{\theta}(\rvx_0,t) - s_\phi( \Psi_{\widehat\theta}(\rvx_0,t), t ) \right)}^2 \right].
\end{align}
In particular, we note that for a given $t$, $s_\phi$ is evaluated on $\Psi_{\widehat\theta}(\rvx_0,t)$ in the above loss. During initial stages of training, the marginal distribution of $\Psi_{\widehat\theta}(\rvx_0, t)$ will typically have significant mismatch with $p_t$, and as we mentioned earlier, $s_\phi$ may not approximate well when $\Psi_{\widehat\theta}(\rvx_0,t)$ has low probability under $p_t$. Due to this mismatch, the initial training dynamics may have significant errors compared to the correct dynamics, and this error can propagate through later iterations as well.
\section{Auxiliary Results}
Here, we collect some results which will be used in later proofs.
\begin{lemma}[Tweedie's formula, \citet{robbins1956empirical}]
    \label{lem:first-order-tweedie}
    Let $\rvx$ be a random vector, $\rvz \sim \gN(0, \mathbf{I})$ be independent of $\rvx$, and let $\rvy = a \rvx + \sigma \rvz$, where $a, \sigma \in \sR$ and $\sigma > 0$. Let $p_{\rvy} $ denote the law of $\rvy $. Then, for any $y \in \sR^d$,
    \begin{align}
        \nabla \log p_{\rvy} (y) = -\frac{y}{\sigma^2} + \frac{a}{\sigma^2}\E[ \rvx | \rvy = y].
    \end{align}
\end{lemma}

{
\begin{lemma}[Second order Tweedie's formula, \citet{3540261.3542203}]
    \label{lem:second-order-tweedie}
    Under the same setting as Lemma~\ref{lem:first-order-tweedie}, we have
    \begin{align}
        \nabla^2 \log p_{\rvy} (y) = -\frac{1}{\sigma^2}\mathbf{I} + \frac{a^2}{\sigma^4} {\rm Cov}(\rvx | \rvy = y) = -\frac{1}{\sigma^2}\mathbf{I} + \frac{1}{\sigma^2} {\rm Cov}(\rvz | \rvy = y) .
    \end{align}
\end{lemma}
}

\begin{lemma}[Stein's Lemma/Gaussian integration by parts, \citet{10.1214/aos/1176345632}]
    \label{lem:gaussian-ibp}
    Let $f:\sR \rightarrow \sR$ be a differentiable function, and let $\rz \sim \gN(0,1)$. Then, assuming $\E[|f'(\rz)|] < \infty $ we have
    \begin{align}
        \E[ f'(\rz)] = \E[ \rz f(\rz) ].
    \end{align}
    In the multi-dimensional setting, if $f:\sR^d \rightarrow \sR$ is differentiable and $\E[ \norm{\nabla f(\rvz) } ] < \infty$ where $\rvz \sim \gN(0, \mathbf{I})$ then
    \begin{align}
        \E[ \nabla f(\rvz)] = \E[\rvz f(\rvz)].
    \end{align}
\end{lemma}

\begin{lemma}[Gaussian Log-Sobolev Inequality (LSI), \citet{gentil2010logarithmicsobolevinequalitydiffusion}]
    \label{lem:LSI}
    Let $q$ denote the standard normal distribution $\gN(0, \mathbf{I})$ in $\sR^d$, and let $p$ be a distribution on $\sR^d$ that is absolutely continuous with respect to $q$. Then,
    \begin{align}
        I(p \| q) \geq 2 \cdot \KL(p \| q),
    \end{align}
    where $I(p \| q) := \E_{X \sim p}\left[ \norm{\nabla \log \frac{p(X)}{q(X)}}^2 \right]$ denotes the Fisher divergence between $p$ and $q$.
\end{lemma}

\begin{lemma}[Talagrand's $T_2$ inequality, \citet{OTTO2000361}]
    \label{lem:T2-inequality}
    Let $q$ denote the standard normal distribution $\gN(0, \mathbf{I})$ in $\sR^d$, and let $p$ be an arbitrary distribution on $\sR^d$ with finite second moment. Then,
    \begin{align}
        W_2^2(p, q) \leq 2 \cdot \KL(p \| q).
    \end{align}
\end{lemma}

\begin{lemma}[Properties of Ornstein-Uhlenbeck Semigroup, \citet{gentil2010logarithmicsobolevinequalitydiffusion}]
    \label{lem:OU-properties}
    Let $(P_t)_{t \in [0, \infty)}$ denote a family of operators which are defined by their action on a function $f:\sR^d \rightarrow \sR$ as
    \begin{align}
        (P_t f)(x) = \E_{\rvz \sim \gN(0, \mathbf{I})} \left[ f\left( e^{-t} x + \sqrt{1 - e^{-2t}} \rvz \right)\right]
    \end{align}
        The family $(P_t)_{t \in [0, \infty)}$ is called the Ornstein-Uhlenbeck (OU) semigroup, and its infinitesimal generator is given by the operator $L := \Delta - \langle x, \nabla \rangle $. Denoting $q = \gN(0, \mathbf{I})$, the following are true:
        \begin{enumerate}
            \item For any two functions $f,g$ and for any $t \in [0, \infty)$ we have
            \begin{align}
                \int f \cdot (P_t g) dq = \int (P_t f) \cdot g dq
            \end{align}
            \item $P_t$ commutes with $L$ for any $t \in [0, \infty)$, i.e.,
            \begin{align}
                L(P_t f) = P_t (L f).
            \end{align}
            \item For any two functions $f,g$, we have
            \begin{align}
                \int f \cdot (Lg)  dq = \int (Lf)\cdot g dq = - \int \langle \nabla f, \nabla g \rangle  dq.
            \end{align}
        \end{enumerate}
\end{lemma}
We refer the reader to \citet{bakry2014analysis} for a detailed exposition on Markov semigroups.

\section{Proof of Theorem~\ref{thm:picard_convergence}}
\label{app:improved-picard-convergence-proof}

\paragraph{Notation.}
For a random element $\rvw$ taking values in a normed vector space $(X, \norm{\cdot}_X)$, we denote its $L^r$ norm ($1 \leq r < \infty$) by 
\begin{align}
    \norm{ \rvw }_{L^r} := \E[ \norm{\rvw}_X^r ]^{1/r}.
\end{align}
In this section, $X$ is either $\sR$, $\sR^d$ (with Euclidean 2-norm), or the space of continuous functions from $[0,T]$ to $\sR^d$ (denoted by $C([0, T]; \sR^d)$ ), equipped with the sup-norm $\norm{ \rvw }_X := \sup_{0 \leq t \leq T} \norm{ \rvw_t}$. The underlying space is clear from the context.

As before, we denote $a := 1-\epsilon$, $a^2 + \sigma^2 = 1$, and for a probability distribution $p$ on $\sR^d$, $p_\epsilon$ denotes the law of $a\rvx+\sigma\rvz$, where $\rvx\sim p$, $\rvz\sim q=\gN(0, \mathbf{I})$, and $\rvx$ and $\rvz$ are independent. In particular, for this section, $\rvz \sim q$ will represent an auxiliary Gaussian random vector that is independent of the underlying random vectors under consideration, and for an arbitrary function $f$ we write $ \E_{\rvz}[ f(a \rvx + \sigma \rvz) ]$ to mean that the expectation is only with respect to $\rvz \sim \gN(0, \mathbf{I})$, keeping $\rvx$ fixed.

We denote the scalar and vector standard Gaussian moments respectively by
\begin{align}
    c_r &:= \E_{\rz \sim \gN(0,1)} [ |\rz|^r]^{1/r}, \\
    m_{d,r} &:= \E_{\rvz \sim \gN(0, \mathbf{I})} [ \norm{\rvz}^r]^{1/r}.
\end{align}
We define
\begin{align}
    s_p(y) := \nabla\log p_\epsilon(y),
    \qquad
    g(x,p) := \E_{\rvz\sim q}\left[s_p(a x+\sigma\rvz)\right],
    \label{eq:picard-g-definition}
\end{align}
and the individual components of $s_p(y)$ are denoted $s_{p, i}(y), i=1, \hdots d$.

The WGF with respect to $\gF(p) = \KL(p_\epsilon \| q)$ can then be written as 
\begin{align}
    \frac{d \rvx_t}{dt} = - \nabla\frac{\delta\gF}{\delta p_t}(\rvx_t) = -a^2 \rvx_t - a  g(\rvx_t, p_t), \qquad p_t := p_{\rvx_t}, \rvx_0 \sim p_0
\end{align}
and denoting $p_t^n:=p_{\rvx_t^n}$, the semi-implicit Picard iteration is
\begin{align}
    \frac{d\rvx_t^{n+1}}{dt}
    =-a^2\rvx_t^{n+1}-a\,g(\rvx_t^n,p_t^n),
    \qquad
    \rvx_0^{n+1}=\rvx_0,
    \label{eq:corrected-picard-iteration}
\end{align}
with initial trajectory $\rvx_t^0=\rvx_0$. Equivalently, using the integrating factor we have
\begin{align}
    \rvx_t^{n+1}
    =e^{-a^2t}\rvx_0
    -a\int_0^t e^{-a^2(t-s)}g(\rvx_s^n,p_s^n)\,ds.
    \label{eq:corrected-picard-integral-form}
\end{align}

\paragraph{Proof Outline.}
We first establish a Lipschitz estimate in Lemma~\ref{lem:joint-estimate-using-higher-moment} which controls $\norm{ g(\rvx,p_{\rvx})-g(\widetilde\rvx,p_{\widetilde\rvx}) }_{L^r}$ by $\|\rvx-\widetilde\rvx\|_{L^u}$, where $u>r \geq 2$. Specifically, we show
\begin{align}
    \norm{ g(\rvx,p_{\rvx})-g(\widetilde\rvx,p_{\widetilde\rvx}) }_{L^r} \leq O \left( \sqrt{ds} + \sqrt{r}\right) \cdot \norm{\rvx-\widetilde\rvx}_{L^u}, \qquad \frac{1}{r} = \frac 1s + \frac 1u.
\end{align}
To obtain the above bound, we define $\rvx_\theta := \rvx + \theta (\widetilde \rvx - \rvx )$ and $p_\theta := p_{\rvx_\theta}$; then $g(\widetilde\rvx,p_{\widetilde\rvx}) - g(\rvx,p_{\rvx}) = \int_0^1 \frac{d}{d \theta} g(\rvx_\theta, p_\theta) \cdot d\theta $, and hence by Minkowski's inequality we reduce the problem to upper bounding $ \norm{\frac{d}{d \theta} g(\rvx_\theta, p_\theta)}_{L^r} $. Now, $\frac{d}{d \theta} g(\rvx_\theta, p_\theta) $ consists of two terms (derived in detail in Lemma~\ref{lem:joint-derivative-of-g}):
\begin{itemize}
    \item The first term, due to variation of $g$ in $x$, is $\nabla_x g(\rvx_\theta, p_\theta)  (\widetilde \rvx - \rvx) $; we upper bound its $L_r$ norm using  H\"{o}lder's inequality as $ \norm{ \norm{\nabla_x g(\rvx_\theta, p_\theta)}_{\rm op} }_{L_s} \cdot \norm{\widetilde \rvx - \rvx }_{L_u}$ (where $\norm{\cdot}_{\rm op}$ denotes the operator norm), and Lemma~\ref{lem:operator-norm-bound} provides the necessary upper bound on the $L_s$ norm of $\norm{\nabla_x g(\rvx_\theta, p_\theta)}_{\rm op}$.
    \item The second term, due to the variation of $g(x,p)$ in $p$, is given by $\E_{\rvz}[ (\partial_\theta s_{p_\theta})( a \rvx_\theta + \sigma \rvz)]$. Using the identity $p_{\theta, \epsilon}(y) = \E[ \phi_\sigma (y - a \rvx_\theta)]$ where $\phi_\sigma$ is the density of $\gN(0, \sigma^2\mathbf{I})$, we obtain
    \begin{align}
        (\partial_\theta s_{p_\theta})(y) = \frac a\sigma\nabla_y f_\theta(y), \qquad f_\theta(y) := \E[ \langle \rvz , \widetilde \rvx - \rvx \rangle | a\rvx_\theta + \sigma \rvz = y],
    \end{align}
   and hence $\E_{\rvz}[ (\partial_\theta s_{p_\theta})( a \rvx_\theta + \sigma \rvz)] = \frac a\sigma \E_{\rvz}[\nabla f_\theta( a \rvx_\theta + \sigma \rvz)] = \frac a{\sigma^2}  \E_{\rvz}[\rvz f_\theta( a \rvx_\theta + \sigma \rvz)]$ using Gaussian integration by parts. Lemma~\ref{lem:conditional-expectation-estimate} then allows us to upper bound the $L_r$ norm of $\E_{\rvz}[\rvz f_\theta( a \rvx_\theta + \sigma \rvz)]$ by the $L^r$ norm of $f_\theta( a \rvx_\theta + \sigma \rvz) $, and using conditional Jensen's inequality and tower property we upper bound further using $\norm{\widetilde \rvx - \rvx}_{L^r}$ (which is trivially upper bounded by $\norm{ \widetilde \rvx - \rvx }_{L^u}$ as $u \geq r$).
\end{itemize}
Combining the bounds on the two terms gives us the Lipschitz bound in Lemma~\ref{lem:joint-estimate-using-higher-moment}.

We then establish in Lemma~\ref{lem:picard-iterates-cauchy} that the semi-implicit Picard iterates $\rvx^n_t$ form a Cauchy sequence in $L^2(\Omega; C([0,T];\sR^d))$ (and hence converge to a trajectory $\rvx_t$) by upper bounding the $L^2$ norm of successive Picard difference as $ \E \left[ \sup_{0 \leq t \leq T} \norm{ \rvx^{n+1}_t - \rvx^n_t}^2 \right]^{1/2} \leq O( (kT)^n/\sqrt{n!} ) $ for some constant $k$, and noting that $(kT)^n/\sqrt{n!} $ is summable in $n$. 

To obtain this bound, we use the integral form of the semi-implicit Picard update followed by Minkowski's inequality for the $L^r$ norm to obtain
\begin{align}
    \E[ \sup_{0 \leq t' \leq t} \norm{\rvx^{n+1}_{t'} - \rvx^n_{t'}}^r]^{1/r} \leq a \cdot \int_0^t \norm{ g(\rvx^n_s, p^n_s) - g(\rvx^{n-1}_s, p^{n-1}_s) }_{L^r} ds.
\end{align}
The idea now is to recursively apply Lemma~\ref{lem:joint-estimate-using-higher-moment} to the RHS; this involves raising the moment exponents at each step. Specifically, define the sequence $r_j = 2n / j, \quad j=1\hdots n$ (in particular, $r_n = 2$ and $r_1 = 2n$). At step $j$, we apply Lemma~\ref{lem:joint-estimate-using-higher-moment} with $r = r_{n-j+1}, u = r_{n-j} $ and $s = 2n$ (which gives us a uniform Lipschitz constant over all steps, that behaves like $ O(\sqrt{dn})$). Solving the resulting recursive inequality gives us the desired bound.

Finally, we show that the limiting trajectory $\rvx_t$ satisfies the WGF \eqref{wgf_ode} in Lemma~\ref{lem:fixed-point-satisfies-integral-equation}. 

We now give the detailed proof.
\begin{lemma}
    \label{lem:gaussian-moment-bounds}
    We have $ c_r \leq \sqrt{r}$ and $m_{d,r} \leq \sqrt{dr}$ for all $r \geq 2$. Additionally, $c_r \leq 1$ for all $1 \leq r < 2$. 
\end{lemma}
\begin{proof}
    For $r = 2$ we have $c_r = 1 \leq \sqrt{2}$. Now suppose $r > 2$. Define $ \psi: \sR \rightarrow \sR$ as $\psi(z) = z \cdot |z|^{r-2}$. Then, we have $\psi'(z) = (r-1) |z|^{r-2}$. 
    Let $\rz \sim \gN(0,1) $ be the standard scalar Gaussian. We have
    \begin{align}
        \E[ |\rz|^r] &= \E[ \rz \cdot \psi(\rz)] \\
        &= \E[ \psi ' (\rz)] \\
        &= \E[(r-1) |z|^{r-2}] \leq r \cdot \E[ | \rz |^{r-2}],
    \end{align}
    where in the second step we used the Gaussian integration by parts (which is justified because $\psi(z) $ grows polynomially in $z$). By propagating the above recurrence $k$ times (where $k = \ceil{r/2} - 1$ is the unique non-negative integer satisfying $r - 2k \in (0,2]$), we have
    \begin{align}
        \E[ |\rz|^r] &\leq r^k \cdot \norm{\rz}_{L^{r-2k}}^{r-2k} \\
        &\leq r^{k} \cdot \norm{\rz}_{L^{2}}^{r-2k} = r^{k} \leq r^{r/2},
    \end{align}
    and taking the $r$th root on both sides gives $c_r \leq \sqrt{r}$.

    Now let $\rvz \sim \gN(0, \mathbf{I})$ be the $d$-dimensional standard Gaussian. We have
    \begin{align}
        m_{d,r}^2 &= \E[ \| \rvz \|^r]^{2/r} \\
        &= \E[ (\| \rvz \|^2 )^{r/2}]^{2/r} \\
        &= \E\left [ \left( \sum_{i=1}^d |\rz_i|^2 \right)^{r/2}  \right]^{2/r} \\
        &\leq \sum_{i=1}^d \E[ | \rz_i |^{2 \cdot r/2}]^{2/r} = d c_r^2,
    \end{align}
    where in the last step we used Minkowski's inequality for the $L^{r/2}$ norm (which is valid since $r/2 \geq 1$). Thus, taking square root on both sides gives $m_{d,r} \leq \sqrt{d}  c_r \leq \sqrt{dr}$.

    Finally, for $1 \leq r < 2$, we have $c_r \leq c_2 = 1$ using monotonicity of norms.
    
\end{proof}
\begin{lemma}
    \label{lem:score-g-moment-estimates}
    Let $\rvx\sim p$ be any random vector, and let $\rvy=a\rvx+\sigma\rvz$ where $\rvz\sim q = \gN(0, \mathbf{I})$ is independent of $\rvx$. Then, for any $r \geq 1$ we have
    \begin{align}
        \E[\|s_p(\rvy)\|^r]^{1/r}&\leq\frac{m_{d,r}}{\sigma},\\
        \E[|s_{p,j}(\rvy)|^r]^{1/r}&\leq\frac{c_r}{\sigma},\qquad 1\leq j\leq d,\\
        \|g(\rvx,p)\|_{L^r}&\leq\frac{m_{d,r}}{\sigma},
        \label{eq:fsm-g-moment-bound}
    \end{align}
    where $s_{p,j}(y) $ denotes the $j$th component of the vector $s_p(y)$.
\end{lemma}
\begin{proof}
    From Tweedie's formula (Lemma~\ref{lem:first-order-tweedie}), we have
    \begin{align}
        s_p(\rvy)=-\frac1\sigma\E[\rvz\mid\rvy].
        \label{eq:fsm-noise-score-identity}
    \end{align}
    Using conditional Jensen's inequality and the tower property, we have
    \begin{align}
        \E[\|s_p(\rvy)\|^r]
        &\leq\sigma^{-r}\E[\E[\|\rvz\|^r\mid\rvy]]
          =\sigma^{-r}m_{d,r}^r,\\
        \E[|s_{p,j}(\rvy)|^r]
        &\leq\sigma^{-r}\E[\E[|\rvz_j|^r\mid\rvy]]
          =\sigma^{-r}c_r^r.
    \end{align}
    Moreover, independence of $\rvz$ and $\rvx$ means that
    \begin{align}
        &g(\rvx,p)=\E[s_p(\rvy)\mid\rvx],\\
        \implies &\E[\|g(\rvx,p)\|^r]
        \leq\E[\E[\|s_p(\rvy)\|^r\mid\rvx]]
        \leq\sigma^{-r}m_{d,r}^r.
    \end{align}
    Taking $r$th roots gives us the desired bounds.
\end{proof}

\begin{lemma}
 \label{lem:conditional-expectation-estimate}
    Let $\rvx$ be a random vector, and let $\rvy = a \rvx + \sigma \rvz$ where $\rvz \sim q = \gN(0, \mathbf{I})$ is independent of $\rvx$. Let $r \geq 2$ and $r' = r/(r-1)$. Then, for any function $f:\sR^d \rightarrow \sR$ with $\E[ |f(\rvy)|^r] < \infty  $, we have 
        \begin{align}
        \norm{\E_{\rvz} [ \rvz f( a \rvx + \sigma \rvz)]}_{L^r} \leq c_{r'} \cdot \E[ |f(\rvy)|^r]^{1/r} 
        \end{align}
\end{lemma}
\begin{proof}
    Let $g(\rvx) = \E_\rvz [ \rvz f(  a \rvx + \sigma \rvz)  ] := \E [ \rvz f( \rvy ) \big| \rvx ]$. Then, using the fact that $\| v  \| = \sup_{w: \|w\|=1} \langle w, v \rangle$ for any vector $v \in \sR^d$, and using H\"{o}lder's inequality we have
    \begin{align}
        \norm{ g(\rvx) } &= \norm{\E [ \rvz f( \rvy ) \big| \rvx ]} \\
        &= \sup_{w: \|w\|=1} \E[ \langle w, \rvz\rangle \cdot f(\rvy) \big| \rvx] \\
        &\leq \sup_{w: \|w\|=1} \left( \E[ \lvert \langle w, \rvz \rangle \rvert^{r'} | \rvx]^{1/r'} \cdot \E[ \lvert f(\rvy) \rvert^r \big| \rvx]^{1/r} \right) \\
        &\leq \sup_{w: \|w\|=1} \left( \E[ \lvert \langle w, \rvz \rangle \rvert^{r'}]^{1/r'} \cdot \E[ \lvert f(\rvy) \rvert^r \big| \rvx]^{1/r} \right) \\
        &= c_{r'} \cdot \E[ \lvert f(\rvy) \rvert^r \big| \rvx]^{1/r},
    \end{align}
    where in the last line we used the fact that $\langle w, \rvz \rangle \sim \gN(0,1)$ for any $\|w\|=1$. Hence,
    \begin{align}
       \norm{\E [ \rvz f( \rvy ) \big| \rvx ]}_{L^r} &=  \norm{ g(\rvx) }_{L^r} \\
       &= \E[ \| g(\rvx) \|^r]^{1/r} \\
       &\leq \E\left[ c_{r'}^r \cdot \E[ \lvert f(\rvy) \rvert^r \big| \rvx] \right]^{1/r} \\
       &= c_{r'} \cdot \E[ \lvert f(\rvy) \rvert^r ]^{1/r}.
    \end{align}
\end{proof}

\begin{lemma}
\label{lem:score-hessian-bounds}
Let $p$ be any probability distribution on $\sR^d$, let $\rvx\sim p$ and let $\rvy=a\rvx+\sigma\rvz\sim p_\epsilon$, where $\rvz\sim\gN(0, \mathbf{I})$ is independent of $\rvx$. Choose any $R\ge0$ such that $p(\{x:\norm{x}\le R\})\ge\tfrac12$ and define $K_R(y):=(\norm{y}+aR)/\sigma$. Then, for all $y\in\sR^d$,
\begin{align}
    \norm{\nabla \log p_{\epsilon}(y)}\le\frac{K_R(y)+2}{\sigma},
    \qquad
    \norm{\nabla^2\log p_\epsilon(y)}_{\rm op}\le\frac{1+(K_R(y)+2)^2}{\sigma^2}.
    \label{eq:score-hessian-bounds}
\end{align}
\end{lemma}

\begin{proof}
Fix $y\in\sR^d$ and denote $K=K_R(y)$. Let $u(x):=\norm{y-ax}/\sigma$. The conditional law of $\rvx$ given $\rvy=y$, denoted by $\pi$, is
\begin{align}
    \pi(dx):=\frac{e^{-u(x)^2/2}\,p(dx)}{Z},
    \qquad
    Z:=\int e^{-u^2/2}\,dp .
\end{align}
On the set $\{x:\norm{x}\le R\}$, we have $u\le K$, and hence $Z\ge\tfrac12e^{-K^2/2}$ by the choice of $R$. Moreover, for $u\ge K+1$ we have $u^2-K^2\ge u^2-(u-1)^2=2u-1$, and hence
\begin{align}
    \E_\pi[u^2] &= \frac1Z \int u^2 e^{-u^2/2} dp \nonumber \\
    &=  \frac1Z \int_{\{ u < K+1\}} u^2 e^{-u^2/2} dp \nonumber + \frac1Z \int_{\{ u \geq K+1\}} u^2 e^{-u^2/2} dp \nonumber\\
    &\le(K+1)^2+\frac1Z\int_{\{u>K+1\}}u^2e^{-u^2/2}\,dp \nonumber \\
    &\le(K+1)^2+2\sup_{u>K+1}u^2e^{-(u^2-K^2)/2} \quad \text{(since $Z \geq \frac12 e^{-K^2/2} $)}\nonumber\\
    &\le(K+1)^2+2\sup_{u>0}u^2e^{-u+1/2}
    =(K+1)^2+8e^{-3/2}
    \le(K+2)^2,
    \label{eq:ent-posterior-moment}
\end{align}
where the supremum of $u^2 e^{-u + \frac12} $ is achieved at $u=2$ (yielding the upper bound $4e^{-3/2}$), and the last inequality is because $8e^{-3/2} \leq 3 \leq 2K + 3 = (K+2)^2 - (K+1)^2 $.

Let $\zeta:=(y-a\rvx)/\sigma$ with $\rvx\sim\pi$ (i.e., $\zeta $ is a random vector), so that $\norm{\zeta}=u(\rvx)$. In terms of $\zeta$, the first-order Tweedie formula (Lemma~\ref{lem:first-order-tweedie}) and second-order Tweedie (Lemma~\ref{lem:second-order-tweedie}) give
\begin{align}
    s_p(y)=-\frac1\sigma\E_\pi[\zeta],
    \qquad
    \nabla^2\log p_\epsilon(y)=-\frac1{\sigma^2}\mathbf{I}+\frac1{\sigma^2}\Cov_\pi(\zeta).
\end{align}
Since $\norm{\E_\pi[\zeta]}\le\E_\pi[u]\le\E_\pi[u^2]^{1/2}$ and $\norm{\Cov_\pi(\zeta)}_{\rm op}\le\E_\pi[u^2]$, \eqref{eq:ent-posterior-moment} gives us the desired bounds in \eqref{eq:score-hessian-bounds}.
\end{proof}

\begin{lemma}
    \label{lem:operator-norm-bound}
    Define
    \begin{align}
        J_p(x) := \nabla_x g(x,p) = a \cdot \E_{\rvz \sim q}[\nabla^2 \log p_{\epsilon}(ax + \sigma \rvz) ].
    \end{align}
    Then, for any $\rvx \sim p$ and $r \geq 2$, we have
    \begin{align}
        \E[\|J_p(\rvx)\|_{\rm op}^r]^{1/r}
        \leq\frac{a\sqrt d}{\sigma^2}c_rc_{r'} \leq \frac{a}{\sigma^2} \sqrt{dr} 
        \qquad r'=\frac{r}{r-1},
    \end{align}
    where $ \| A \|_{\rm op}$ denotes the operator norm of a matrix, defined by $\norm{A}_{\rm op} := \sup_{x \neq 0} \frac{\|Ax\|}{\|x\|}$.
\end{lemma}
\begin{proof}
    Let $s_{p,i}(x), i=1, \hdots d $ denote the components of the smoothed score $s_p(x)=\nabla \log p_{\epsilon}(x)$. Then, since the Hessian is symmetric, we have
    \begin{align}
        ( J_p(x))_{ij} &= a \cdot \E[ \partial_i s_{p,j}(ax + \sigma \rvz) ] \\
        &= \frac{a}{\sigma} \cdot \E[\partial_{z_i} s'_{p,j}(\rvz)] \qquad (s'_{p,i}(z):= s_{p,i}(ax + \sigma z)) \\
        &= \frac{a}{\sigma} \cdot \E[ \rz_i s'_{p,j}(\rvz)] \\
        &= \frac{a}{\sigma} \cdot \E[\rz_i s_{p,j}(ax + \sigma \rvz) ],
    \end{align}
    where in the third step we used the Gaussian integration by parts (Lemma~\ref{lem:gaussian-ibp}), which is justified since we established in Lemma~\ref{lem:score-hessian-bounds} that $\nabla \log p_{\epsilon} (y)$ and $\nabla^2 \log p_{\epsilon} (y)$ have at most polynomial growth in $y$. Hence, if $e_i, i=1, \hdots d$ denote the canonical basis vectors in $\sR^d$, we have for all $j$
    \begin{align}
        J_p(x) e_j = \frac{a}{\sigma} \E[ \rvz s_{p,j}(ax + \sigma \rvz)].
    \end{align}
    Now, by Tweedie's formula we have
    \begin{align}
        s_p(y) = \frac{1}{\sigma}\E[-\rvz | \rvy=y],
    \end{align}
    and hence using conditional Jensen's inequality we obtain
    \begin{align}
        \E[ |s_{p,j}(\rvy)|^r] &\leq \sigma^{-r}\E[ |\rz_j|^r] = \sigma^{-r} \cdot c_r^r. 
    \end{align}
    Hence, using Lemma~\ref{lem:conditional-expectation-estimate} we have
    \begin{align}
        \|J_p(\rvx)e_j\|_{L^r}
        &\leq\frac a\sigma c_{r'}\E[|s_{p,j}(\rvy)|^r]^{1/r}
         \leq\frac a{\sigma^2}c_{r'}c_r.
    \end{align}
    Finally, we note that for a matrix $A$, its squared operator norm is upper bounded by its squared Frobenius norm, which is given by the sum of the squared column norms (i.e., $\norm{A}_{\rm op}^2 \leq \sum_i \|Ae_i\|^2$). Using this, we obtain
    \begin{align}
        \E[\|J_p(\rvx)\|_{\rm op}^r]^{2/r}
        &\leq\E\left[\left(\sum_{j=1}^d\|J_p(\rvx)e_j\|^2\right)^{r/2}\right]^{2/r}\\
        &\leq\sum_{j=1}^d\E[\|J_p(\rvx)e_j\|^r]^{2/r}
        \leq d\left(\frac a{\sigma^2}c_rc_{r'}\right)^2,
    \end{align}
    where in the second step we used Minkowski's inequality for the $L^{r/2}$ norm (which is valid since $r/2 \geq 1$). Taking square root on both sides and noting that $c_r \leq \sqrt{r}$ from Lemma~\ref{lem:gaussian-moment-bounds} and $c_{r'} \leq c_2 = 1$ gives us the desired inequality.
\end{proof}

\begin{lemma}
    \label{lem:joint-derivative-of-g}
    Let $\rvx,\widetilde\rvx$ be two random vectors, such that $\rvx - \widetilde\rvx \in L^2$. Define
    \begin{align}
        \rvh:=\widetilde\rvx-\rvx,\qquad
        \rvx_\theta:=\rvx+\theta\rvh,\qquad
        p_\theta:=p_{\rvx_\theta},\qquad 0\leq\theta\leq1.
    \end{align}
    Let $\rvz\sim q$ be independent of $(\rvx,\widetilde\rvx)$ (therefore making $\rvz$ independent of all $\rvx_\theta$), and write
    \begin{align}
        \rvy_\theta:=a\rvx_\theta+\sigma\rvz,\qquad
        f_\theta(y):=\E[\langle\rvh,\rvz\rangle\mid\rvy_\theta=y].
        \label{eq:fsm-ftheta}
    \end{align}
    Then
    \begin{align}
        \frac{d}{d\theta}g(\rvx_\theta,p_\theta)
        =J_{p_\theta}(\rvx_\theta)\rvh
        +\frac a{\sigma^2}\E_{\rvz}[\rvz f_\theta(a\rvx_\theta+\sigma\rvz)],
        \label{eq:fsm-joint-derivative}
    \end{align}
    where $J_p(x)$ is defined in Lemma~\ref{lem:operator-norm-bound}.
\end{lemma}
\begin{proof}
    We have
    \begin{align}
        &g(\rvx_\theta, p_\theta) = \E_{\rvz}[\nabla \log p_{\theta, \epsilon} ( a \rvx_\theta + \sigma \rvz) ] = \E_{\rvz}[s_{p_\theta}( a \rvx_\theta + \sigma \rvz) ], 
    \end{align}
    and hence  
    \begin{align}
        \frac{d}{d\theta} g(\rvx_\theta, p_\theta) &= \E_{\rvz}[(\partial_\theta s_{p_\theta})( a\rvx_\theta + \sigma \rvz) + \nabla s_{p_\theta}(a \rvx_\theta + \sigma \rvz)(a \rvh)]
        \label{eq:fsm-under-expectation}\\
        &= \E_{\rvz}[(\partial_\theta s_{p_\theta})( a\rvx_\theta + \sigma \rvz)] + J_{p_\theta}(\rvx_\theta) \rvh.
    \end{align}
    Now, we have
    \begin{align}
        p_{\theta,\epsilon}(y)&=\E[\phi_\sigma(y-a\rvx_\theta)],
    \end{align}
    where $\phi_\sigma(u) = (2 \pi \sigma^2)^{-d/2} \cdot \exp( - \|u\|^2 / 2\sigma^2)$ denotes the density of $\gN(0, \sigma^2 \mathbf{I})$. Hence,
    \begin{align}
        &\partial_\theta\phi_\sigma(y-a\rvx_\theta)
        =\frac a{\sigma^2}\langle\rvh,y-a\rvx_\theta\rangle
        \phi_\sigma(y-a\rvx_\theta),\\
        \implies &\partial_\theta p_{\theta,\epsilon}(y)
        =\frac{a}{\sigma^2} \E\left[
        \left\langle\rvh,y-a\rvx_\theta\right\rangle
        \phi_\sigma(y-a\rvx_\theta)\right]
        \label{eq:fsm-density-derivative}\\
        \implies &\partial_\theta \log p_{\theta, \epsilon}(y)= \frac{\partial_\theta p_{\theta,\epsilon}(y)}{p_{\theta,\epsilon}(y)} = \frac{\frac{a}{\sigma^2} \E\left[
        \left\langle\rvh,y-a\rvx_\theta\right\rangle
        \phi_\sigma(y-a\rvx_\theta)\right]  }{\E[\phi_\sigma(y-a\rvx_\theta)]} = \frac{a}{\sigma} f_\theta(y).
    \end{align}
    Hence,
    \begin{align}
        \partial_\theta s_{p_\theta}(y) &= \partial_\theta \nabla_y \log p_{\theta, \epsilon}(y) \\
        &= \nabla_y \partial_\theta \log p_{\theta, \epsilon}(y)
        \label{eq:fsm-swap-derivatives}\\
        &= \frac{a}{\sigma} \nabla f_\theta(y).
    \end{align}
    Plugging this in the formula for $\frac{d}{d \theta} g(\rvx_\theta, p_\theta)$ we have
    \begin{align}
        \frac{d}{d\theta} g(\rvx_\theta, p_\theta) &= \frac{a}{\sigma}\E_{\rvz}[\nabla f_\theta( a\rvx_\theta + \sigma \rvz)] + J_{p_\theta}(\rvx_\theta) \rvh \\
        &= \frac{a}{\sigma^2} \E_{\rvz}[ \rvz f_\theta( a\rvx_\theta + \sigma \rvz)] + J_{p_\theta}(\rvx_\theta) \rvh,
        \label{eq:fsm-ibp}
    \end{align}
    where we used Gaussian integration by parts (Lemma~\ref{lem:gaussian-ibp}) in the final step. We justify the differentiations and the integration by parts in Appendix~\ref{app:joint-derivative-justifications}.
\end{proof}

\begin{lemma}
    \label{lem:joint-estimate-using-higher-moment}
    Let $r,s\geq2$ and $u<\infty$ satisfy $1/r=1/s+1/u$. Let $\rvx,\widetilde\rvx$ be two random vectors with laws $p,\widetilde p$ respectively, and suppose $\rvx - \widetilde{\rvx} \in L^u$. Then, we have
    \begin{align}
        \|g(\rvx,p)-g(\widetilde\rvx,\widetilde p)\|_{L^r}
        \leq\frac a{\sigma^2}(\sqrt{ds}+\sqrt r)
        \|\rvx-\widetilde\rvx\|_{L^u}.
    \end{align}
\end{lemma}
\begin{proof}
    Using the same definitions from Lemma~\ref{lem:joint-derivative-of-g}, we have
    \begin{align}
       g(\widetilde\rvx,\widetilde p) - g(\rvx,p) &= \int_0^1 \frac{d}{d \theta} g(\rvx_\theta, p_{\theta}) d \theta \\
       &= \int_0^1 \left( J_{p_\theta}(\rvx_\theta)\rvh
        +\frac a{\sigma^2}\E_{\rvz}[\rvz f_\theta(a\rvx_\theta+\sigma\rvz)] \right) d\theta,
    \end{align}
    and hence using Minkowski's inequality we have
    \begin{align}
        \norm{ g(\widetilde\rvx,\widetilde p) - g(\rvx,p)}_{L^r} \leq \int_0^1 \norm{ J_{p_\theta}(\rvx_\theta)\rvh }_{L^r} d\theta + \frac{a}{\sigma^2}\int_0^1 \norm{\E_{\rvz}[\rvz f_\theta(a\rvx_\theta+\sigma\rvz)]}_{L^r} d\theta.
    \end{align}
    Now, using H\"{o}lder's inequality and Lemma~\ref{lem:operator-norm-bound} we have
    \begin{align}
        \norm{J_{p_\theta}(\rvx_\theta)\rvh}_{L^r} &\leq \norm{\norm{J_{p_\theta}(\rvx_\theta)}_{\rm op} \cdot \norm{\rvh}}_{L^r} \\
        &\leq \norm{\norm{J_{p_\theta}(\rvx_\theta)}_{\rm op}}_{L^s} \cdot \norm{\rvh}_{L^u} \\
        &\leq \frac{a}{\sigma^2} \sqrt{ds} \cdot  \norm{\rvh}_{L^u}
    \end{align}
    Next, using Lemma~\ref{lem:conditional-expectation-estimate} we have
    \begin{align}
        \norm{\E_{\rvz}[\rvz f_\theta(a\rvx_\theta+\sigma\rvz)]}_{L^r} &\leq c_{r'} \cdot \E[ | f_\theta(\rvy_\theta) |^r ]^{1/r}, \qquad r' = \frac{r}{r-1}
    \end{align}
    and noting that $f_\theta(y) = \E[ \langle \rvh, \rvz \rangle | \rvy_\theta = y]$, using conditional Jensen's inequality and the tower property we have
    \begin{align}
       \E[ | f_\theta(\rvy_\theta) |^r ]^{1/r} &\leq \E[ |\langle \rvh, \rvz \rangle|^r ]^{1/r} \\
       &= \E[ \E[|\langle \rvh, \rvz \rangle|^r | \rvh ] ]^{1/r} \\
       &= \E[ \|\rvh\|^r \cdot c_r^r ]^{1/r} \\
       &= c_r \cdot \norm{\rvh}_{L^r} \leq \sqrt{r} \cdot \norm{\rvh}_{L^r},
    \end{align}
    where we used that $\rvz$ is independent of $\rvh$, and that conditioned on $\rvh$, $\langle \rvh, \rvz \rangle$ is distributed as $\gN(0, \norm{\rvh}^2)$. Since $u \geq r$, we have $\norm{\rvh}_{L^r} \leq \norm{\rvh}_{L^u}$, and hence
    \begin{align}
      \norm{ g(\widetilde\rvx,\widetilde p) - g(\rvx,p)}_{L^r} &\leq \frac a{\sigma^2}(\sqrt{ds}+\sqrt r) \| \rvh \|_{L^u} \\
      &= \frac a{\sigma^2}(\sqrt{ds}+\sqrt r) \|\rvx-\widetilde\rvx\|_{L^u},
    \end{align}
    as desired.
\end{proof}

\begin{lemma}
    \label{lem:picard-iterates-cauchy}
    Let $\rvx^{n}_t$ denote the semi-implicit Picard iterates defined in \eqref{eq:corrected-picard-integral-form}, and suppose that the initial condition $\rvx_0 \sim p_0$ has finite second moment (i.e., $\E[ \norm{ \rvx_0}^2 ] < \infty$). Then, there exists a continuous trajectory $\rvx_t$ such that for any $T > 0$,
    \begin{align}
        \E[ \sup_{0 \leq t \leq T} \norm{  \rvx^n_t - \rvx_t }^2]^{1/2} \leq  \frac{\sigma}{a} \left( \frac{1}{2} \right)^{n-1}  \text{ for all } n \geq 4eC^2T^2
    \end{align}
    where $C :=  \frac{2a^2}{\sigma^2} \sqrt{2de}$, and consequently, 
    \begin{align}
       \lim_{n \rightarrow \infty} \E[ \sup_{0 \leq t \leq T} \norm{ \rvx^n_t - \rvx_t }^2]^{1/2} = 0.
    \end{align}
\end{lemma}
\begin{proof}
    We first show by induction that $\rvx^n_t \in L^2(\Omega; C( [0,T]; \sR^d))$ for all $n$. The initial trajectory is $\rvx^0_t = \rvx_0$ and since $\E[\norm{\rvx_0}^2] < \infty$, we have $\rvx^0_t \in  L^2(\Omega; C( [0,T]; \sR^d))$. Now suppose that $\rvx^n_t \in  L^2(\Omega; C( [0,T]; \sR^d))$. Then, from \eqref{eq:corrected-picard-integral-form} we have for all $ t \in [0,T]$:
    \begin{align}
        \norm{\rvx^{n+1}_t} &\leq e^{-a^2 t} \norm{\rvx_0} + a \int_0^t e^{a^2(s-t)} \norm{ g(\rvx^n_s, p^n_s) }ds \\
        &\leq \norm{\rvx_0} + a \int_0^T \norm{ g(\rvx^n_s, p^n_s) }ds \\
        \implies \sup_{t \leq T} \norm{\rvx^{n+1}_t} &\leq \norm{\rvx_0} + a \int_0^T \norm{ g(\rvx^n_s, p^n_s) }ds
    \end{align}
    and hence applying Minkowski's inequality for $L^2$ norm we obtain
    \begin{align}
        \E\left[ \sup_{t \leq T} \norm{\rvx^{n+1}_t}^2 \right]^{1/2} &\leq  \E[\norm{\rvx_0}^2]^{1/2} + a \int_0^T \E[\norm{ g(\rvx^n_s, p^n_s) }^2]^{1/2}ds \\
        &\leq \E[\norm{\rvx_0}^2]^{1/2} + \frac{a m_{d,2}}{\sigma}T< \infty,
    \end{align}
    where in the last step we used Lemma~\ref{lem:score-g-moment-estimates}. Hence, $\rvx^{n+1}_t \in  L^2(\Omega; C( [0,T]; \sR^d))$, and by induction we have $\rvx^n_t \in L^2(\Omega; C( [0,T]; \sR^d))$ for all $n$.
    
    Next, we show that $\sup_{t' \leq t} \norm{\rvx^{n+1}_{t'} - \rvx^n_{t'}} \in L^r $ for all $n \geq 1$ and for any $r \geq 1$. We have
    \begin{align}
        &\rvx^{n+1}_t - \rvx^n_t = -a \int_0^t e^{a^2(s-t)} ( g(\rvx^n_s, p^n_s) - g(\rvx^{n-1}_s , p^{n-1}_s ) ) ds \\
        \implies &\norm{\rvx^{n+1}_t - \rvx^n_t} \leq a \int_0^t \norm{ g(\rvx^n_s, p^n_s) - g(\rvx^{n-1}_s , p^{n-1}_s ) } ds
    \end{align}
    where we used $e^{a^2(s-t)} \leq 1$ inside the integral. In particular, we note that the right hand side is an upper bound for any $ \norm{ \rvx^{n+1}_{t'} - \rvx^n_{t'}}$ where $t' \leq t$. Thus, we have
    \begin{align}
        \sup_{0 \leq t' \leq t}\norm{\rvx^{n+1}_{t'} - \rvx^n_{t'}} \leq  a \int_0^t \norm{ g(\rvx^n_s, p^n_s) - g(\rvx^{n-1}_s , p^{n-1}_s ) } ds,
    \end{align}
    and applying Minkowski's inequality for the $L^r$ norm gives
    \begin{align}
        \E \left[ \sup_{0 \leq t' \leq t}\norm{\rvx^{n+1}_{t'} - \rvx^n_{t'}}^r \right]^{1/r} &\leq  a \int_0^t \E \left[ \norm{ g(\rvx^n_s, p^n_s) - g(\rvx^{n-1}_s , p^{n-1}_s ) }^r \right]^{1/r} ds \\
        &= a \int_0^t  \norm{ g(\rvx^n_s, p^n_s) - g(\rvx^{n-1}_s , p^{n-1}_s ) }_{L^r} ds \\
                 &\leq a \int_0^t \big(  \norm{ g(\rvx^n_s, p^n_s)}_{L^r} + \norm{g(\rvx^{n-1}_s , p^{n-1}_s ) }_{L^r} \big) ds \\
         &\leq \frac{2a m_{d,r}}{\sigma}t < \infty,
    \end{align}
    where in the last line we used Lemma~\ref{lem:score-g-moment-estimates}. Hence,  $\sup_{t' \leq t} \norm{\rvx^{n+1}_{t'} - \rvx^n_{t'}} \in L^r $.
    
    Denoting
    \begin{align}
        \gD_{n,r}(t) := \E \left[ \sup_{0 \leq t' \leq t}\norm{\rvx^{n+1}_{t'} - \rvx^n_{t'}}^r \right]^{1/r},
    \end{align}
     then we have for any $n \geq 1$,
     \begin{align}
         \gD_{n,r}(t)
         &\leq \frac{2a m_{d,r}}{\sigma}t.
         \label{eq:D_nr_bound}
     \end{align}
     
     Now, we define a sequence $r_j, j = 1, \hdots n$ by the recurrence
     \begin{align}
         r_1 &= 2n, \\
         \frac{1}{r_{j}} &= \frac{1}{2n} + \frac{1}{r_{j-1}}, \qquad j \geq 2
     \end{align}
     or equivalently $r_j = \frac{2n}{j } $. In particular, we have $r_n = 2$. Now, for any $2 \leq j \leq n$ we have
    \begin{align}
        \gD_{j, r_j}(t) &\leq a \int_0^t  \norm{ g(\rvx^j_s, p^j_s) - g(\rvx^{j-1}_s , p^{j-1}_s ) }_{L^{r_j}} ds \\
        &\leq \frac{a^2}{\sigma^2} (\sqrt{2nd} + \sqrt{r_j}) \int_0^t \norm{\rvx^{j}_s - \rvx^{j-1}_s}_{L^{r_{j-1}}} ds  \\
        &\leq \frac{2a^2}{\sigma^2}\sqrt{2nd} \cdot \int_0^t \gD_{j-1, r_{j-1}}(s) ds,
    \end{align}
    where in the second line we used Lemma~\ref{lem:joint-estimate-using-higher-moment}, and in the last line we used $r_j \leq 2n \leq 2nd$, and $ \norm{\rvx^{j}_s - \rvx^{j-1}_s} \leq \sup_{s' \leq s} \norm{\rvx^{j}_{s'} - \rvx^{j-1}_{s'}} \implies \norm{\rvx^{j}_s - \rvx^{j-1}_s}_{L^{r_{j-1}}} \leq \gD_{j-1, r_{j-1}}(s)$.

    Denoting $C_1 := \frac{2a^2}{\sigma^2} \sqrt{d}$ and $\delta_j(t) := \gD_{j, r_j}(t)$ we have for all $2 \leq j \leq n$,
    \begin{align}
        \delta_j(t) \leq C_1 \sqrt{2n} \cdot \int_0^t \delta_{j-1}(s) ds,
    \end{align}
    and from \eqref{eq:D_nr_bound} we have $\delta_1(t) \leq \frac{2a m_{d,2n}}{\sigma}t \leq \frac{2a \sqrt{2nd}}{\sigma} t := C_2 t $. Thus, we can show by induction that
    \begin{align}
        \delta_j(t) \leq \frac{C_2}{C_1 \sqrt{2n}} \cdot \frac{(C_1 \sqrt{2n} \cdot t)^j}{j!} = \frac{\sigma}{a}\frac{(C_1 \sqrt{2n} \cdot t)^j}{j!} , \qquad j = 1, \hdots n
    \end{align}
    and hence
    \begin{align}
         \E \left[ \sup_{0 \leq t' \leq t}\norm{\rvx^{n+1}_{t'} - \rvx^n_{t'}}^2\right]^{1/2} =\gD_{n, 2}(t) = \delta_n(t) \leq \frac{\sigma}{a}\frac{(C_1 \sqrt{2n} \cdot t)^n}{n!}.
    \end{align}
    We use the fact that $n! \geq (n/e)^n$ to write
    \begin{align}
        \frac{(C_1 \sqrt{2n} \cdot t)^n}{n!} &= \frac{(C_1 \sqrt{2n} \cdot t)^n}{\sqrt{n!}} \cdot \frac{1}{\sqrt{n!}} \\
        &\leq \left( \frac{C_1 \sqrt{e} \cdot \sqrt{2n} \cdot t}{ \sqrt{n}} \right)^n \cdot \frac{1} {\sqrt{n!}} \\
        &= \frac{(C_3 t)^n}{\sqrt{n!}}, \qquad C_3 := C_1 \sqrt{2e},
    \end{align}
    and hence
    \begin{align}
         \E \left[ \sup_{0 \leq t' \leq t}\norm{\rvx^{n+1}_{t'} - \rvx^n_{t'}}^2 \right]^{1/2} \leq \frac{\sigma}{a} \cdot \frac{(C_3 t)^n}{\sqrt{n!}}
    \end{align}
    Now, for any $m > n$, we have
    \begin{align}
        \sup_{0 \leq t' \leq T}\norm{\rvx^{m}_{t'} - \rvx^n_{t'}} &\leq \sum_{k = n}^{m-1} \sup_{0 \leq t' \leq T}\norm{\rvx^{k+1}_{t'} - \rvx^{k}_{t'}} \\
        \implies \E[ \sup_{0 \leq t' \leq T}\norm{\rvx^{m}_{t'} - \rvx^n_{t'}}^2 ]^{1/2} &\leq \sum_{k = n}^{m-1} \E[ \sup_{0 \leq t' \leq T}\norm{\rvx^{k+1}_{t'} - \rvx^{k}_{t'}}^2 ]^{1/2} \\
        &\leq \sum_{k = n}^\infty \E[ \sup_{0 \leq t' \leq T}\norm{\rvx^{k+1}_{t'} - \rvx^{k}_{t'}}^2 ]^{1/2} \\
        &\leq \sum_{k = n}^\infty \frac{\sigma}{a}\frac{(C_3 T)^k}{\sqrt{k!}},
    \end{align}
    and we note that the tail sum of the above series converges to $0$ (because by the ratio test, the ratio between the $k$th and $(k+1)$th terms is $\frac{C_3 T}{\sqrt{k+1}} \rightarrow 0$ as $k \rightarrow \infty$). 
    
    Thus, the iterates $\rvx^n_t$ form a Cauchy sequence in $L^2(\Omega; C([0,T]; \sR^d))$. Since $L^2(\Omega; C([0,T]; \sR^d))$ is complete, there exists a trajectory $\rvx_t \in L^2(\Omega; C([0,T]; \sR^d))$ such that
    \begin{align}
        \norm{\rvx^n  - \rvx}_{L^2} := \E[ \sup_{0\leq t' \leq T} \| \rvx^n_{t'} - \rvx_{t'} \|^2 ]^{1/2} \rightarrow 0, \qquad \text{as } n\rightarrow \infty.
    \end{align}
    Furthermore, for a given $n$ we have
    \begin{align}
        \norm{\rvx^n  - \rvx}_{L^2} &\leq \norm{\rvx^n  - \rvx^m}_{L^2} + \norm{\rvx^m  - \rvx}_{L^2} \\
        &\leq \left( \sum_{k = n}^\infty  \frac{\sigma}{a}\frac{(C_3 T)^k}{\sqrt{k!}} \right) + \norm{\rvx^m  - \rvx}_{L^2} ,
    \end{align}
    and taking $m \rightarrow \infty$ gives
    \begin{align}
        \norm{\rvx^n  - \rvx}_{L^2} &\leq  \sum_{k = n}^\infty  \frac{\sigma}{a}\frac{(C_3 T)^k}{\sqrt{k!}},
    \end{align}
    where 
    \begin{align}
        C_3 = C_1 \sqrt{2e} = \frac{2a^2}{\sigma^2} \sqrt{2de}.
    \end{align}
    We now use the fact that $k! \geq (k/e)^k$ for all $k \geq 1$ to get
    \begin{align}
        \norm{\rvx^n  - \rvx}_{L^2} &\leq \sum_{k = n}^\infty  \frac{\sigma}{a} \left( \frac{\sqrt{e} C_3 T}{\sqrt{k}} \right)^k,
    \end{align}
    and hence, if $\sqrt{n} \geq  2 \sqrt{e}C_3 T$ (equivalently $ n \geq 4e C_3^2 T^2$), we have
    \begin{align}
        \norm{\rvx^n  - \rvx}_{L^2} &\leq \sum_{k = n}^\infty  \frac{\sigma}{a} \left( \frac{1}{2} \right)^k = \frac{\sigma}{a}\cdot \left( \frac{1}{2}\right)^{n-1}.
    \end{align}
\end{proof}

\begin{lemma}
    \label{lem:fixed-point-satisfies-integral-equation}
    The limiting trajectory $\rvx_t$ satisfies the integral equation
    \begin{align}
        \rvx_t = e^{-a^2 t} \rvx_0 - a \int_0^t e^{a^2(s-t)} g(\rvx_s, p_s) ds
    \end{align}
    almost surely for all $t \in [0,T]$. Consequently, by multiplying with $e^{a^2 t}$ and differentiating with respect to $t$, we have that $\rvx_t$ satisfies the WGF \eqref{wgf_ode}.
\end{lemma}
\begin{proof}
    Let
    \begin{align}
        \rvr_t := \rvx_t - e^{-a^2 t} \rvx_0 + a \int_0^t e^{a^2(s-t)} g(\rvx_s, p_s) ds.
    \end{align}
    Then, we have
    \begin{align}
        \rvr_t 
        &= \rvx_t - \rvx^{n+1}_t + a  \int_0^t e^{a^2(s-t)} \big( g(\rvx_s, p_s) - g(\rvx^n_s, p^n_s) \big) ds \\
        \implies \norm{\rvr_t}
        &\leq  \norm{\rvx_t - \rvx^{n+1}_t} + a  \int_0^t e^{a^2(s-t)} \norm{\big( g(\rvx_s, p_s) - g(\rvx^n_s, p^n_s) \big) } ds \\
        &\leq \norm{\rvx_t - \rvx^{n+1}_t} + a  \int_0^T \norm{\big( g(\rvx_s, p_s) - g(\rvx^n_s, p^n_s) \big) } ds \\
        \implies \sup_{0\leq t \leq T}\norm{\rvr_t}
        &\leq  \sup_{0\leq t \leq T}\norm{\rvx_t - \rvx^{n+1}_t} + a  \int_0^T \norm{\big( g(\rvx_s, p_s) - g(\rvx^n_s, p^n_s) \big) } ds \\
        \implies \E[ \sup_{0\leq t \leq T}\norm{\rvr_t}^2 ]^{1/2}
        &\leq  \E[\sup_{0\leq t \leq T}\norm{\rvx_t - \rvx^{n+1}_t}^2]^{1/2} + a  \int_0^T \norm{ g(\rvx_s, p_s) - g(\rvx^n_s, p^n_s)  }_{L^2} ds. 
        \label{eq:xt-integral-residual-bound}
    \end{align}
    Now, the first term $ \E[\sup_{0\leq t \leq T}\norm{\rvx_t - \rvx^{n+1}_t}^2]^{1/2} $ in the RHS converges to $0$ as $n \rightarrow \infty$. We need to show the same for the second term.

    Since $\rvx^n \rightarrow \rvx$ in $L^2$ (where we denote $\rvx^n := \rvx^n_t$ and $\rvx := \rvx_t$), there exists a subsequence $n_j$ such that $\rvx^{n_j} \rightarrow \rvx$ almost surely, uniformly in $t \in [0,T]$. Hence, for any $n \geq 1$,
    \begin{align}
        \sup_{t\leq T}\norm{\rvx^n_t - \rvx^{n_j}_t}^4 \rightarrow \sup_{t\leq T}\norm{\rvx^n_t - \rvx_t}^4, \quad \text{ as } j \rightarrow \infty, 
    \end{align}
    and hence by Fatou's lemma,
    \begin{align}
         \E\left[\sup_{t\leq T}\norm{\rvx^n_t - \rvx_t}^4 \right] &\leq \lim\inf_j\E\left[\sup_{t\leq T}\norm{\rvx^n_t - \rvx^{n_j}_t}^4 \right] \\
         \implies \E\left[\sup_{t\leq T}\norm{\rvx^n_t - \rvx_t}^4 \right]^{1/4} &\leq \lim\inf_j\E\left[\sup_{t\leq T}\norm{\rvx^n_t - \rvx^{n_j}_t}^4 \right]^{1/4} \\
         &\leq \lim\inf_j \int_0^T a \norm{ g(\rvx^{n-1}_s, p^{n-1}_s) - g(\rvx^{n_j-1}_s, p^{n_j-1}_s)}_{L^4} ds \\
         &\leq \frac{2a m_{d,4}}{\sigma}T,
    \end{align}
    where we used Lemma~\ref{lem:score-g-moment-estimates}.

    Denoting $\rvu_n = \sup_{t\leq T}\norm{\rvx^n_t - \rvx_t}$, we thus have $ \norm{\rvu_n}_{L^4} = \E[ \rvu_n^4 ]^{1/4}\leq \frac{2a m_{d,4}T}{\sigma}$ for all $n \geq 1$. We also have $ \norm{\rvu_n}_{L^2} \rightarrow 0$ as $n \rightarrow \infty$. Thus,
    \begin{align}
        \norm{ \rvu_n }_{L^3} &= \E[ \rvu_n^3]^{1/3} \\
        &= \E[ \rvu_n \cdot \rvu_n^2]^{1/3} \\
        &\leq \E[ \rvu_n^2 ]^{1/6} \cdot \E[\rvu_n^4]^{1/6} \rightarrow 0 \quad \text{ as } n \rightarrow \infty.
    \end{align}
    Now, applying Lemma~\ref{lem:joint-estimate-using-higher-moment} with $r=2, s= 6$ and $u = 3$ gives
    \begin{align}
         \norm{ g(\rvx_s, p_s) - g(\rvx^n_s, p^n_s)  }_{L^2} \leq L \cdot \norm{ \rvx^n_s - \rvx_s }_{L^3} \leq L \cdot \norm{\rvu_n}_{L^3}, 
    \end{align}
    where $L = \frac{a}{\sigma^2}(\sqrt{6d}+\sqrt{2})$. Thus,
    \begin{align}
        a  \int_0^T \norm{ g(\rvx_s, p_s) - g(\rvx^n_s, p^n_s)  }_{L^2} ds \leq aTL \norm{ \rvu_n}_{L^3} \rightarrow 0 \quad \text{ as } n \rightarrow \infty,
    \end{align}
    and hence both terms on the RHS of \eqref{eq:xt-integral-residual-bound} converge to $0$ as $n \rightarrow \infty$. Since the LHS does not depend on $n$, we have $\E[\sup_{0\leq t \leq T}\norm{\rvr_t}^2] = 0 $, and hence $\sup_{t \leq T} \| \rvr_t \| = 0$ almost surely.

    Therefore, $\rvr_t =\rvx_t - e^{-a^2 t} \rvx_0 + a \int_0^t e^{a^2(s-t)} g(\rvx_s, p_s) ds = 0$ simultaneously for all $t \in [0,T]$, almost surely.
\end{proof}

\subsection{Justification of the Steps in Lemma~\ref{lem:joint-derivative-of-g}}
\label{app:joint-derivative-justifications}

We first extend $\rvx_\theta=\rvx+\theta\rvh$ to all $\theta\in\sR$ so that we can also differentiate at the endpoints of $[0,1]$.

\textbf{\Eqref{eq:fsm-density-derivative}.}
Fix $y\in\sR^d$ and write $\rvu_\theta:=y-a\rvx_\theta$. For $\delta\ne0$, the mean value theorem gives, for some $t\in(0,1)$,
\begin{align}
    \left|\frac{\phi_\sigma(\rvu_{\theta+\delta})-\phi_\sigma(\rvu_\theta)}{\delta}\right|
    &=a\left|\langle\rvh,\nabla\phi_\sigma(\rvu_{\theta+t\delta})\rangle\right|
    \leq a\norm{\nabla\phi_\sigma}_\infty\norm{\rvh}.
\end{align}
The Gaussian density has bounded gradient and $\rvh\in L^2\subset L^1$. Thus the bound is integrable and independent of $\theta$ and $\delta$, so dominated convergence gives~\eqref{eq:fsm-density-derivative}.

\textbf{\Eqref{eq:fsm-swap-derivatives}.}
With $\rvu_\theta:=y-a\rvx_\theta$, we have
\begin{align}
    \nabla_y\phi_\sigma(\rvu_\theta)=-\frac{\rvu_\theta}{\sigma^2}\phi_\sigma(\rvu_\theta),
\end{align}
and since $\norm{u\phi_\sigma(u)}\leq C_1$ for some constant $C_1$, by dominated convergence we have
\begin{align}
    \nabla_y p_{\theta,\epsilon}(y)
    &=-\frac{1}{\sigma^2}\E[\rvu_\theta\phi_\sigma(\rvu_\theta)].
\end{align}
Hence,
\begin{align}
    \nabla_y\log p_{\theta,\epsilon}(y)
    &=\frac{\nabla_y p_{\theta,\epsilon}(y)}{p_{\theta,\epsilon}(y)}
    =-\frac{1}{\sigma^2}\frac{n(\theta)}{d(\theta)},
\end{align}
where $n(\theta):=\E[\rvu_\theta\phi_\sigma(\rvu_\theta)]$ and $d(\theta):=\E[\phi_\sigma(\rvu_\theta)]$. Now, since the derivatives of $\phi_\sigma(u)$ and $u\phi_\sigma(u)$ are bounded by a constant, using a dominated convergence argument similar to the one used to justify~\eqref{eq:fsm-density-derivative}, we have
\begin{align}
    n'(\theta)
    &=\E\left[\frac{d}{d\theta}\big(\rvu_\theta\phi_\sigma(\rvu_\theta)\big)\right]\\
    &=\E\left[-a\rvh\phi_\sigma(\rvu_\theta)
    +\frac{a\rvu_\theta}{\sigma^2}\langle\rvh,\rvu_\theta\rangle\phi_\sigma(\rvu_\theta)\right]
\end{align}
and
\begin{align}
    d'(\theta)=\frac{a}{\sigma^2}\E[\langle\rvh,\rvu_\theta\rangle\phi_\sigma(\rvu_\theta)].
\end{align}
Hence,
\begin{align}
    &\partial_\theta\nabla_y\log p_{\theta,\epsilon}(y) \nonumber\\
    &\quad=-\frac{1}{\sigma^2}\left(\frac{d(\theta)n'(\theta)-n(\theta)d'(\theta)}{d(\theta)^2}\right)\\
    &\quad=\frac{a}{\sigma^2}\left(
    \frac{\E[\rvh\phi_\sigma(\rvu_\theta)]}{\E[\phi_\sigma(\rvu_\theta)]}
    -\frac{1}{\sigma^2}\frac{\E[\langle\rvh,\rvu_\theta\rangle\rvu_\theta\phi_\sigma(\rvu_\theta)]}{\E[\phi_\sigma(\rvu_\theta)]}
    \right. \nonumber\\
    &\qquad\qquad\left.
    +\frac{1}{\sigma^2}\frac{\E[\rvu_\theta\phi_\sigma(\rvu_\theta)]}{\E[\phi_\sigma(\rvu_\theta)]}
    \cdot\frac{\E[\langle\rvh,\rvu_\theta\rangle\phi_\sigma(\rvu_\theta)]}{\E[\phi_\sigma(\rvu_\theta)]}
    \right).
\end{align}
Now, recall that given $\rvy_\theta=y$, we have $\rvz=\rvu_\theta/\sigma$ and the law of $(\rvx,\rvh)$ is its original law weighted by $\phi_\sigma(\rvu_\theta)/\E[\phi_\sigma(\rvu_\theta)]$. Thus,
\begin{align}
    f_\theta(y)
    &=\frac{1}{\sigma}\frac{\E[\langle\rvh,\rvu_\theta\rangle\phi_\sigma(\rvu_\theta)]}{\E[\phi_\sigma(\rvu_\theta)]}
    =:\frac{1}{\sigma}\frac{N(y)}{D(y)},
\end{align}
where $N(y)$ and $D(y)$ denote the numerator and denominator of the ratio, respectively. Note that
\begin{align}
    \nabla_y\big(\langle\rvh,\rvu_\theta\rangle\phi_\sigma(\rvu_\theta)\big)
    &=\rvh\phi_\sigma(\rvu_\theta)
    -\langle\rvh,\rvu_\theta\rangle\frac{\rvu_\theta}{\sigma^2}\phi_\sigma(\rvu_\theta).
\end{align}
Hence,
\begin{align}
    &\norm{\nabla_y\big(\langle\rvh,\rvu_\theta\rangle\phi_\sigma(\rvu_\theta)\big)} \nonumber\\
    &\quad\leq \norm{\rvh}\phi_\sigma(\rvu_\theta)
    +|\langle\rvh,\rvu_\theta\rangle|\frac{\norm{\rvu_\theta}\phi_\sigma(\rvu_\theta)}{\sigma^2}\\
    &\quad\leq C_0\norm{\rvh}+\norm{\rvh}\frac{\norm{\rvu_\theta}^2\phi_\sigma(\rvu_\theta)}{\sigma^2}\\
    &\quad\leq C_0\norm{\rvh}+C_2\norm{\rvh},
\end{align}
for some constants $C_0$ and $C_2$, and since $\norm{\rvh}$ is integrable, by dominated convergence we have
\begin{align}
    \nabla_y N(y)
    &=\E\left[\rvh\phi_\sigma(\rvu_\theta)
    -\frac{\langle\rvh,\rvu_\theta\rangle\rvu_\theta}{\sigma^2}\phi_\sigma(\rvu_\theta)\right].
\end{align}
Similarly,
\begin{align}
    \nabla_y D(y)=\E\left[-\frac{\rvu_\theta}{\sigma^2}\phi_\sigma(\rvu_\theta)\right].
\end{align}
Plugging these into
\begin{align}
    \nabla_y f_\theta(y)
    &=\frac{1}{\sigma}\left(\frac{\nabla_y N(y)}{D(y)}-\frac{N(y)}{D(y)^2}\nabla_y D(y)\right)
\end{align}
gives us
\begin{align}
    \partial_\theta\nabla_y\log p_{\theta,\epsilon}(y)
    =\frac{a}{\sigma}\nabla_y f_\theta(y)
    =\nabla_y\partial_\theta\log p_{\theta,\epsilon}(y),
\end{align}
as desired.

\textbf{\Eqref{eq:fsm-under-expectation}.}
With $\rvx_\theta$ defined for all $\theta\in\sR$, we need to show that
\begin{align}
    \frac{d}{d\theta}\E_{\rvz}[s_{p_\theta}(a\rvx_\theta+\sigma\rvz)]
    &=\E_{\rvz}\left[\frac{d}{d\theta}s_{p_\theta}(a\rvx_\theta+\sigma\rvz)\right].
\end{align}
Firstly, since $\rvx_\theta=\rvx+\theta\rvh$, we have $\norm{\rvx_\theta}\leq\norm{\rvx}+|\theta|\cdot\norm{\rvh}$. Choose $R_0$ such that $\Pr(\norm{\rvx}>R_0)\leq 1/4$ and $R_1$ such that $\Pr(\norm{\rvh}>R_1)\leq 1/4$. Then, by the union bound, we have
\begin{align}
    \Pr(\norm{\rvx}\leq R_0,\ \norm{\rvh}\leq R_1)\geq\tfrac12,
\end{align}
and hence, by letting $R:=R_0+2R_1$, we have $\norm{\rvx_\theta}\leq R$ on this event for all $|\theta|\leq 2$. Hence, $\Pr(\norm{\rvx_\theta}\leq R)\geq 1/2$ for all $|\theta|\leq 2$.

Now, since $\rvz$ is independent of $(\rvx,\rvh)$ and we only take expectation with respect to $\rvz$, we fix a realization $(x,h)$ of $(\rvx,\rvh)$ and write $x_\theta=x+\theta h$ for simplicity. We note that the same dominated convergence argument as above gives joint continuity in $(\theta,y)$ of $\partial_\theta s_{p_\theta}(y)$ and $\nabla_y s_{p_\theta}(y)$, since the first two derivatives of the Gaussian density are bounded and $\norm{\rvh}$ is integrable. Then,
\begin{align}
    \frac{d}{d\theta}s_{p_\theta}(ax_\theta+\sigma\rvz)
    &=\underbrace{(\partial_\theta s_{p_\theta})(ax_\theta+\sigma\rvz)}_{\text{Term 1}}
    +\underbrace{\nabla_y s_{p_\theta}(ax_\theta+\sigma\rvz)(ah)}_{\text{Term 2}}.
\end{align}
From Lemma~\ref{lem:score-hessian-bounds}, we have
\begin{align}
    &\norm{\nabla_y s_{p_\theta}(ax_\theta+\sigma\rvz)(ah)} \nonumber\\
    &\quad\leq \norm{\nabla_y s_{p_\theta}(ax_\theta+\sigma\rvz)}_{\rm op}\cdot a\norm{h}\\
    &\quad\leq \frac{1+\left(\frac{\norm{ax_\theta+\sigma\rvz}+aR}{\sigma}+2\right)^2}{\sigma^2}\cdot a\norm{h}\\
    &\quad\leq \left(A_1\norm{x_\theta}^2+A_2\norm{\rvz}^2+A_3\right)\norm{h}\\
    &\quad\leq \left(A_1(\norm{x}+2\norm{h})^2+A_2\norm{\rvz}^2+A_3\right)\norm{h}
    \qquad (|\theta|\leq 2),
\end{align}
for some constants $A_1,A_2,A_3$. The RHS is clearly integrable in $\rvz$ and independent of $\theta$.

Next, from before we have
\begin{align}
    &\partial_\theta s_{p_\theta}(y) \nonumber\\
    &\quad=\frac{a}{\sigma^2}\left(
    \frac{\E[\rvh\phi_\sigma(\rvu_\theta)]}{\E[\phi_\sigma(\rvu_\theta)]}
    -\frac{1}{\sigma^2}\frac{\E[\langle\rvh,\rvu_\theta\rangle\rvu_\theta\phi_\sigma(\rvu_\theta)]}{\E[\phi_\sigma(\rvu_\theta)]}
    \right. \nonumber\\
    &\qquad\qquad\left.
    +\frac{1}{\sigma^2}\frac{\E[\rvu_\theta\phi_\sigma(\rvu_\theta)]}{\E[\phi_\sigma(\rvu_\theta)]}
    \cdot\frac{\E[\langle\rvh,\rvu_\theta\rangle\phi_\sigma(\rvu_\theta)]}{\E[\phi_\sigma(\rvu_\theta)]}
    \right).
\end{align}
We now bound each of the three terms above. Firstly, we have
\begin{align}
    \norm{\frac{\E[\rvh\phi_\sigma(\rvu_\theta)]}{\E[\phi_\sigma(\rvu_\theta)]}}
    &\leq \frac{\E[\norm{\rvh}\phi_\sigma(\rvu_\theta)]}{\E[\phi_\sigma(\rvu_\theta)]}\\
    &\leq \E[\norm{\rvh}^2]^{1/2}\cdot
    \frac{\E[\phi_\sigma(\rvu_\theta)^2]^{1/2}}{\E[\phi_\sigma(\rvu_\theta)]}\\
    &\leq \norm{\rvh}_{L^2}\cdot
    \frac{\sqrt{\phi_\sigma(0)}}{\E[\phi_\sigma(\rvu_\theta)]^{1/2}}\\
    &\leq \sqrt{2}\norm{\rvh}_{L^2}
    \exp\left(\frac{(\norm{y}+aR)^2}{4\sigma^2}\right),
\end{align}
where we used $\phi_\sigma(u)\leq\phi_\sigma(0)$ and
\begin{align}
    \E[\phi_\sigma(\rvu_\theta)]\geq\frac{\phi_\sigma(0)}{2}
    \exp\left(-\frac{(\norm{y}+aR)^2}{2\sigma^2}\right)
\end{align}
from the calculation in Lemma~\ref{lem:score-hessian-bounds}.
Next,
\begin{align}
    &\norm{\frac{\E[\langle\rvh,\rvu_\theta\rangle\rvu_\theta\phi_\sigma(\rvu_\theta)]}{\E[\phi_\sigma(\rvu_\theta)]}} \nonumber\\
    &\quad\leq \frac{\E[|\langle\rvh,\rvu_\theta\rangle|\cdot\norm{\rvu_\theta}\phi_\sigma(\rvu_\theta)]}{\E[\phi_\sigma(\rvu_\theta)]}\\
    &\quad\leq \frac{\E\left[\norm{\rvh}\cdot\norm{\rvu_\theta}^2\sqrt{\phi_\sigma(\rvu_\theta)}\cdot\sqrt{\phi_\sigma(\rvu_\theta)}\right]}{\E[\phi_\sigma(\rvu_\theta)]}\\
    &\quad\leq C_3\cdot\frac{\E\left[\norm{\rvh}\sqrt{\phi_\sigma(\rvu_\theta)}\right]}{\E[\phi_\sigma(\rvu_\theta)]}
    \qquad\left(\text{since }\norm{u}^2\sqrt{\phi_\sigma(u)}\leq C_3\right)\\
    &\quad\leq C_3\cdot\norm{\rvh}_{L^2}\cdot\frac{\E[\phi_\sigma(\rvu_\theta)]^{1/2}}{\E[\phi_\sigma(\rvu_\theta)]}\\
    &\quad\leq \sqrt{\frac{2}{\phi_\sigma(0)}}C_3\norm{\rvh}_{L^2}
    \exp\left(\frac{(\norm{y}+aR)^2}{4\sigma^2}\right).
\end{align}
Finally,
\begin{align}
    &\norm{\frac{\E[\rvu_\theta\phi_\sigma(\rvu_\theta)]}{\E[\phi_\sigma(\rvu_\theta)]}
    \cdot\frac{\E[\langle\rvh,\rvu_\theta\rangle\phi_\sigma(\rvu_\theta)]}{\E[\phi_\sigma(\rvu_\theta)]}} \nonumber\\
    &\quad\leq \norm{\frac{\E[\rvu_\theta\phi_\sigma(\rvu_\theta)]}{\E[\phi_\sigma(\rvu_\theta)]}}
    \cdot\frac{\E[\norm{\rvh}\cdot\norm{\rvu_\theta}\phi_\sigma(\rvu_\theta)]}{\E[\phi_\sigma(\rvu_\theta)]}\\
    &\quad\leq \sigma(K_R(y)+2)\cdot C_4\cdot
    \frac{\E\left[\norm{\rvh}\sqrt{\phi_\sigma(\rvu_\theta)}\right]}{\E[\phi_\sigma(\rvu_\theta)]}\\
    &\quad\leq \sqrt{\frac{2}{\phi_\sigma(0)}}(\norm{y}+aR+2\sigma)C_4\norm{\rvh}_{L^2}
    \exp\left(\frac{(\norm{y}+aR)^2}{4\sigma^2}\right),
\end{align}
where we used $\norm{u}\sqrt{\phi_\sigma(u)}\leq C_4$ and
\begin{align}
    \norm{\frac{\E[\rvu_\theta\phi_\sigma(\rvu_\theta)]}{\E[\phi_\sigma(\rvu_\theta)]}}
    =\sigma^2\norm{s_{p_\theta}(y)}\leq\sigma(K_R(y)+2)
\end{align}
from Lemma~\ref{lem:score-hessian-bounds}. Hence, combining the bounds, we have for some constants $A_4,A_5$ independent of $\theta$ and $y$,
\begin{align}
    \norm{\partial_\theta s_{p_\theta}(y)}
    &\leq (A_4+A_5\norm{y})\exp\left(\frac{(\norm{y}+aR)^2}{4\sigma^2}\right),
\end{align}
and hence
\begin{align}
    &\norm{(\partial_\theta s_{p_\theta})(ax_\theta+\sigma\rvz)} \nonumber\\
    &\quad\leq (A_4+A_5a\norm{x_\theta}+A_5\sigma\norm{\rvz})
    \exp\left(\frac{(\norm{ax_\theta+\sigma\rvz}+aR)^2}{4\sigma^2}\right)\\
    &\quad\leq (A_4+aA_5\norm{x}+2aA_5\norm{h}+A_5\sigma\norm{\rvz}) \nonumber\\
    &\qquad\qquad\cdot\exp\left(\frac{(\sigma\norm{\rvz}+a\norm{x}+2a\norm{h}+aR)^2}{4\sigma^2}\right)
    \qquad (|\theta|\leq 2).
\end{align}
The RHS is integrable in $\rvz$ because the $\gN(0, \mathbf{I})$ density decays as $\exp(-\norm{z}^2/2)$, while the quadratic term in the exponent on the RHS above is $\norm{z}^2/4$. Also, the RHS does not depend on $\theta$.

Thus, for all $|\theta|\leq 2$, we have upper bounded $\norm{\frac{d}{d\theta}s_{p_\theta}(ax_\theta+\sigma\rvz)}$ by an integrable function of $\rvz$ that does not depend on $\theta$. Hence, by dominated convergence, for all $\theta\in[0,1]$,
\begin{align}
    \frac{d}{d\theta}\E_{\rvz}[s_{p_\theta}(ax_\theta+\sigma\rvz)]
    &=\E_{\rvz}\left[\frac{d}{d\theta}s_{p_\theta}(ax_\theta+\sigma\rvz)\right].
\end{align}
We note that the same arguments can be used to show continuity of the derivative in $\theta$, justifying the use of the fundamental theorem of calculus in Lemma~\ref{lem:joint-estimate-using-higher-moment}.

\textbf{\Eqref{eq:fsm-ibp}.}
We already established that
\begin{align}
    \nabla_y f_\theta(y)=\frac{\sigma}{a}\partial_\theta s_{p_\theta}(y),
\end{align}
and hence $\norm{\nabla_y f_\theta(ax_\theta+\sigma\rvz)}$ is dominated by an integrable function of $\rvz$. Thus, we can apply Gaussian integration by parts (Lemma~\ref{lem:gaussian-ibp}) to $z\mapsto f_\theta(ax_\theta+\sigma z)$ to obtain
\begin{align}
    \sigma\E_{\rvz}[\nabla_y f_\theta(ax_\theta+\sigma\rvz)]
    =\E_{\rvz}[\rvz f_\theta(ax_\theta+\sigma\rvz)],
\end{align}
which gives~\eqref{eq:fsm-ibp}.

\section{Proof of Theorem~\ref{thm:convergence_to_gaussian}}
\label{app:proof_of_conv_to_gaussian}

    We recall that $a = 1-\epsilon$, $a^2 + \sigma^2 = 1$ and $ p_\epsilon = {\rm Law}( a\rvx + \sigma \rvz)$ where $\rvx \sim p, \rvz \sim q = \gN(0, \mathbf{I})$ are independent. The WGF corresponding to the functional $\gF(p) = \KL(p_{\epsilon} \| q)$ is given by
    \begin{align}
    \label{wgf_ode_app_thm1}
    \frac{d \rvx_t}{dt} = -\nabla \frac{\delta \gF}{\delta p_t}(\rvx_t) = -a^2 \rvx_t - a \E_{\rvz \sim q} [\nabla \log p_{t,\epsilon}( a\rvx_t + \sigma \rvz ) ], \qquad p_t := p_{\rvx_t}.
    \end{align}

    We split the proof into two parts. In Lemma~\ref{lem:thm1-functional-decays} we show that $\gF(p_t) \rightarrow 0$ as $O(1/t)$, along the WGF. Then, in Lemma~\ref{lem:thm1-w2-decay} we show that $W_2(p_t, q) \rightarrow 0$ as $t \rightarrow \infty$.
    
    \begin{lemma}
        \label{lem:thm1-functional-decays}
        Assume that $\rvx_0 \sim p_0$ has finite KL divergence with respect to the standard Gaussian (i.e., $\KL(p_0 \| q) < \infty$). Then, denoting $p_t := p_{\rvx_t}$, we have $\gF(p_t) \leq \frac{\KL(p_0 \| q)}{2t}$ along the WGF with respect to $\gF$ (\eqref{wgf_ode_app_thm1}), and in particular $\gF(p_t) \rightarrow 0$ as $t \rightarrow \infty$.
    \end{lemma}
    \begin{proof}
    Denote $K_a $ to be the OU Markov operator which acts on a function $f$ as
    \begin{align}
        (K_a f)(x) = \E_{\rvz \sim q}[ f(ax + \sigma \rvz) ].
    \end{align}
    Using the notation of Lemma~\ref{lem:OU-properties} we have $K_a = P_{-\log a}$, and we denote $L := \Delta - \langle x, \nabla \rangle$ to be the OU generator. 
    
    Now, the action of $K_a$ on the density ratio $p/q$ (where $p$ is an arbitrary probability density) is given by
    \begin{align}
        \left(K_a \frac{p}{q} \right)(x) &= \E_{\rvz \sim q} \left[ \frac{p( ax + \sigma \rvz )}{q(ax +  \sigma \rvz)} \right] \\
        &= \int  \frac{p( ax + \sigma z )}{q(ax + \sigma z)} q(z) dz \\
        &= \int p(ax + \sigma z) \exp \left( - \frac{( \|z\|^2 - \| ax + \sigma z \|^2 )}{2}\right) dz\\
         &= \int p(ax + \sigma z) \exp \left( - \frac{( a^2 \|z\|^2 - a^2 \|x\|^2 - 2a\sigma \langle x,z\rangle )}{2}\right) dz \\
         &= \int p(ax + \sigma z) \exp \left( \frac{\|x\|^2}{2} \right) \exp \left( - \frac{( a^2 \|z\|^2 + \sigma ^2 \|x\|^2 - 2a\sigma \langle x,z\rangle )}{2}\right) dz \\
         &= \int p(ax + \sigma z) \exp \left( \frac{\|x\|^2}{2} \right) \exp \left( - \frac{ \| \sigma x - a z \|^2 }{2}\right) dz \\
         &= \int \frac{p(ax + \sigma z)}{q(x)} q( \sigma x - a z) dz \\
         &= \frac{1}{q(x)} \int \frac{1}{a^d} p\left( \frac{x - \sigma u}{a} \right) q(u) du \quad \text{ (substituted $u = \sigma x - a z$)} \\
         &= \frac{p_\epsilon (x)}{q(x)},
    \end{align}
i.e., $K_a \frac{p}{q} = \frac{p_{\epsilon}}{q} $.

We denote $\gG(p) := \KL( p \| q)$. Its first variation is given by
\begin{align}
    \frac{\delta \gG}{\delta p}(x) = \log \frac{p(x)}{q(x)}
\end{align}
We will now track $\gG(p_t)$ along the WGF. Recall that for the WGF with respect to $\gF$, the following continuity equation holds
\begin{align}
    \partial_t p_t(x) = {\rm div} (p_t(x) \nabla \frac{\delta \gF}{\delta p_t}(x) ).
\end{align}
Hence,
\begin{align}
    \partial_t \gG(p_t) &= \int \frac{\delta \gG}{\delta p}(x) \partial_t p_t(x) dx \\
    &= \int \log \frac{p_t(x)}{q(x)} \cdot  {\rm div}(p_t(x) \nabla \frac{\delta \gF}{\delta p_t}(x) ) dx \\
    &= -\int p_t(x) \langle \nabla \log \frac{p_t(x)}{q(x)} , \nabla  \frac{\delta \gF}{\delta p_t}(x) \rangle  dx \\
    &= -\int \langle \nabla\frac{p_t(x)}{q(x)} , \nabla  \frac{\delta \gF}{\delta p_t}(x) \rangle  \cdot q(x) dx \\
    &= \int  \frac{p_t(x)}{q(x)} \cdot L \left(  \frac{\delta \gF}{\delta p_t} \right)(x) \cdot q(x) dx,
\end{align}
where in the first step we used chain rule, in the third step we used the divergence theorem, and in the last step we used Lemma~\ref{lem:OU-properties} (specifically, $\int \langle \nabla f, \nabla g \rangle dq = - \int f \cdot Lg dq$).

Now, from Appendix~\ref{app:first_derivation} we have
\begin{align}
    \frac{\delta \gF}{\delta p}(x) = \left(K_a \log \frac{p_\epsilon}{q} \right)(x)
\end{align}

and hence
\begin{align}
    \partial_t \gG(p_t) &= \int  \frac{p_t(x)}{q(x)} \cdot L \left(K_a \log \frac{p_{t, \epsilon}}{q} \right)(x) \cdot q(x) dx \\
    &= \int  \frac{p_t(x)}{q(x)} \cdot K_a \left(L \log \frac{p_{t, \epsilon}}{q} \right)(x) \cdot q(x) dx \\
    &= \int  (K_a\frac{p_t}{q})(x) \cdot \left(L \log \frac{p_{t, \epsilon}}{q} \right)(x) \cdot q(x) dx \\
    &= \int  \frac{p_{t, \epsilon}(x)}{q(x)} \cdot \left(L \log \frac{p_{t, \epsilon}}{q} \right)(x) \cdot q(x) dx \\
    &= -\int \langle \nabla \frac{p_{t, \epsilon}}{q}(x), \nabla \log \frac{p_{t, \epsilon}}{q} \rangle q(x) dx \\
    &= -\int \lVert \nabla \log \frac{p_{t, \epsilon}}{q} (x) \rVert^2 p_{t, \epsilon}(x) dx \\
    &= - I( p_{t, \epsilon} \| q),
\end{align}
where in the second step we used commutativity of $K_a$ and $L$ (Lemma~\ref{lem:OU-properties}), in the third step we used self-adjointness of $K_a$ (Lemma~\ref{lem:OU-properties}), in the fourth step we used the earlier established fact that $K_a \frac{p}{q} = \frac{p_{\epsilon}}{q}$, and in the fifth step we used $\int f \cdot Lg dq = - \int \langle \nabla f, \nabla g \rangle dq$ (Lemma~\ref{lem:OU-properties}).
Here, $I(p \| q)$ denotes the Fisher divergence between $p$ and $q$. 

Now, from Gaussian LSI (Lemma~\ref{lem:LSI}) we have $I(p \| q) \geq 2 \KL(p \| q)$. Hence,
\begin{align}
    &\partial_t \gG(p_t) \leq -2 \cdot \KL(p_{t, \epsilon} \| q) = -2 \gF(p_t) \\
    \implies & \gG(p_t) \leq \gG(p_0) - 2 \int_0^t \gF(p_s) ds \leq \gG(p_0) - 2t \cdot \gF(p_t)
\end{align}
where we used the fact that $\gF(p_t)$ is non-increasing in $t$ (property of Wasserstein gradient flow). But we also note that $\gG(p_t) \geq 0$ for all $t$. Thus, we get
\begin{align}
    \gF(p_t) \leq \frac{\gG(p_0)}{2t} = \frac{\KL(p_0 \| q)}{2t},
\end{align}
and hence $\gF(p_t) \rightarrow 0 $ as $t \rightarrow \infty$, with rate $O(1/t) $.
\end{proof}

We now need to show that $W_2 (p_t, q) \rightarrow 0 $ as $t \rightarrow \infty $. We will require the following lemma.

    \begin{lemma}
    \label{lem:remove-gaussian-smoothing}
    For a distribution $\mu$, denote $\mu_\epsilon$ to be the law of $a \rvx + \sigma \rvz$, where $\rvx \sim \mu$, $\rvz \sim q$ independent of $\rvx$. If $\{ \mu_n \}_{n\geq 1}\subseteq\mathcal P_2(\mathbb R^d)$ is a sequence of distributions that satisfies
    \begin{align}
        W_2(\mu_{n, \epsilon},q)\longrightarrow0,
    \end{align}
    then
    \begin{align}
        W_2(\mu_n,q)\longrightarrow0.
    \end{align}
\end{lemma}

\begin{proof}
    In order to show $W_2(\mu_n, q) \rightarrow 0$, it is sufficient to show that $\mu_n$ converges weakly to $q$, and that the second moments of $\mu_n$ converge to that of $q$ (\citet{villani_topics_2003}).
    
    We first prove weak convergence. For a probability measure $\mu$, its characteristic function is given by
    \begin{align}
        \widehat\mu(\xi)
        := \E_{\rvx \sim \mu}[e^{i \langle \xi, \rvx \rangle}] = \int_{\mathbb R^d}e^{i\langle \xi,x\rangle}\,d\mu(x)
    \end{align}
    Now, we have
    \begin{align}
        \widehat{\mu_{n, \epsilon}}(\xi)
        &= \E_{\rvx_n \sim \mu_n, \rvz \sim q}[e^{i \langle \xi, a \rvx_n + \sigma \rvz \rangle}]\\
        &= \widehat{\mu_n}(a\xi)
        \exp\left(-\frac{\sigma^2\|\xi\|^2}{2}\right) \\
        \implies \widehat{\mu_n}(\eta)
        &=
        \exp\left(
            \frac{\sigma^2\|\eta\|^2}{2a^2}
        \right)
        \widehat{\mu_{n, \epsilon}}\left(\frac{\eta}{a}\right).
        \label{eq:characteristic-function-gaussian-channel}
    \end{align}
    Since $\mu_{n,\epsilon} \rightarrow q $ in $W_2$ and convergence in $W_2$ implies weak convergence, we have
    \begin{align}
        \widehat{\mu_{n, \epsilon}}(\xi)
        \longrightarrow
        \widehat q(\xi)
        =
        \exp\left(-\frac{\|\xi\|^2}{2}\right)
    \end{align}
    for every $\xi\in\mathbb R^d$. Hence, for every
    $\eta\in\mathbb R^d$,
    \eqref{eq:characteristic-function-gaussian-channel} gives
    \begin{align}
        \widehat{\mu_n}(\eta)
        &\longrightarrow
        \exp\left(
            \frac{\sigma^2\|\eta\|^2}{2a^2}
            -\frac{\|\eta\|^2}{2a^2}
        \right) =
        \exp\left(-\frac{\|\eta\|^2}{2}\right)
        =\widehat q(\eta),
    \end{align}
    where we used $1-\sigma^2=a^2$. L\'evy's continuity theorem
    therefore implies $\mu_n $ converges weakly to $q$.

    It remains to prove convergence of second moments. If
    $\rvx_n\sim\mu_n$ and $\rvz\sim q$ are independent, then
    \begin{align}
        \E\|a\rvx_n+\sigma\rvz\|^2
        =
        a^2\E\|\rvx_n\|^2+\sigma^2d.
        \label{eq:second-moment-gaussian-channel}
    \end{align}
    Because $\mu_{n, \epsilon}\to q$ in $W_2$, their second moments converge to that of $q$, giving
    \begin{align}
        \E\|a\rvx_n+\sigma\rvz\|^2
        \longrightarrow
        d.
    \end{align}
    Substituting this into
    \eqref{eq:second-moment-gaussian-channel} and using
    $1-\sigma^2=a^2$ gives
    \begin{align}
        \E\|\rvx_n\|^2\longrightarrow d.
    \end{align}
    Thus, $\mu_n$ converges weakly to $q$ and its second moments
    converge to the second moment of $q$. This proves that $W_2 (\mu_n , q) \rightarrow 0$.
\end{proof}

\begin{lemma}
    \label{lem:thm1-w2-decay}
    For the WGF with respect to $\gF$, under the assumptions of Theorem~\ref{thm:convergence_to_gaussian} we have $W_2(p_t, q) \rightarrow 0$ as $t \rightarrow \infty$.
\end{lemma}
\begin{proof}
    Using Talagrand $T_2$ inequality (Lemma~\ref{lem:T2-inequality}), we have for every $t>0$, 
    \begin{align}
        W_2^2(p_{t,\epsilon},q)
        &\leq
        2\KL(p_{t,\epsilon}\|q) \\
        &=
        2\gF(p_t) \\
        &\leq
        \frac{\KL(p_0\|q)}{t}.
        \label{eq:noised-wasserstein-rate}
    \end{align}
    In particular,
    \begin{align}
        W_2(p_{t,\epsilon},q)\longrightarrow0
        \qquad\text{as }t\longrightarrow\infty.
    \end{align}

    Now let $\{t_n\}_{n\geq1}$ be any sequence such that
    $t_n\to\infty$. Applying
    Lemma~\ref{lem:remove-gaussian-smoothing} with
    $\mu_n=p_{t_n}$ gives
    \begin{align}
        W_2(p_{t_n},q)\longrightarrow0.
    \end{align}
    Since this holds for every sequence $t_n\to\infty$, we conclude
    that
    \begin{align}
        W_2(p_t,q)\longrightarrow0
        \qquad\text{as }t\longrightarrow\infty.
    \end{align}
\end{proof} 

{

\subsection{Alternate Proof of the Entropy Identity}
\label{app:rigorous-entropy-identity}

In the proof of Lemma~\ref{lem:thm1-functional-decays}, we compute $\partial_t\gG(p_t)$ using the chain rule for the first variation, the continuity equation, the divergence theorem and the properties of the OU semigroup (Lemma~\ref{lem:OU-properties}). Each step in the computation is fully rigorous as long as $p_t$ satisfies the necessary regularity properties (i.e., for smoothness and decay). However, under the sole assumption of $\KL(p_0\|q)<\infty$, the individual steps would require more justification. For instance, $p_t$ may be discontinuous and hence $\partial_t p_t $ will only exist in a weak sense, which means we cannot justify computing $\frac{d}{dt}\gG(p_t)$ using chain rule. Additionally, the quantities $\nabla \log p_t$ also may not be well defined.

In this section we provide an alternate proof sketch using flow maps and ODE theory, where we obtain the desired equality $\gG(p_t) - \gG(p_0) = \int_0^t -I(p_{s,\epsilon} \| q) ds$ without needing to worry about the regularity of $p_t$.

\paragraph{Notation.}
We borrow notations and some results from Appendix~\ref{app:improved-picard-convergence-proof}. We denote $s_p:=\nabla\log p_\epsilon$, $g(x,p):=\E_{\rvz\sim q}[s_p(ax+\sigma\rvz)]$ and $J_p(x):=\nabla_x g(x,p)$ (Lemma~\ref{lem:operator-norm-bound}). For a distribution $p$, the WGF velocity field is given by
\begin{align}
    b_p(x):=-\nabla\frac{\delta\gF}{\delta p}(x)=-a^2x-a\,g(x,p),
    \label{eq:ent-velocity}
\end{align}
and along the WGF we write $b_t:=b_{p_t}$, so that \eqref{wgf_ode_app_thm1} becomes $\frac{d\rvx_t}{dt}=b_t(\rvx_t)$. For a $C^1$ map $\Phi:\sR^d\to\sR^d$, $\nabla_x\Phi(x)$ denotes its Jacobian matrix, with entries $\partial\Phi_i/\partial x_j$. We note that $\nabla_x b_p=-a^2\mathbf{I}-aJ_p$ is symmetric. As before, $\rvz\sim q$ denotes a standard Gaussian vector independent of all other random vectors, and for $\rvx\sim p$ we set $\rvy:=a\rvx+\sigma\rvz\sim p_\epsilon$. Using the identity $(J_p(x))_{ij}=\frac a\sigma\E[\rz_i\,s_{p,j}(ax+\sigma\rvz)]$ from the proof of Lemma~\ref{lem:operator-norm-bound} and taking the trace of $J_p(x) $ gives
\begin{align}
    \Tr J_p(x)=\frac a\sigma\,\E_{\rvz}\big[\langle\rvz,\,s_p(ax+\sigma\rvz)\rangle\big].
    \label{eq:ent-trace}
\end{align}

\paragraph{Proof sketch.}
The argument has two main steps.

\emph{Step 1.} Since $p_{t,\epsilon}$ is smooth and strictly positive due to Gaussian smoothing, $b_t$ is $C^1$ in $x$ and it has at most linear growth (shown in Lemma~\ref{lem:ent-regularity}), so $\dot\rvx=b_t(\rvx)$ is a classical ODE. Its flow map $\Phi_t$ satisfies $\rvx_t=\Phi_t(\rvx_0)$. Also, since $\KL(p_0 \| q) < \infty $, in particular $p_0$ has density with respect to Lebesgue measure. Thus, we can apply the change of variables formula to get
\[
p_t(\Phi_t(x))\det\nabla_x\Phi_t(x)=p_0(x)
 .
\]
Taking logarithms on both sides and using $-\log q(y)=\norm{y}^2/2+{\rm const}$, and using Liouville's formula ($\log\det\nabla_x\Phi_t(x)=\int_0^t{\rm div}\,b_s(\Phi_s(x))\,ds$), we obtain
\[
\log\frac{p_t}{q}(\rvx_t)=\log\frac{p_0}{q}(\rvx_0)+\frac{\norm{\rvx_t}^2-\norm{\rvx_0}^2}{2}-\int_0^t{\rm div}\,b_s(\rvx_s)\,ds .
\]
Taking expectations and noting that $\frac{d}{dt}\frac12 \|\rvx_t \|^2 = \langle \rvx_t, b_t(\rvx_t) \rangle $ gives $\gG(p_t)-\gG(p_0)=\int_0^t\E\big[\langle\rvx_s,b_s(\rvx_s)\rangle-{\rm div}\,b_s(\rvx_s)\big]\,ds$. Note that in above calculations we never differentiate the density $p_t$; only the flow map $\Phi_t$ which is smooth.

\emph{Step 2.} Let $p$ be any distribution with finite second moment, $\rvx\sim p$ and $\rvy=a\rvx+\sigma\rvz$. Then, Tweedie's formula $s_p(\rvy)=-\frac1\sigma\E[\rvz\mid\rvy]$ together with tower property gives $\E\langle\rvz,s_p(\rvy)\rangle=-\sigma\E\norm{s_p(\rvy)}^2$ and $\E\langle\rvy,s_p(\rvy)\rangle=-d$. Combined with \eqref{eq:ent-trace}, we then show that both $\E[\langle\rvx,b_p(\rvx)\rangle-{\rm div}\,b_p(\rvx)]$ and $-I(p_\epsilon\|q)$ are equal to
\[
(1+a^2)\,d-a^2\,\E\norm{\rvx}^2-\E\norm{s_p(\rvy)}^2 .
\]
Hence the integrand in Step~1 is exactly $-I(p_{s,\epsilon}\|q)$, and $\gG(p_t)+\int_0^tI(p_{s,\epsilon}\|q)\,ds=\gG(p_0)$ for every $t\ge0$. The expectations in Step~1 are finite because $\KL(p_0\|q)<\infty$ implies a finite second moment and because of the moment bounds in Lemma~\ref{lem:score-g-moment-estimates}. \hfill$\qed$

\paragraph{Full proof.} We now provide the full proof. We first prove the identity of Step~2 (Lemma~\ref{lem:ent-dissipation}), then we verify the regularity of $b_t$ needed for Step~1 (Lemma~\ref{lem:ent-regularity}), and finally prove the entropy identity (Lemma~\ref{lem:ent-entropy-identity}).

\begin{lemma}
\label{lem:ent-dissipation}
Let $p$ have finite second moment, $\rvx\sim p$ and $\rvy=a\rvx+\sigma\rvz$. Then
\begin{align}
    \E\big[\langle\rvx,b_p(\rvx)\rangle-{\rm div}\,b_p(\rvx)\big]=-I(p_\epsilon\|q),
    \label{eq:ent-dissipation}
\end{align}
and both sides are finite.
\end{lemma}

\begin{proof}
Write $s=s_p$. By Tweedie's formula (Lemma~\ref{lem:first-order-tweedie}) and Lemma~\ref{lem:score-g-moment-estimates}, we have
\begin{align}
    s(\rvy)=-\frac1\sigma\E[\rvz\mid\rvy],
    \qquad
    \E\norm{s(\rvy)}^2\le\frac{d}{\sigma^2}.
    \label{eq:ent-tweedie}
\end{align}
Using the tower property, \eqref{eq:ent-tweedie} gives
\begin{align}
    \E\langle\rvz,s(\rvy)\rangle&=\E\big\langle\E[\rvz\mid\rvy],\,s(\rvy)\big\rangle=-\sigma\,\E\norm{s(\rvy)}^2,
    \label{eq:ent-tweedie-z}\\
    \E\langle\rvy,s(\rvy)\rangle&=-\frac1\sigma\,\E\langle\rvy,\rvz\rangle=-\frac1\sigma\,\E\langle a\rvx+\sigma\rvz,\,\rvz\rangle=-d .
    \label{eq:ent-tweedie-y}
\end{align}

Since $\rvz$ is independent of $\rvx$, we have $g(\rvx,p)=\E[s(\rvy)\mid\rvx]$. Using $a\rvx=\rvy-\sigma\rvz$ and the above equations, we have
\begin{align}
    \E\langle\rvx,b_p(\rvx)\rangle
    &=-a^2\E\norm{\rvx}^2-a\,\E\langle\rvx,s(\rvy)\rangle\nonumber\\
    &=-a^2\E\norm{\rvx}^2-\E\langle\rvy,s(\rvy)\rangle+\sigma\,\E\langle\rvz,s(\rvy)\rangle\nonumber\\
    &=-a^2\E\norm{\rvx}^2+d-\sigma^2\,\E\norm{s(\rvy)}^2 .
    \label{eq:ent-lhs-1}
\end{align}
Moreover ${\rm div}\,b_p=\Tr\nabla_x b_p=-a^2d-a\Tr J_p$, so by \eqref{eq:ent-trace} and \eqref{eq:ent-tweedie-z},
\begin{align}
    \E\big[{\rm div}\,b_p(\rvx)\big]
    =-a^2d-\frac{a^2}{\sigma}\,\E\langle\rvz,s(\rvy)\rangle
    =-a^2d+a^2\,\E\norm{s(\rvy)}^2 .
    \label{eq:ent-lhs-2}
\end{align}
Subtracting \eqref{eq:ent-lhs-2} from \eqref{eq:ent-lhs-1} and using $a^2+\sigma^2=1$,
\begin{align}
    \E\big[\langle\rvx,b_p(\rvx)\rangle-{\rm div}\,b_p(\rvx)\big]=(1+a^2)\,d-a^2\,\E\norm{\rvx}^2-\E\norm{s(\rvy)}^2 .
    \label{eq:ent-lhs}
\end{align}

Next, since $\nabla\log\frac{p_\epsilon}{q}(y)=s(y)+y$ and $\E\norm{\rvy}^2=a^2\E\norm{\rvx}^2+\sigma^2d$, expanding the square and using \eqref{eq:ent-tweedie-y}, we have
\begin{align}
    I(p_\epsilon\|q)
    &=\E\norm{s(\rvy)+\rvy}^2
    =\E\norm{s(\rvy)}^2+2\,\E\langle\rvy,s(\rvy)\rangle+\E\norm{\rvy}^2\nonumber\\
    &=\E\norm{s(\rvy)}^2-2d+a^2\E\norm{\rvx}^2+\sigma^2d
    =\E\norm{s(\rvy)}^2+a^2\E\norm{\rvx}^2-(1+a^2)\,d .
    \label{eq:ent-rhs}
\end{align}
Hence,
\begin{align}
        \E\big[\langle\rvx,b_p(\rvx)\rangle-{\rm div}\,b_p(\rvx)\big]=-I(p_\epsilon\|q) = -\E\norm{s(\rvy)}^2 - a^2\E\norm{\rvx}^2 +(1+a^2)\,d.
\end{align}
All the expectations above are finite because $\E\norm{\rvx}^2<\infty$, $\E\norm{\rvz}^2=d$ and $\E\norm{s(\rvy)}^2\le d/\sigma^2$.
\end{proof}

\begin{lemma}
\label{lem:ent-regularity}
Assume $\E\norm{\rvx_0}^2<\infty$, let $\rvx_t$ be the WGF trajectory (whose existence is established in Theorem~\ref{thm:picard_convergence}) and $p_t=p_{\rvx_t}$, and fix $T>0$. Define
\begin{align}
    M_T:=\norm{\rvx_0}_{L^2}+\frac{aT\sqrt d}{\sigma},
    \qquad
    R_T:=\sqrt2\,M_T,
    \qquad
    K_T(y):=\frac{\norm{y}+aR_T}{\sigma}.
    \label{eq:ent-constants}
\end{align}
Then the following hold.
\begin{enumerate}
    \item[(a)] $\sup_{0\le t\le T}\norm{\rvx_t}_{L^2}\le M_T$.
    \item[(b)] For all $t\in[0,T]$ and $y\in\sR^d$,
    \begin{align}
        \norm{s_{p_t}(y)}\le\frac{K_T(y)+2}{\sigma},
        \qquad
        \norm{\nabla^2\log p_{t,\epsilon}(y)}_{\rm op}\le\frac{1+(K_T(y)+2)^2}{\sigma^2}.
        \label{eq:ent-pointwise-bounds}
    \end{align}
    \item[(c)] The maps $(t,x)\mapsto b_t(x)$ and $(t,x)\mapsto\nabla_x b_t(x)=-a^2\mathbf{I}-aJ_{p_t}(x)$ are continuous on $[0,T]\times\sR^d$, and for all $(t,x)\in[0,T]\times\sR^d$,
    \begin{align}
        \norm{b_t(x)}\le a^2\left(1+\frac1{\sigma^2}\right)\norm{x}+\frac{a}{\sigma^2}\left(\sigma\sqrt d+aR_T+2\sigma\right).
        \label{eq:ent-linear-growth}
    \end{align}
\end{enumerate}
\end{lemma}

\begin{proof}
\emph{(a).} By Lemma~\ref{lem:fixed-point-satisfies-integral-equation}, Minkowski's inequality and Lemma~\ref{lem:score-g-moment-estimates} (with $m_{d,2}=\sqrt d$), we have for $t\le T$,
\begin{align}
    \norm{\rvx_t}_{L^2}
    \le e^{-a^2t}\norm{\rvx_0}_{L^2}+a\int_0^te^{a^2(s-t)}\norm{g(\rvx_s,p_s)}_{L^2}\,ds
    \le\norm{\rvx_0}_{L^2}+\frac{aT\sqrt d}{\sigma}=M_T .
\end{align}

\emph{(b).} By Chebyshev's inequality and part (a), for every $t\in[0,T]$ we have $p_t(\{x:\norm{x}\le R_T\})\ge1-M_T^2/R_T^2=\tfrac12$. Applying Lemma~\ref{lem:score-hessian-bounds} with $p=p_t$ and $R=R_T$ gives \eqref{eq:ent-pointwise-bounds}.

\emph{(c).} We once again have by Tweedie's formula
\begin{align}
    s_{p_t}(y)=-\frac1{\sigma^2}\,\frac{\E\big[(y-a\rvx_t)\,\phi_\sigma(y-a\rvx_t)\big]}{\E\big[\phi_\sigma(y-a\rvx_t)\big]},
    \label{eq:ent-score-ratio}
\end{align}
and similarly $\nabla^2\log p_{t,\epsilon}(y)$ is a continuous function of $\E[\phi_\sigma(y-a\rvx_t)]$, $\E[(y-a\rvx_t)\phi_\sigma(y-a\rvx_t)]$ and $\E[(y-a\rvx_t)(y-a\rvx_t)^\top\phi_\sigma(y-a\rvx_t)]$. The functions $(x,y)\mapsto\phi_\sigma(y-ax)$, $(y-ax)\phi_\sigma(y-ax)$ and $(y-ax)(y-ax)^\top\phi_\sigma(y-ax)$ are continuous and bounded on $\sR^d\times\sR^d$. By Theorem~\ref{thm:picard_convergence}, $t\mapsto\rvx_t$ is almost surely continuous. Hence, by dominated convergence, these expectations are jointly continuous in $(t,y)$, and the denominator is positive. Therefore $(t,y)\mapsto s_{p_t}(y)$ and $(t,y)\mapsto\nabla^2\log p_{t,\epsilon}(y)$ are continuous on $[0,T]\times\sR^d$. Next,
\begin{align}
    g(x,p_t)=\E_{\rvz}\big[s_{p_t}(ax+\sigma\rvz)\big],
    \qquad
    J_{p_t}(x)=a\,\E_{\rvz}\big[\nabla^2\log p_{t,\epsilon}(ax+\sigma\rvz)\big].
\end{align}
By \eqref{eq:ent-pointwise-bounds}, for $\norm{x}\le r$ both integrands are dominated by $C_r(1+\norm{\rvz})^2$ for a constant $C_r$, which is integrable. Dominated convergence therefore gives joint continuity of $(t,x)\mapsto g(x,p_t)$ and $(t,x)\mapsto J_{p_t}(x)$. Finally, by \eqref{eq:ent-pointwise-bounds} and $\E\norm{\rvz}\le\sqrt d$,
\begin{align}
    \norm{b_t(x)}
    \le a^2\norm{x}+a\,\E_{\rvz}\norm{s_{p_t}(ax+\sigma\rvz)}
    \le a^2\norm{x}+\frac{a}{\sigma^2}\big(a\norm{x}+\sigma\sqrt d+aR_T+2\sigma\big),
\end{align}
which is \eqref{eq:ent-linear-growth}.
\end{proof}

\begin{lemma}
\label{lem:ent-entropy-identity}
Assume $\KL(p_0\|q)<\infty$, and let $\rvx_t$ be the WGF trajectory (\eqref{wgf_ode_app_thm1}) with $p_t=p_{\rvx_t}$. Then $\gG(p_t)<\infty$ for every $t\ge0$, and
\begin{align}
    \gG(p_t)+\int_0^t I(p_{s,\epsilon}\|q)\,ds=\gG(p_0).
    \label{eq:ent-entropy-identity}
\end{align}
In particular, $t\mapsto\gG(p_t)$ is absolutely continuous and non-increasing, and $\frac{d}{dt}\gG(p_t)=-I(p_{t,\epsilon}\|q)$ for almost every $t$.
\end{lemma}

\begin{proof}
Firstly, by Donsker--Varadhan variational inequality (which states that $\E_p[f]\le\KL(p\|q)+\log\E_q[e^{f}]$) and applying it with $f(x)=\norm{x}^2/4$ for which $\E_q[e^f] < \infty$, we have
\begin{align}
    \E\norm{\rvx_0}^2\le4\,\gG(p_0)+ 4\log\E_q  \left[e^{\norm{\rvx_0}^2/4} \right]<\infty .
    \label{eq:ent-second-moment}
\end{align}
Hence by Theorem~\ref{thm:picard_convergence} and Lemma~\ref{lem:ent-regularity}, the trajectory $\rvx_t$ exists on every interval $[0,T]$ and solves \eqref{wgf_ode_app_thm1} (Lemma~\ref{lem:fixed-point-satisfies-integral-equation}). Now fix $T>0$. By Lemma~\ref{lem:ent-regularity}(a) and Lemma~\ref{lem:score-g-moment-estimates}, for $t\le T$ we have
\begin{align}
    \norm{b_t(\rvx_t)}_{L^2}\le a^2\norm{\rvx_t}_{L^2}+a\norm{g(\rvx_t,p_t)}_{L^2}\le a^2M_T+\frac{a\sqrt d}{\sigma}.
\end{align}
We also have ${\rm div}\,b_t=-a^2d-a\Tr J_{p_t}$. With $\rvy_t:=a\rvx_t+\sigma\rvz$, \eqref{eq:ent-trace}, Cauchy--Schwarz and Lemma~\ref{lem:score-g-moment-estimates} give
\begin{align}
    \E\big|{\rm div}\,b_t(\rvx_t)\big|
    \le a^2d+\frac{a^2}{\sigma}\,\E\big[\norm{\rvz}\,\norm{s_{p_t}(\rvy_t)}\big]
    \le a^2d+\frac{a^2}{\sigma}\cdot\sqrt d\cdot\frac{\sqrt d}{\sigma}
    =a^2d\left(1+\frac1{\sigma^2}\right).
\end{align}
Combining these bounds with Cauchy--Schwarz, for every $t\le T$,
\begin{align}
    \int_0^t\E\Big[\norm{\rvx_s}\,\norm{b_s(\rvx_s)}+\big|{\rm div}\,b_s(\rvx_s)\big|\Big]\,ds<\infty ,
    \label{eq:ent-integrability}
\end{align}
and hence $\int_0^t\E\big[\langle\rvx_s,b_s(\rvx_s)\rangle-{\rm div}\,b_s(\rvx_s)\big]\,ds$ is finite, and by Fubini's theorem we can write.
\begin{align}
    \int_0^t\E\big[\langle\rvx_s,b_s(\rvx_s)\rangle-{\rm div}\,b_s(\rvx_s)\big]\,ds = \E[ \int_0^t\langle\rvx_s,b_s(\rvx_s)\rangle-{\rm div}\,b_s(\rvx_s) ]ds
\end{align}

Now, extend $b_t:=b_0$ for $t<0$. Since $T$ in Lemma~\ref{lem:ent-regularity}(c) is arbitrary, we have that $b$ and $\nabla_xb$ are continuous on $\sR\times\sR^d$, and $b$ satisfies the linear growth bound \eqref{eq:ent-linear-growth} on every $[-T,T]\times\sR^d$.
Hence $b$ is locally Lipschitz in $x$, uniformly in $t$ on compact sets. By the Picard--Lindel\"of theorem and the linear growth bound of $b$, for every $x\in\sR^d$ the ODE $\dot y=b_t(y)$, $y(0)=x$, has a unique solution, defined for all $t$. We denote its value at time $t$ by $\Phi_t(x)$. Since $\rvx_t$ solves the same ODE, by uniqueness we have $\rvx_t=\Phi_t(\rvx_0)$ for all $t\ge0$, almost surely.

 Further, $x\mapsto\Phi_t(x)$ is $C^1$ and its Jacobian matrix satisfies the variational equation
    \begin{align}
        \frac{d}{dt}\nabla_x\Phi_t(x)=\nabla_xb_t\big(\Phi_t(x)\big)\,\nabla_x\Phi_t(x),
        \qquad
        \nabla_x\Phi_0(x)=\mathbf{I} .
        \label{eq:ent-variational}
    \end{align}

For fixed $x$, \eqref{eq:ent-variational} is a matrix ODE $\dot Y(t)=A(t)Y(t)$ with continuous coefficient $A(t):=\nabla_xb_t(\Phi_t(x))$ and $Y(0)=\mathbf{I}$. Liouville's formula for linear systems, together with $\Tr\nabla_xb_t={\rm div}\,b_t$, gives
    \begin{align}
        \det\nabla_x\Phi_t(x)=\exp\left(\int_0^t\Tr A(s)\,ds\right)=\exp\left(\int_0^t{\rm div}\,b_s\big(\Phi_s(x)\big)\,ds\right)>0 .
        \label{eq:ent-liouville}
    \end{align}

We also note that $\Phi_t$ is injective, since if $\Phi_t(x)=\Phi_t(x')$, the solutions started at $x$ and $x'$ agree at time $t$, so by solving backward from time $t$ they agree on $[0,t]$, and $x=x'$. Hence by \eqref{eq:ent-liouville} and the inverse function theorem, $\Phi_t$ is therefore a $C^1$-diffeomorphism from $\sR^d$ onto the open set $\Phi_t(\sR^d)$. Since $\KL(p_0\|q)<\infty$, $p_0$ has a density. Hence, from the change-of-variables formula,$\rvx_t$ has a density $p_t$ that satisfies
\begin{align}
    p_t\big(\Phi_t(x)\big)\,\det\nabla_x\Phi_t(x)=p_0(x), \quad x\in\sR^d .
    \label{eq:ent-change-of-variables}
\end{align}

Taking logarithms in \eqref{eq:ent-change-of-variables}, substituting \eqref{eq:ent-liouville}, and using $-\log q(y)=\norm{y}^2/2+\frac d2\log(2\pi)$ and $\rvx_t=\Phi_t(\rvx_0)$, we obtain
\begin{align}
    \log\frac{p_t}{q}(\rvx_t)
    &=\log\frac{p_0}{q}(\rvx_0)-\log\det\nabla_x\Phi_t(\rvx_0)+\frac{\norm{\rvx_t}^2-\norm{\rvx_0}^2}{2}\nonumber\\
    &=\log\frac{p_0}{q}(\rvx_0)+\frac{\norm{\rvx_t}^2-\norm{\rvx_0}^2}{2}-\int_0^t{\rm div}\,b_s(\rvx_s)\,ds .
    \label{eq:ent-lagrangian}
\end{align}
Each term on the right of \eqref{eq:ent-lagrangian} is integrable: for the first term $\log p_0/q $, from our assumption we have $\gG(p_0)<\infty$, and its negative part satisfies
\begin{align}
    \int p_0\left(\log\frac{p_0}{q}\right)_-dx\le\int(q-p_0)_+\,dx\le1 ,
\end{align}
and the other two terms are integrable by \eqref{eq:ent-second-moment}, Lemma~\ref{lem:ent-regularity}(a) and \eqref{eq:ent-integrability}. Hence $\log\frac{p_t}{q}(\rvx_t)$ is integrable, and $\gG(p_t)=\E\big[\log\frac{p_t}{q}(\rvx_t)\big]$ is finite. Finally, along each trajectory,
\begin{align}
    \norm{\rvx_t}^2-\norm{\rvx_0}^2=2\int_0^t\big\langle\rvx_s,\,b_s(\rvx_s)\big\rangle\,ds .
\end{align}
Substituting this into \eqref{eq:ent-lagrangian} and taking expectations gives
\begin{align}
    \gG(p_t)-\gG(p_0)=\int_0^t\E\Big[\big\langle\rvx_s,b_s(\rvx_s)\big\rangle-{\rm div}\,b_s(\rvx_s)\Big]\,ds .
    \label{eq:ent-G-increment}
\end{align}

Since $b_s=b_{p_s}$ and $\rvx_s\sim p_s$, from Lemma~\ref{lem:ent-dissipation} the integrand in \eqref{eq:ent-G-increment} equals $-I(p_{s,\epsilon}\|q)$, which proves \eqref{eq:ent-entropy-identity}. The final statement follows because $s\mapsto I(p_{s,\epsilon}\|q)\ge0$ is locally integrable by \eqref{eq:ent-entropy-identity}.
\end{proof}
}

\subsection{Failure of a uniform PL Inequality}
\label{sec:PL-not-possible}
Here, we discuss why we cannot obtain a uniform PL type inequality for the functional $\gF$, i.e., there does not exist $c > 0$ for which
\begin{align}
    \E_{\rvx \sim p} \left[ \norm{\nabla \frac{\delta \gF}{\delta p}(\rvx)}^2 \right]\geq c \cdot \gF(p), \quad \text{ for all } p.
\end{align}
Consider a family of distributions $\{ p_v\}_{v > 0}$ on $\sR^d$, defined by $p_v = \gN(0, v\mathbf{I})$, i.e. $p_v$ is a $d-$dimensional zero-mean Gaussian with covariance $v\mathbf{I}$. Then, we have $p_{v, \epsilon} = \gN(0, (a^2 v + \sigma^2)\mathbf{I} )$, whose score is given by
\begin{align}
    \nabla \log p_{v,\epsilon}(y) = -\frac{y}{a^2 v + \sigma^2} ,
\end{align}
and hence
\begin{align}
    \nabla \frac{\delta \gF}{\delta p_v}(x) &= a^2 x + a \cdot \E_{\rvz \sim \gN(0, \mathbf{I})} [ \nabla \log p_{v, \epsilon}(ax + \sigma \rvz)] \\
    &= a^2 x + a \cdot \left( - \frac{a x}{a^2 v + \sigma^2 }\right) \\
    &= a^2 x \left( -\frac{1}{a^2 v + \sigma^2} + 1\right).
\end{align}
\begin{align}
    \implies \E_{\rvx \sim p_v} \left[ \norm{ \nabla \frac{\delta \gF}{\delta p_v}(\rvx)}^2 \right] &= a^4 \cdot  \left( \frac{1}{a^2 v + \sigma^2} - 1\right)^2 \cdot \E_{\rvx \sim p_v} [ \norm{\rvx}^2] \\
    &=a^4 \cdot  \left( \frac{1}{a^2 v + \sigma^2} - 1\right)^2 \cdot dv,
\end{align}
and in particular, we have $\E_{\rvx \sim p_v} \left[ \norm{ \nabla \frac{\delta \gF}{\delta p_v}(\rvx)}^2 \right] \rightarrow 0$ as $v \rightarrow 0$.

Now, we have
\begin{align}
    \gF(p_v) &= \KL( p_{v, \epsilon} \| q) \\
    &= d \cdot \KL\big( \gN(0, a^2v + \sigma^2) \| \gN(0,1) \big) \\
    &= \frac{d}{2} \cdot \left(-\log(a^2 v + \sigma^2) + a^2 v+\sigma^2 - 1  \right),
\end{align}
and in particular, $ \gF(p_v) \rightarrow \frac{d}{2}( -2\log \sigma + \sigma^2 -1 ) > 0$ as $v \rightarrow 0$ (since $\epsilon \in (0,1)$, we strictly have $\sigma \in (0,1)$).

Hence, we observe that the ratio $\frac{\E_{\rvx \sim p_v} \left[ \norm{\nabla \frac{\delta \gF}{\delta p_v}(\rvx)}^2 \right] }{\gF(p_v)} \rightarrow 0$ as $v \rightarrow 0$, implying that there is no $c > 0$ for which $\frac{\E_{\rvx \sim p_v} \left[ \norm{\nabla \frac{\delta \gF}{\delta p_v}(\rvx)}^2 \right] }{\gF(p_v)} \geq c$ for all $v \in (0,1)$. This shows that we cannot have a uniform PL type inequality for $\gF$.

{

\section{Proof of Theorem~\ref{thm:robustness}}
\label{app:robustness_result}

We use the notation introduced before Theorem~\ref{thm:robustness}. To prove Theorem~\ref{thm:robustness}, we require an intermediate Lemma.
\begin{lemma}
    \label{lem:l2-bound-for-g-difference}
    Fix any $M > 0$. Then, there exists a continuous function $\psi: [0, \infty) \rightarrow [0, \infty)$ satisfying
    \begin{itemize}
        \item $\psi(x)$ is non-decreasing in $x$ with $\psi(0)=0$,
        \item $\psi(x)/x$ is non-increasing in $x$ on $(0, \infty)$, and further $\psi(x)/x = o(\log(1/x)) $ as $x \rightarrow 0$, 
    \end{itemize}such that for any two random vectors $\rvx, \widetilde{\rvx}$ with laws $p, \widetilde{p} $ and $\rvx - \widetilde\rvx \in L^2$, we have
    \begin{align}
        \norm{g(\rvx, p) - g(\widetilde\rvx, \widetilde{p}) }_{L^2} \leq \psi \left( \norm{\rvx - \widetilde{\rvx}}_{L^2} \right)
    \end{align}
\end{lemma}
\begin{proof}
    Denote
    \begin{align}
        \rvh := \widetilde\rvx - \rvx, \quad h := \norm{\rvh}_{L^2}, \quad A := \{ \norm{\rvh} \leq M\}.
    \end{align}
    Then, we have by triangle inequality,
    \begin{align}
        \norm{g(\rvx, p) - g(\widetilde\rvx, \widetilde{p}) }_{L^2} \leq \norm{1_A \cdot \left( g(\rvx, p) - g(\widetilde\rvx, \widetilde{p}) \right) }_{L^2} + \norm{1_{A^c} \cdot \left( g(\rvx, p) - g(\widetilde\rvx, \widetilde{p}) \right) }_{L^2}.
    \end{align}
    We now bound the two terms separately.

    For the first term $\norm{1_A \cdot \left( g(\rvx, p) - g(\widetilde\rvx, \widetilde{p}) \right) }_{L^2} $, we further write this using Lemma~\ref{lem:joint-derivative-of-g} and the corresponding notation as
    \begin{align}
        &\norm{1_A \cdot \left( g(\rvx, p) - g(\widetilde\rvx, \widetilde{p}) \right) }_{L^2} \\
        &= \norm{1_A \cdot \left( \int_0^1 \frac{d}{d \theta} g(\rvx_\theta, p_\theta) d \theta\right) }_{L^2}  \\
        &= \norm{1_A \cdot  \left( \int_0^1 (J_{p_\theta}(\rvx_\theta) \rvh + \frac{a}{\sigma^2} \E_{\rvz}[\rvz f_\theta(a \rvx_\theta + \sigma \rvz)]) d \theta\right)}_{L^2} \\
        &\leq \int_0^1 \norm{J_{p_\theta}(\rvx_\theta) (1_A \rvh) }_{L^2} d\theta + \frac{a}{\sigma^2}\int_0^1 \norm{1_A \cdot \E_{\rvz}[\rvz f_\theta(a \rvx_\theta + \sigma \rvz)]}_{L^2} d\theta .
    \end{align}

    By H\"{o}lder's inequality and using Lemma~\ref{lem:operator-norm-bound}, we have for $\frac{1}{2} = \frac{1}{r} + \frac{1}{s}$,
    \begin{align}
        \norm{J_{p_\theta}(\rvx_\theta) (1_A \rvh) }_{L^2} &\leq \norm{ \norm{J_{p_\theta}(\rvx_\theta)}_{\rm{op}}}_{L^r} \cdot \E[ 1_A \norm{\rvh}^s]^{1/s} \\
        &\leq  \frac{a}{\sigma^2}\sqrt{dr} \cdot \E[ 1_A \cdot M^{s-2}\cdot \norm{\rvh}^2]^{1/s} \\
        &\leq \frac{a}{\sigma^2}\sqrt{dr} \cdot M^{1 - \frac{2}{s}} h^{\frac2s} \\
        &= \frac{a}{\sigma^2}\sqrt{dr} \cdot M^{\frac{2}{r}} h^{1 - \frac2r},
    \end{align}
    and as shown in the proof of Lemma~\ref{lem:joint-estimate-using-higher-moment},
    \begin{align}
         \norm{1_A \cdot \E_{\rvz}[\rvz f_\theta(a \rvx_\theta + \sigma \rvz)]}_{L^2} &\leq  \norm{ \E_{\rvz}[\rvz f_\theta(a \rvx_\theta + \sigma \rvz)]}_{L^2} \\
         &\leq c_2 \cdot h = h.
    \end{align}
    Hence,
    \begin{align}
        \norm{1_A \cdot \left( g(\rvx, p) - g(\widetilde\rvx, \widetilde{p}) \right) }_{L^2} &\leq \frac{a}{\sigma^2}\sqrt{dr} \cdot M^{\frac{2}{r}} h^{1 - \frac2r} + \frac{a}{\sigma^2}h \\
        &= h \cdot \left(  \frac{a}{\sigma^2}\sqrt{dr} \cdot \left(\frac{M}{h}\right)^{\frac{2}{r}} + \frac{a}{\sigma^2} \right).
    \end{align}
    Next, we need to bound $\norm{1_{A^c} \cdot \left( g(\rvx, p) - g(\widetilde\rvx, \widetilde{p}) \right) }_{L^2} $. Firstly, by Markov inequality, we have
    \begin{align}
        \Pr(A^c) \leq \frac{\E[ \norm{\rvh}^2]}{M^2} = \left( \frac{h}{M} \right)^2.
    \end{align}
    Hence, once again by H\"older's inequality and using Lemma~\ref{lem:score-g-moment-estimates} and Lemma~\ref{lem:gaussian-moment-bounds}, we have
    \begin{align}
        \norm{1_{A^c} \cdot \left( g(\rvx, p) - g(\widetilde\rvx, \widetilde{p}) \right) }_{L^2} &\leq \norm{1_{A^c}}_{L^s} \cdot \norm{ g(\rvx, p) - g(\widetilde\rvx, \widetilde{p}) }_{L^r} \\
        &\leq \left( \frac{h}{M} \right)^{\frac2s} \cdot \frac{2m_{d,r}}{\sigma} \\
        &\leq  \left( \frac{h}{M} \right)^{1 - \frac2r} \cdot \frac{2\sqrt{dr}}{\sigma} \\
        &= h \left( \frac{2 \sqrt{dr}}{M \sigma}  \cdot \left( \frac{M}{h} \right)^{2/r}\right).
    \end{align}
    Hence, combining the bounds, we get
    \begin{align}
        \norm{\left( g(\rvx, p) - g(\widetilde\rvx, \widetilde{p}) \right) }_{L^2} &\leq h\left(\frac{a}{\sigma^2} + C_1 \sqrt{r} \left( \frac{M}{h} \right)^{2/r}\right),
    \end{align}
    where $C_1 = \frac{a}{\sigma^2}\sqrt{d} + \frac{2 \sqrt{d}}{M \sigma}$. This inequality is true for any $r > 2$.

    Now, choose $r = 4 \cdot \max{ ( \log{(M/h)}, 1 )}$. Clearly $r \geq 4$ , and hence we have
    \begin{align}
        \left( \frac{M}{h} \right)^{2/r} &= \exp \left( \frac{2}{r} \log(M/h)\right) \leq \sqrt{e},
    \end{align}
    and noting that $1 < \sqrt{r}$, we have
    \begin{align}
         \norm{\left( g(\rvx, p) - g(\widetilde\rvx, \widetilde{p}) \right) }_{L^2} &\leq C_2 h \sqrt{r} = 2C_2 \cdot h \sqrt{\max{ ( \log{(M/h)}, 1 )}},
    \end{align}
    where $C_2 = \frac{a}{\sigma^2} + C_1 \sqrt{e}$. Finally, define 
    \begin{align}
        \psi(h) := 2C_2 \cdot h \sqrt{\max{ ( \log{(M/h)}, 1 )}}, \qquad \psi(0) := 0.
    \end{align}
    It can be easily verified using elementary calculus that $\psi$ satisfies the desired properties. Hence,
    \begin{align}
        \norm{\left( g(\rvx, p) - g(\widetilde\rvx, \widetilde{p}) \right) }_{L^2} &\leq \psi(h) = \psi( \norm{\rvx - \widetilde\rvx}_{L^2}).
    \end{align}
\end{proof}

\begin{lemma}[Theorem~\ref{thm:robustness} restated]
   We have
   \begin{align}
       \E\left[ \sup_{0 \leq \tau \leq T}\norm{\widehat\rvx^{n}_\tau - \rvx^{n}_\tau}^2  \right]^{1/2} \leq f(\eta T),
   \end{align}
   where $f(x) := x \exp\left(aT \cdot \frac{\psi(x)}{x} \right) $, where $\psi$ is defined in Lemma~\ref{lem:l2-bound-for-g-difference}. Further, $f(x) \rightarrow 0$ as $x \rightarrow 0$. As a corollary, using triangle inequality and Theorem~\ref{thm:picard_convergence}, we have
    \begin{align}
        \E\left[ \sup_{0 \leq \tau \leq T} \norm{\widehat\rvx^n_\tau - \rvx_\tau}^2\right]^{1/2} \leq f(\eta T) + \frac{2\sigma}{1-\epsilon} (0.5)^n, \quad \text{ for all }n \geq 4eC^2T^2,
    \end{align}
    where $C :=  \frac{2(1 - \epsilon)^2}{\sigma^2} \sqrt{2de}$ as in Theorem~\ref{thm:picard_convergence}.
\end{lemma}
\begin{proof}
    We have the integral equations,
    \begin{align}
        \widehat\rvx^{n+1}_t &= e^{-a^2t} \rvx_0 + \int_0^t (-ae^{a^2(s-t)} g(\widehat\rvx^n_s, \widehat{p}^n_s) + e^{a^2(s-t)} \rvr^{n+1}_s )ds,\\
        \rvx^{n+1}_t &=  e^{-a^2t} \rvx_0 + \int_0^t (-ae^{a^2(s-t)} g(\rvx^n_s, p^n_s) )ds.
    \end{align}
    Hence, subtracting the two equations above and using Minkowski's inequality for the Euclidean norm (and upper bounding $e^{a^2(s-t)} \leq 1$) gives
    \begin{align}
        &\norm{\widehat\rvx^{n+1}_t - \rvx^{n+1}_t} \leq  a\int_0^t \norm{g(\widehat\rvx^n_s, \widehat{p}^n_s) -  g(\rvx^n_s, p^n_s)} ds + \int_0^t \norm{\rvr^{n+1}_s}ds \\
        \implies &\sup_{0 \leq \tau \leq t}\norm{\widehat\rvx^{n+1}_\tau - \rvx^{n+1}_\tau} \leq a\int_0^t \norm{g(\widehat\rvx^n_s, \widehat{p}^n_s) -  g(\rvx^n_s, p^n_s)} ds + \int_0^t \norm{\rvr^{n+1}_s}ds.
    \end{align}
    Denote $\rve^n_t := \sup_{0 \leq \tau \leq t}\norm{\widehat\rvx^{n}_\tau - \rvx^{n}_\tau}  $. Then, taking the $L^2$ norm on both sides and using Minkowski's inequality, we get
    \begin{align}
        \norm{\rve^{n+1}_t}_{L^2} &\leq a\int_0^t \norm{g(\widehat\rvx^n_s, \widehat{p}^n_s) -  g(\rvx^n_s, p^n_s)}_{L^2} ds + \int_0^t \norm{\rvr^{n+1}_s}_{L^2}ds \\
        &\leq a \int_0^t \psi \left( \norm{\widehat\rvx^{n}_s - \rvx^{n}_s}_{L^2} \right) ds + \int_0^T \norm{\rvr^{n+1}_s}_{L^2}ds \\
        &\leq a \int_0^t \psi \left( \norm{\rve^n_s}_{L^2} \right) ds + T \left( \int_0^T \frac{1}{T}\norm{\rvr^{n+1}_s}^2_{L^2}ds \right)^{1/2} \\
        &\leq a \int_0^t \psi \left( \norm{\rve^n_s}_{L^2} \right) ds + \eta T,
    \end{align}
    where in the second step we used Lemma~\ref{lem:l2-bound-for-g-difference}.

    We now show by induction that $ \norm{\rve^n_t}_{L^2} \leq \eta T \exp\left(at \cdot \psi(\eta T)/(\eta T) \right) $ for all $t \in [0,T]$, for all $n$. The base case $n=0$ is trivial as $\widehat\rvx^{0}_t = \rvx^{0}_t = \rvx_0$. Now, suppose it is true for $n=k, k \geq 0$. Then, we have
    \begin{align}
        \norm{\rve^{k+1}_t}_{L^2} &\leq a \int_0^t \psi \left( \norm{\rve^k_s}_{L^2} \right) ds + \eta T \\
        &\leq a \int_0^t \psi \left( \eta T \exp\left(as \cdot \frac{\psi(\eta T)}{\eta T} \right) \right)ds + \eta T \\
        &\leq a \int_0^t \eta T \exp\left(as \cdot \frac{\psi(\eta T)}{\eta T}\right) \cdot \frac{\psi(\eta T)}{\eta T}ds + \eta T \\
        &= a\psi(\eta T) \int_0^t \exp\left(as \cdot \frac{\psi(\eta T)}{\eta T}\right)  ds + \eta T \\
        &= \eta T \left(\exp\left(at \cdot \frac{\psi(\eta T)}{\eta T}\right) - 1 \right) + \eta T \\
        &=  \eta T \exp\left(at \cdot \frac{\psi(\eta T)}{\eta T}\right),
    \end{align}
    where in the second step we used that $\psi $ is non-decreasing, and in the third step we used $\frac{\psi( \eta T \exp\left(as \cdot \frac{\psi(\eta T)}{\eta T}\right))}{ \eta T \exp\left(as \cdot \frac{\psi(\eta T)}{\eta T}\right)} \leq \frac{\psi(\eta T)}{\eta T}$ as $\psi(x)/x$ is non-increasing. Hence by induction, we have
    \begin{align}
        \norm{\rve^n_t}_{L^2} = \E\left[ \sup_{0 \leq \tau \leq t} \norm{\widehat\rvx^{n}_\tau - \rvx^n_\tau}^2\right]^{1/2} \leq \eta T \exp\left(at \cdot \frac{\psi(\eta T)}{\eta T} \right),
    \end{align}
    and hence
    \begin{align}
       \norm{\rve^n_T}_{L^2} &= \E\left[ \sup_{0 \leq \tau \leq T}\norm{\widehat\rvx^{n}_\tau - \rvx^{n}_\tau}^2  \right]^{1/2} \leq f(\eta T), \\
       f(x) &:= x \exp\left(aT \cdot \frac{\psi(x)}{x} \right).
   \end{align}
   We note that $\log f(x) = aT  \frac{\psi(x)}{x} - \log{\frac{1}{x}}$, and since $\frac{\psi(x)}{x} = o(\log\frac{1}{x})$, we have $\log f(x) \rightarrow -\infty$ as $x \rightarrow 0$, hence $f(x) \rightarrow 0$ as $x \rightarrow 0$.
\end{proof}
}

\clearpage
\section{Experimental Details}

\subsection{Training Algorithm}
\label{sec: implementation_details}
We make the following minor modifications to Algorithm~\ref{alg:gae-picard} during actual implementation.
\begin{itemize}
    \item We introduce a warmup phase (phase 0) for the score network $s_\phi$, where $s_\phi$ is trained for $N_{\rm warm}$ steps for sufficiently large $N_{\rm warm}$ on the initial trajectory, in order to learn its smoothed scores more accurately.
    \item We swap Phase 1 and Phase 2 in Algorithm~\ref{alg:gae-picard}, i.e. phase 1 in our implementation is the trajectory map update, phase 2 is the score update, and phase 3 is the decoder update.
\end{itemize}
Phases 1,2 and 3 alternate, while phase 0 is run only once (for the initial trajectory). Algorithm~\ref{alg:gae-picard-impl} contains the pseudo-code corresponding to our implementation.

\begin{algorithm}[htb!]
    \caption{Implemented PC-VAE Training Procedure}
    \label{alg:gae-picard-impl}
    \begin{algorithmic}[1]
        \Require Pre-trained VAE with encoder $E$ (frozen) and decoder $D$ with trainable parameters $\omega$; $T > 0$ ; $\epsilon \in (0,1)$; iteration counts $N_{\rm warm}, N_{\rm picard}, N_1, N_2, N_3$.
        
        \State Initialize $\Psi_\theta(x,t)=x+t  F_\theta(x,t)$ with $F_\theta \equiv 0$, and score network $s_\phi(x,t)$.
        
        \Statex
        \State \textbf{Phase 0: Score network warmup} (freeze $\theta$; unfreeze $\phi$)
        \For{$k=1,\ldots,N_{\rm warm}$}
            \State Sample a minibatch of images $\rvu_0$, times $t\in[0,T]$, and $\rvz\sim\gN(0, \mathbf{I})$; set $\rvx_0 = E( \rvu_0 )$.
            \State Update $\phi$ using $\gL_{\rm score}(\phi)$ in \eqref{eq:dsm-loss}.
        \EndFor
        
        \Statex
        \For{$n=0,\ldots,N_{\rm Picard}-1$}
            \State Create a frozen copy $\widehat\theta\gets\theta$

            \Statex
            \State \textbf{Phase 1: Transport map training} (freeze $\phi$; unfreeze $\theta$)
            \For{$k=1,\ldots,N_1$}
                \State Sample a minibatch of images $\rvu_0$, times $t\in[0,T]$, and $\rvz\sim\gN(0, \mathbf{I})$; set $\rvx_0 = E(\rvu_0)$.
                \State Update $\theta$ using $\gL_{\rm flow}(\theta)$ in \eqref{eq:flow-loss}.
            \EndFor
            
            \Statex
            \State \textbf{Phase 2: Score network training} (freeze $\theta$; unfreeze $\phi$)
            \For{$k=1,\ldots,N_2$}
                \State Sample a minibatch of images $ \rvu_0$, times $t\in[0,T]$, and $\rvz\sim\gN(0, \mathbf{I})$; set $\rvx_0 = E(\rvu_0)$.
                \State Update $\phi$ using $\gL_{\rm score}(\phi)$ in \eqref{eq:dsm-loss}.
            \EndFor

            \Statex
            \State \textbf{Phase 3: Adapting the decoder} (freeze $\theta, \phi$; unfreeze $\omega$)
            \For{$k=1,\ldots,N_3$}
                \State Sample a minibatch of images $\rvu_0$; set $\rvx_0 = E(\rvu_0)$.
                \State Update $\omega$ by minimizing reconstruction losses on the terminal latents $\Psi_\theta (\rvx_0, T)$.
            \EndFor
        \EndFor
        \Statex
        \State \Return $(\Psi_\theta, D_\omega)$.
    \end{algorithmic}
\end{algorithm}

\newpage
\subsection{Network Parameters}
\label{sec: experimental_details}

In this subsection we outline the configurations of all the PC-VAE experiments reported in Section~\ref{sec:gen_and_recon}. 

Table~\ref{tab:encoder_dit_config} defines the exact layer dimensions, attention resolutions and total parameter counts for both the VAE components and the bottleneck Diffusion Transformer.

\begin{table}[H]
\centering
\caption{Encoder and decoder configurations across datasets.}
\label{tab:encoder_dit_config}
\begin{tabular}{@{}lcccc@{}}
\toprule
\textbf{Parameter} & \multicolumn{2}{c}{\textbf{CelebA-HQ \& LSUN Church}} & \multicolumn{2}{c}{\textbf{LSUN Bedroom}} \\
\cmidrule(lr){2-3} \cmidrule(lr){4-5}
& Encoder & Decoder & Encoder & Decoder \\ 
\midrule
in\_channels & 3 & -- & 3 & -- \\
out\_channels & -- & 3 & -- & 3 \\
resolution & 256 & 256 & 256 & 256 \\
ch & 128 & 128 & 128 & 128 \\
ch\_mult & (1, 2, 2, 4, 4, 4, 4) & (1, 2, 2, 4, 4, 4, 4) & (1, 2, 2, 4, 4, 4) & (1, 2, 2, 4, 4, 4) \\
num\_res\_blocks & 3 & 3 & 3 & 3 \\
attn\_resolutions & (8, 4)& (4,) & (16, 8, 4)&  (8,) \\
dropout & 0.0 & 0.0 & 0.0 & 0.0 \\
z\_channels & 8 & 8 & 4 & 4 \\
double\_z & True & False & True & False \\
attn\_type & vanilla & vanilla & vanilla & vanilla \\
\midrule
\multicolumn{4}{@{}l}{Bottleneck DiT Configuration} \\
\midrule
input\_size & 4 & 4 & 8 & 8 \\
patch\_size & 1 & 1 &1 & 1 \\
num\_channels & 16 & 8 & 8 & 4 \\
hidden\_size & 256 & 256 & 256 & 256 \\
depth & 4 & 4 & 4 & 4\\
num\_heads & 4 & 4 & 4 & 4\\
mlp\_ratio & 4.0 & 4.0 & 4.0 & 4.0\\
\midrule
\textbf{Total Parameters} & \textbf{91.78M} & \textbf{115.61M} & \textbf{75.22M} & \textbf{94.34M} \\
\bottomrule
\end{tabular}
\end{table}

Table~\ref{tab:score_net_config} lists the structural hyperparameters for the score and transport networks (which are both Diffusion Transformers).
\begin{table}[H]
\centering
\caption{Score and trajectory network configurations across datasets.}
\label{tab:score_net_config}
\begin{tabular}{@{}lcccc@{}}
\toprule
\textbf{Parameter} & \multicolumn{2}{c}{\textbf{CelebA-HQ \& LSUN Church}} & \multicolumn{2}{c}{\textbf{LSUN Bedroom}} \\
\cmidrule(lr){2-3} \cmidrule(lr){4-5}
& Score Net & $\Psi$ Net & Score Net & $\Psi$ Net \\
\midrule
input\_size & 4 & 4 & 8 & 8\\
patch\_size & 1 & 1 & 1 & 1\\
num\_channels & 8 &  8 & 4 & 4\\
hidden\_size  & 512 & 512 & 512 & 512\\
depth & 12 & 8 & 12 & 12 \\
num\_heads & 8 & 8 & 8 & 8 \\
mlp\_ratio & 4.0 & 4.0 & 4.0 & 4.0 \\
dropout  & 0.1 & 0.1 & 0.1 & 0.1 \\
conditioning\_mode & timestep & timestep & timestep & timestep \\
\midrule
\textbf{Total Parameters} & \textbf{57.64M} & \textbf{38.74M} & \textbf{57.64M} & \textbf{57.64M}\\
\bottomrule
\end{tabular}
\end{table}

Table~\ref{tab:training_phases_config} lists the number of training steps for each phase and the number of Picard iterations.

\begin{table}[H]
\centering
\caption{Picard experiment configurations. Phase numbers follow Algorithm~\ref{alg:gae-picard-impl}; num\_periods denotes number of Picard steps.}
\label{tab:training_phases_config}
\begin{tabular}{@{}lccc@{}}
\toprule
\textbf{Parameter} & \textbf{CelebA-HQ} & \textbf{LSUN Church} & \textbf{LSUN Bedroom} \\ 
\midrule
Latent shape & $4 \times 4 \times 8$ & $4 \times 4 \times 8$ & $8 \times 8 \times 4$ \\
phase0\_steps & 50000 & 50000 & 40000 \\
phase1\_steps & 10000 & 10000 & 10000 \\
phase2\_steps & 10000 & 10000 & 10000 \\
phase3\_steps & 20000 & 20000 & 20000 \\
num\_periods & 50 & 50 & 50 \\
$\epsilon$ & 0.05 & 0.1 & 0.1 \\
$T$ & 5 & 5 & 5 \\
\bottomrule
\end{tabular}
\end{table}

To ensure proper rigorous comparison, we reproduced the baseline results for Shortcut Models using the official codebase on all datasets. Table \ref{tab:shortcut_hyperparams} provides the set of hyperparameters used to train and evaluate the Shortcut models.

\begin{table}[H]
\centering
\caption{Hyperparameters used to evaluate Shortcut Models (DiT-B/2) on LSUN-Church, LSUN-Bedroom, and CelebA-HQ ($256 \times 256$).}
\label{tab:shortcut_hyperparams}
\small
\setlength{\tabcolsep}{4pt}
\begin{tabular*}{\textwidth}{@{\extracolsep{\fill}}llccc@{}}
\toprule
\textbf{Category} & \textbf{Parameter} & \textbf{LSUN-Church} & \textbf{LSUN-Bedroom} & \textbf{CelebA-HQ} \\
\midrule
\multirow{3}{*}{\textbf{Data}} 
  & Resolution & $256 \times 256$ & $256 \times 256$ & $256 \times 256$ \\
  & Preprocessing & Center crop & Center crop & Random h-flip \\
  & Conditioning / CFG scale & Uncond.\ ($0.0$) & Uncond.\ ($0.0$) & Uncond.\ ($0.0$) \\
\midrule
\multirow{2}{*}{\textbf{Latent VAE}} 
  & Autoencoder & \multicolumn{3}{c}{Frozen SD-VAE (\texttt{sd-vae-ft-mse})} \\
  & Latent shape ($H \times W \times C$) & $32 \times 32 \times 4$ & $32 \times 32 \times 4$ & $32 \times 32 \times 4$ \\
\midrule
\multirow{5}{*}{\textbf{DiT-B/2}} 
  & Patch size $p$ & $2$ & $2$ & $2$ \\
  & Hidden dimension $d$ & $768$ & $768$ & $768$ \\
  & Transformer blocks / Heads & $12$ / $12$ & $12$ / $12$ & $12$ / $12$ \\
  & MLP ratio & $4\times$ & $4\times$ & $4\times$ \\
  & Dropout / Class dropout & $0.0$ / $1.0$ & $0.0$ / $1.0$ & $0.0$ / $1.0$ \\
\midrule
\multirow{4}{*}{\textbf{Shortcut}} 
  & Max denoising steps $M$ & $128$ & $128$ & $128$ \\
  & Time / Step-size sampling & Discrete-$dt$ / Unif. & Discrete-$dt$ / Unif. & Discrete-$dt$ / Unif. \\
  & Self-consistency ratio ($k$) & $1/8$ & $1/8$ & $1/8$ \\
  & Bootstrap target network & EMA & EMA & EMA \\
\midrule
\multirow{6}{*}{\textbf{Training}} 
  & Optimizer & AdamW & AdamW & AdamW \\
  & Learning rate / Schedule & $10^{-4}$ (Const.) & $10^{-4}$ (Const.) & $10^{-4}$ (Const.) \\
  & AdamW $(\beta_1, \beta_2)$ / Weight decay & $(0.9, 0.999)$ / $0.1$ & $(0.9, 0.999)$ / $0.1$ & $(0.9, 0.999)$ / $0.1$ \\
  & EMA decay rate & $0.999$ & $0.999$ & $0.999$ \\
  & Batch size / Training steps & $64$ / $410\text{k}$ & $64$ / $410\text{k}$ & $64$ / $410\text{k}$ \\
  & Hardware ($8\times$ A100-40GB) & $\sim 12.2\text{ h}$ & $\sim 11.5\text{ h}$ & $\sim 12.0\text{ h}$ \\
\midrule
\multirow{2}{*}{\textbf{Evaluation}} 
  & Sampling step budgets ($\text{NFE}$) & $\{1, 4, 32\}$ & $\{1, 4, 32\}$ & $\{1, 4, 32\}$ \\
  & Final FID sample count & $50{,}000$ & $50{,}000$ & $50{,}000$ \\
\bottomrule
\end{tabular*}
\end{table}

\subsection{Details for the Controlled Comparison}
\label{app:controlled-comparison-details}
We provide the configurations for the controlled comparison on CelebA-HQ in Section~\ref{sec:controlled_comparison}. Table~\ref{tab:controlled_hparams} lists the hyperparameters for PC-VAE, the generative baselines, and the decoder adapted using flow inversion, and Table~\ref{tab:controlled_method_settings} lists the settings specific to each method.

\begin{table}[H]
\centering
\caption{Hyperparameters for the controlled experiments on CelebA-HQ ($4 \times 4 \times 8$ latent shape), and for decoder adaptation using flow inversion.}
\label{tab:controlled_hparams}
\small
\setlength{\tabcolsep}{4pt}
\begin{tabular*}{\textwidth}{@{\extracolsep{\fill}}lccccc@{}}
\toprule
\textbf{Parameter} & \textbf{PC-VAE} & \textbf{Flow Matching} & \textbf{Shortcut} & \textbf{MeanFlow} & \textbf{Flow inversion} \\
\midrule
DiT depth & $12$ ($s_\phi$), $8$ ($\Psi_\theta$) & $12$ & $12$ & $12$ & -- \\
Learning rate & $10^{-5}$ & $10^{-4}$ & $10^{-4}$ & $10^{-4}$ & $5 \times 10^{-5}$ \\
Batch size & $128$ & $128$ & $128$ & $128$ & $64$ \\
EMA decay rate & $0.9999$ & $0.9999$ & $0.999$ & $0.9999$ & $0.9999$ \\
NFE & $1$ & $50, 100$ & $1, 2, 4, 8$ & $1, 2, 4, 8$ & $1$ \\
VAE decoder & Fine-tuned & Frozen & Frozen & Frozen & Fine-tuned \\
\midrule
DiT (shared) & \multicolumn{5}{c}{Patch size $1$, MLP ratio $4$, hidden size / heads $512$ / $8$} \\
Optimizer (shared) & \multicolumn{5}{c}{Adam $(0.9, 0.999)$, no weight decay, gradient clipping at norm $1$} \\
Schedule (shared) & \multicolumn{5}{c}{Linear warmup followed by constant learning rate; fixed EMA decay from step $0$} \\
\bottomrule
\end{tabular*}
\end{table}

\begin{table}[H]
\centering
\caption{Method-specific settings for the controlled experiments. The decoder loss for PC-VAE and flow inversion is $\gL_1 + \gL_{\rm LPIPS} + {\rm PatchGAN}$ adversarial loss.}
\label{tab:controlled_method_settings}
\small
\begin{tabular}{@{}lp{0.78\textwidth}@{}}
\toprule
\textbf{Method} & \textbf{Settings} \\
\midrule
PC-VAE & $T = 5$, $\epsilon = 0.05$; $50$k warmup steps for $s_\phi$, followed by periods of $10$k ($\Psi_\theta$), $10$k ($s_\phi$) and $20$k ($D_\omega$) steps \\
\midrule
Flow Matching & CFM with linear interpolation path (rectified flow); Euler ODE solver \\
\midrule
Shortcut & $M = 128$, maximum denoising steps; $1/8$ bootstrap and $7/8$ flow matching \\
\midrule
MeanFlow & $r < t$ for $25\%$ of samples (otherwise $r = t$), LogitNormal$(-0.4, 1)$ time sampling; adaptive loss weight ($p = 1$) \\
\midrule
Flow inversion & $100$ reverse Euler steps from $\rvx_{t_0}$, with $t_0 = 1$, or $t_0 = 0.9$ ($ 16$ noise samples per latent)\\
\bottomrule
\end{tabular}
\end{table}

{

\subsection{Details for the Comparison with VAE Variants}
\label{app:additional-benchmarking}
We provide the configurations for the comparison on CelebA-HQ at $64\times64$ resolution in Section~\ref{sec:vae_variants}. Table~\ref{tab:vae} describes the pre-trained autoencoder shared by all methods, along with the decoder fine-tuning configuration. Table~\ref{tab:dit} describes the architecture of the score and trajectory networks in PC-VAE, and Table~\ref{tab:hparams-methods} lists the method-specific settings. Figure~\ref{fig:pcvae-samples-over-training} shows samples generated by PC-VAE as Picard iterations progress.

\begin{table}[H]
  \centering
  \small
  \caption{ Details of shared autoencoder architecture (convolutional encoder and decoder, with additional bottleneck DiT added to the encoder and decoder), and decoder fine-tuning configurations.}
  \label{tab:vae}
  \begin{tabular}{@{}ll@{}}
    \toprule
    \multicolumn{2}{@{}l}{\emph{Architecture}} \\
    \hline
    Latent & $4\times4\times4$ ($d = 64$) \\
    Conv.\ encoder / decoder & base width 64, multipliers $(1, 2, 2, 4, 4)$, 2 residual blocks each \\
    Self-attention & encoder: $8\times8$ and $4\times4$; decoder: $4\times4$ \\
    Bottleneck DiTs & hidden size 256, depth 4, 4 heads, patch size 1 \\
    Parameters & encoder 15.2M, decoder 19.1M \\
    Discriminator & PatchGAN, 3 layers, base width 64 (2.8M) \\
    \midrule
    \multicolumn{2}{@{}l}{\emph{Pretraining}} \\
    Data & CelebA-HQ, 30k images at $64\times64$, horizontal flips \\
    Steps, batch size & 100k, 128 \\
    Optimiser & Adam $(0.5, 0.9)$, learning rate $10^{-4}$ \\
    Loss & L1 + LPIPS + $0.5\,\times$ adaptive adversarial + $10^{-6}\,$KL \\
    Discriminator & learning rate $10^{-5}$, from step 25k \\
    \midrule
    \multicolumn{2}{@{}l}{\emph{Decoder fine-tuning (all methods)}} \\
    Optimiser & Adam $(0.5, 0.9)$, learning rate $5\times10^{-5}$, batch size 128 \\
    Discriminator & continued from pretraining, learning rate $10^{-5}$ \\
    Sampling & EMA of the decoder weights, decay 0.9999 \\
    \bottomrule
  \end{tabular}
\end{table}

\begin{table}[H]
  \centering
  \small
  \caption{ DiT architecture used for PC-VAE's map $\Psi_\theta$ and score network.}
  \label{tab:dit}
  \begin{tabular}{@{}ll@{}}
    \toprule
     \multicolumn{2}{@{}l}{\emph{Architecture}} \\
     \hline
    Input & $4\times4\times4$ latent, patch size 1 (16 tokens) \\
    Hidden size, depth, heads & 256, 12, 8 \\
    MLP ratio, dropout & 4, 0.1 \\
    Conditioning (adaLN-Zero) & time $t$  \\
    Parameters & 14.5M \\
    Optimiser & Adam $(0.9, 0.999)$, learning rate $10^{-4}$, no weight decay \\
    Gradient clipping & norm 1 \\
    \bottomrule
  \end{tabular}
\end{table}

\begin{table}[H]
  \centering
  \small
  \setlength{\tabcolsep}{4pt}
  \caption{Method-specific settings. PC-VAE uses 5k-step score warm-up, 20 iterations of 2k flow, 2k score and
    4k decoder steps, and 10k final decoder steps (for a total of 175k training steps); the other methods train all their parameters
    jointly for 200k steps. Fine-tuned encoders use the decoder's learning rate ($5\times10^{-5}$) and the
    pseudo-images $10^{-4}$.}
  \label{tab:hparams-methods}
  \begin{tabular}{@{}lllll@{}}
    \toprule
    & PC-VAE & WAE & VampPrior \\
    \midrule
    Encoder & frozen & fine-tuned & fine-tuned \\
    Latent model & $\Psi_\theta$, score network & -- & 500 pseudo-images \\
    Sampling prior & $\mathcal{N}(0, \mathbf{I})$ & $\mathcal{N}(0, \mathbf{I})$ & VampPrior \\
    Key parameters & $\epsilon = 0.1$, $T = 5$ & $\lambda = 1.2 \times 10^5$ & $\beta = 0.255$ \\
    Steps & 175k & 200k & 200k \\
    \bottomrule
  \end{tabular}
\end{table}

\begin{figure}[htb!]
    \centering
    \includegraphics[width=0.8\linewidth]{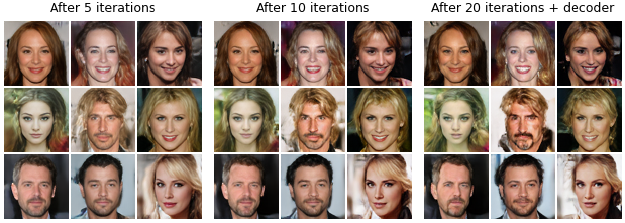}
    \caption{ Samples from PC-VAE after 5,10 and 20 Picard iterations + 10k final decoder steps.}
    \label{fig:pcvae-samples-over-training}
\end{figure}
}

\newpage
\section{Additional Experiments}
{

\subsection{2-D Illustration}
Figure~\ref{fig:toy2d-trajectory} shows the learnt WGF on two 2D datasets (2 moons and Spirals), and Figures~\ref{fig:two-moons-iterations} and~\ref{fig:spirals-iterations} show the intermediate Picard iterations.
\begin{figure}[htb!]
  \centering
  \includegraphics[width=\textwidth]{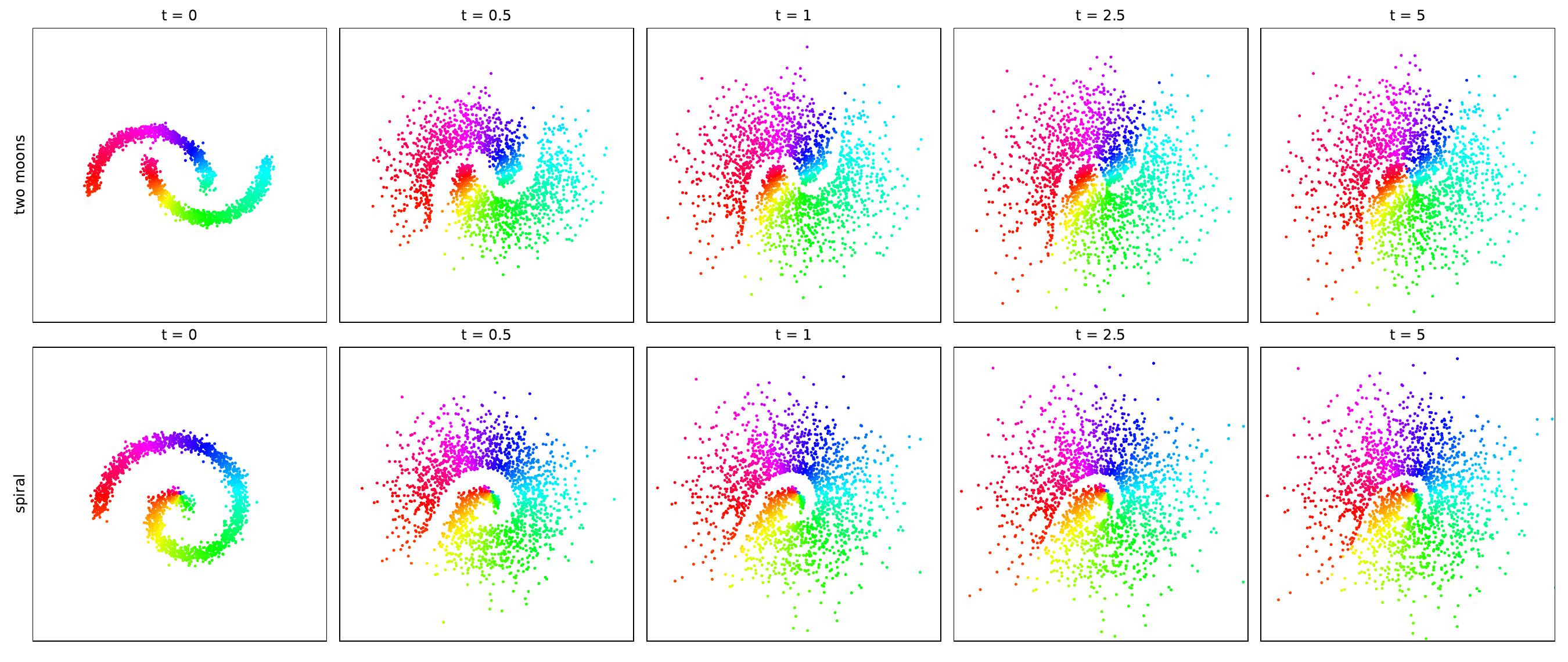}
  \caption{ Illustration of the learnt WGF on 2 Moons and Spirals dataset, with $\epsilon = 0.05$. Points are colored by the angle of $x_0$.}
  \label{fig:toy2d-trajectory}
\end{figure}

\begin{figure}[!htbp]
    \centering
    \includegraphics[width=0.77\linewidth]{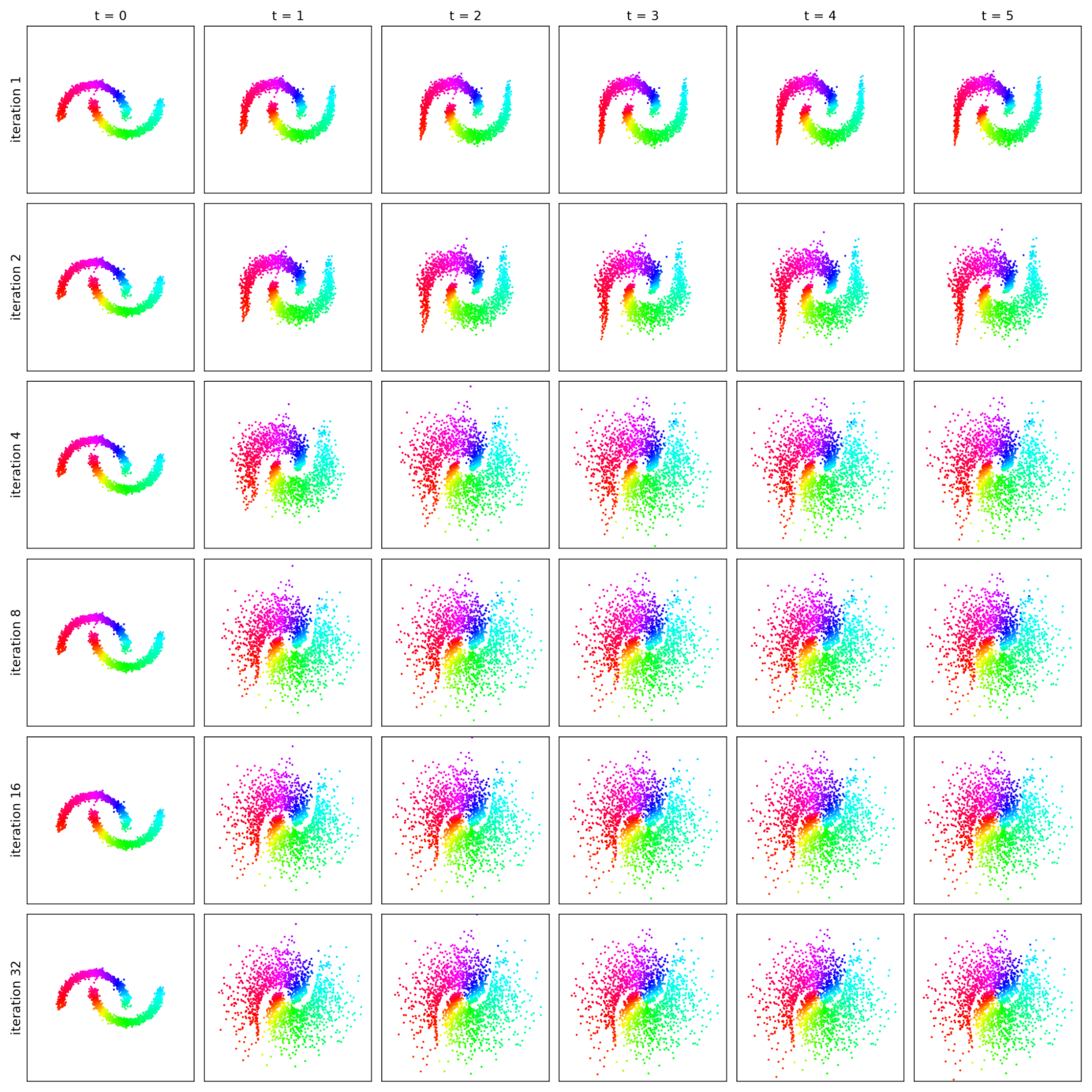}
    \caption{ Illustration of trajectories after 1, 2, 4, 8,16 and 32 Picard iterations on the 2-Moons dataset.}
    \label{fig:two-moons-iterations}
\end{figure}

\begin{figure}[!htbp]
    \centering
    \includegraphics[width=0.9\linewidth]{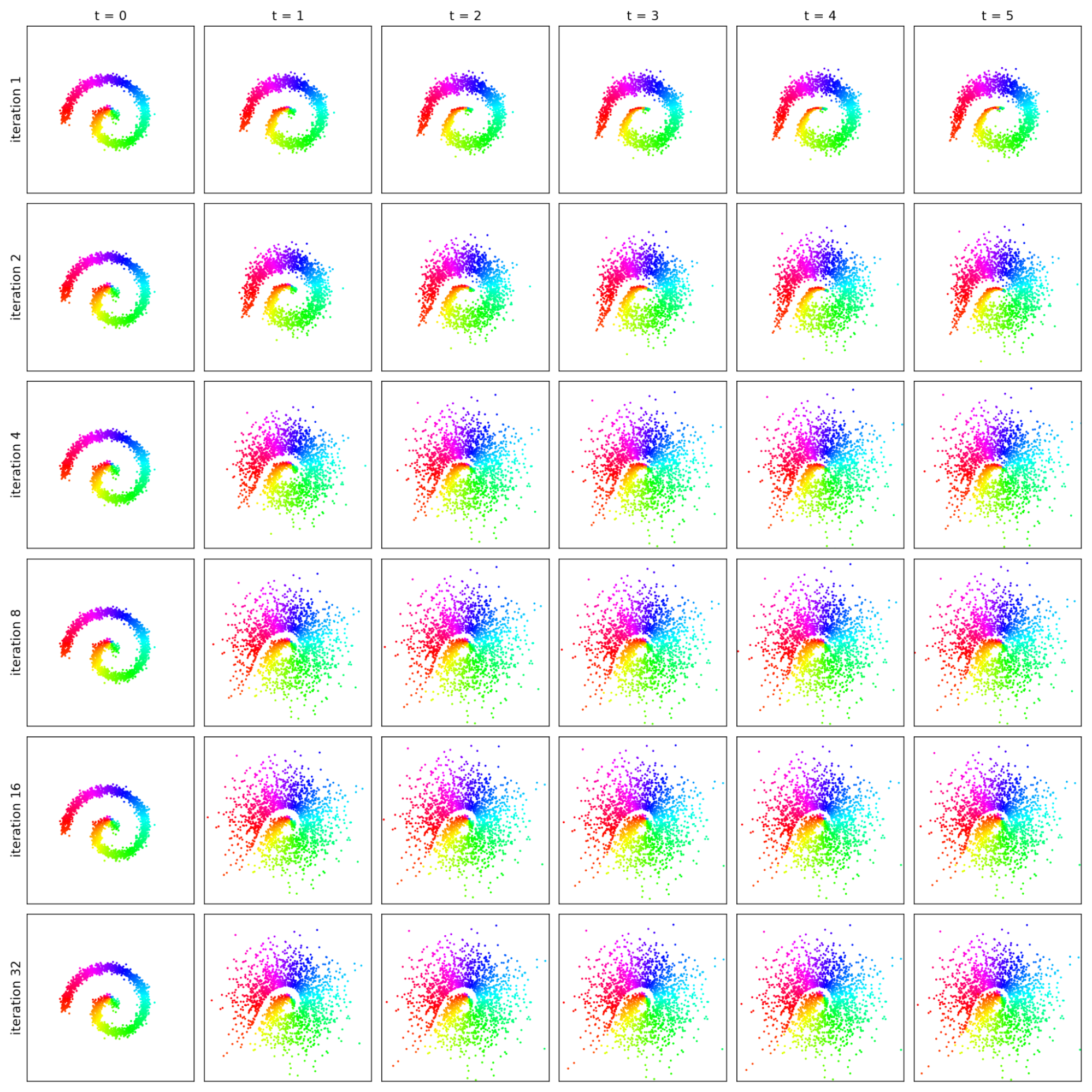}
    \caption{ Illustration of trajectories after 1, 2, 4, 8,16 and 32 Picard iterations on the spirals dataset.}
    \label{fig:spirals-iterations}
\end{figure}

\clearpage
\subsection{Ablations}
\label{sec:ablations}
We perform ablations for PC-VAE, for three parameters: $\epsilon$ (smoothing parameter), $T$ (terminal time), and latent shape $H\times W\times C$. Table~\ref{tab:ablation_baseline_config} contains the ablation baseline configurations for each dataset.

\begin{table}[H]
\centering
\caption{Ablation baseline configurations. Phase numbers follow Algorithm~\ref{alg:gae-picard-impl}; num\_periods denotes number of Picard steps.}
\label{tab:ablation_baseline_config}
\begin{tabular}{@{}lccc@{}}
\toprule
\textbf{Parameter} & \textbf{CelebA-HQ} & \textbf{LSUN Church} & \textbf{LSUN Bedroom} \\ 
\midrule
Latent shape & $4 \times 4 \times 8$ & $4 \times 4 \times 8$ & $8 \times 8 \times 4$ \\
phase0\_steps & 50000 & 50000 & 50000 \\
phase1\_steps & 10000 & 10000 & 10000 \\
phase2\_steps & 10000 & 10000 & 10000 \\
phase3\_steps & 20000 & 20000 & 20000 \\
num\_periods & 50 & 50 & 50 \\
$\epsilon$ & 0.1 & 0.1 & 0.1 \\
$T$ & 5 & 5 & 5 \\
\bottomrule
\end{tabular}
\end{table}

The network architectures are the same as in \ref{sec: experimental_details}, with the only difference being that for LSUN Bedroom the depth of $\Psi_\theta$ is $8$ (instead of $12$ earlier). Consequently, for LSUN Bedroom the baseline configuration in Table~\ref{tab:ablations} differs from that used in Table~\ref{tab:generation_benchmarks}.

Table \ref{tab:ablations} contains the ablations across all 3 datasets for each of the chosen parameters. We did not include latent shape $4\times 4 \times 8$ for LSUN Bedroom as the pretrained VAE had poor reconstruction.
\begin{table}[H]
  \caption{Ablations evaluated across CelebA-HQ, LSUN Church and Bedroom.}
  \label{tab:ablations}
  \centering
  \begin{tabular}{llccc}
    \toprule
    \multirow{2}{*}{\textbf{Parameter}} & \multirow{2}{*}{\textbf{Value}} & \multicolumn{3}{c}{\textbf{FID} ($\downarrow$)} \\
    \cmidrule(lr){3-5}
    & & \textbf{CelebA-HQ} & \textbf{LSUN Church} & \textbf{LSUN Bedroom} \\
    \midrule
    \multirow{3}{*}{$\epsilon$} 
      & $\epsilon = 0.05$                     & 9.95 & 6.53 & 8.83 \\
      & $\epsilon = 0.1$                     & 10.68 & 6.49 & 8.03 \\
      & $\epsilon = 0.2$  & 16.77 & 8.99 & 10.03 \\
    \midrule
    \multirow{3}{*}{Latent shape} 
      & $4 \times 4 \times 8$                & 10.68 & 6.49 & -- \\
      & $8 \times 8 \times 4$  & 18.56 & 8.68 & 8.03 \\
      & $16 \times 16 \times 4$              & 24.87 & 12.90 & 11.04 \\
    \midrule
    \multirow{3}{*}{$T$} 
      & $T = 5$             & 10.68 & 6.49 & 8.03 \\
      & $T = 7.5$ & 12.37 & 6.70 & 8.77 \\
      & $T = 10$                 & 14.25 & 7.00 & 10.20 \\
    \bottomrule
  \end{tabular}
\end{table}

\begin{table}[H]
    \centering
    \small
    \caption{Discrepancy metrics (against $ \gN(0, \mathbf{I})$) across the ablated values of $T$ on CelebA-HQ, with a Gaussian floor reference. See Appendix~\ref{sec:latent-diagnostics} for details on how Fisher information is computed.}
    \begin{tabular}{lcccc}
        \toprule
        Metric & Gaussian floor & $T=5$ & $T=7.5$ & $T=10$ \\
        \midrule
        Sliced Wasserstein
        & 0.016 & 0.068 & 0.070 & 0.071 \\
        Squared MMD
        & $3\times10^{-6}$ & $1.2\times10^{-3}$
        & $1.17\times10^{-3}$ & $1.33\times10^{-3}$ \\
        Fisher Information
        & -- & 10.04 & 9.86 & 10.28 \\
        \bottomrule
    \end{tabular}

    \label{tab:metrics-vs-t}
\end{table}

\clearpage
\subsection{Additional Latent Distribution Diagnostics}
\label{sec:latent-diagnostics}

To investigate whether PC-VAE aligns the latent distribution with the standard Gaussian prior, we examine two diagnostics, namely the relative Fisher information of the smoothed latent distribution and the empirical covariance matrix of the terminal latents.

\textbf{Estimated Fisher Information.} At the end of each Picard step $n$, we compute an estimate of the relative Fisher information between $p_{\rvx^n_T, \epsilon}$ and $q = \gN(0, \mathbf{I})$, where $\rvx^n_T = \Psi_\theta(\rvx_0, T)$. The exact Fisher information is given by
\begin{align}
    I( p_{\rvx^n_T, \epsilon} \| q) &= \E\left[ \norm{\nabla \log \frac{p_{\rvx^n_T, \epsilon}(a \rvx^n_T + \sigma \rvz)}{q(a \rvx^n_T + \sigma \rvz)}}^2\right] \\
    &= \E\left[ \norm{\nabla \log p_{\rvx^n_T, \epsilon}(a \rvx^n_T + \sigma \rvz) + a \rvx^n_T + \sigma \rvz}^2 \right].
\end{align}
For our estimate of the Fisher information, the smoothed score $\nabla \log p_{\rvx^n_T, \epsilon}$ is approximated by the score network $s_\phi(\cdot, T)$, and we perform an empirical average. Figure~\ref{fig:fisher_info_plot} shows the estimated Fisher information plot versus the Picard step, for the LSUN Bedroom PC-VAE experiment reported in Section~\ref{sec:experiments}. We observe that the relative Fisher information decreases with $n$, which indicates that the smoothed distributions $p_{\rvx^n_T, \epsilon}$ become closer to $q$. 

\begin{figure}[H]
    \centering
    \includegraphics[width=0.65\linewidth]{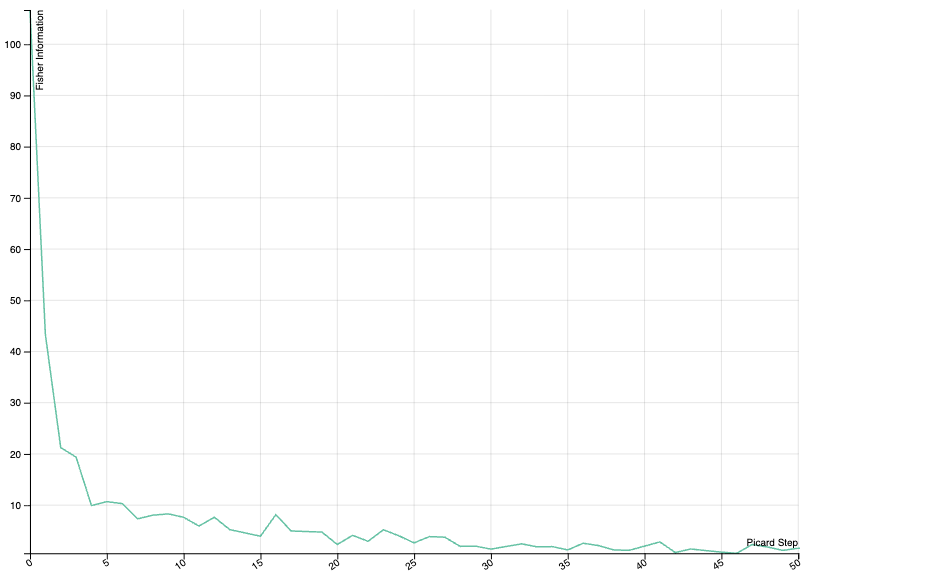}
    \caption{Estimated relative Fisher Information versus Picard step.}
    \label{fig:fisher_info_plot}
\end{figure}

\textbf{Empirical covariance matrix.} We also compute the empirical covariance matrix of the latent embeddings. Since the target distribution $q$ has identity covariance, the empirical covariance matrix provides a second-order diagnostic for prior alignment. In Figure~\ref{fig:pcvae_cov}, we observe that the empirical covariance matrix of the PC-VAE embeddings (i.e., $ \Psi( E(\rvu_0), T), \rvu_0 \sim p_{\rm data}$) for the same LSUN Bedroom PC-VAE experiment is indeed close to identity.
\begin{figure}[H]
    \centering
    \includegraphics[width=0.40\linewidth]{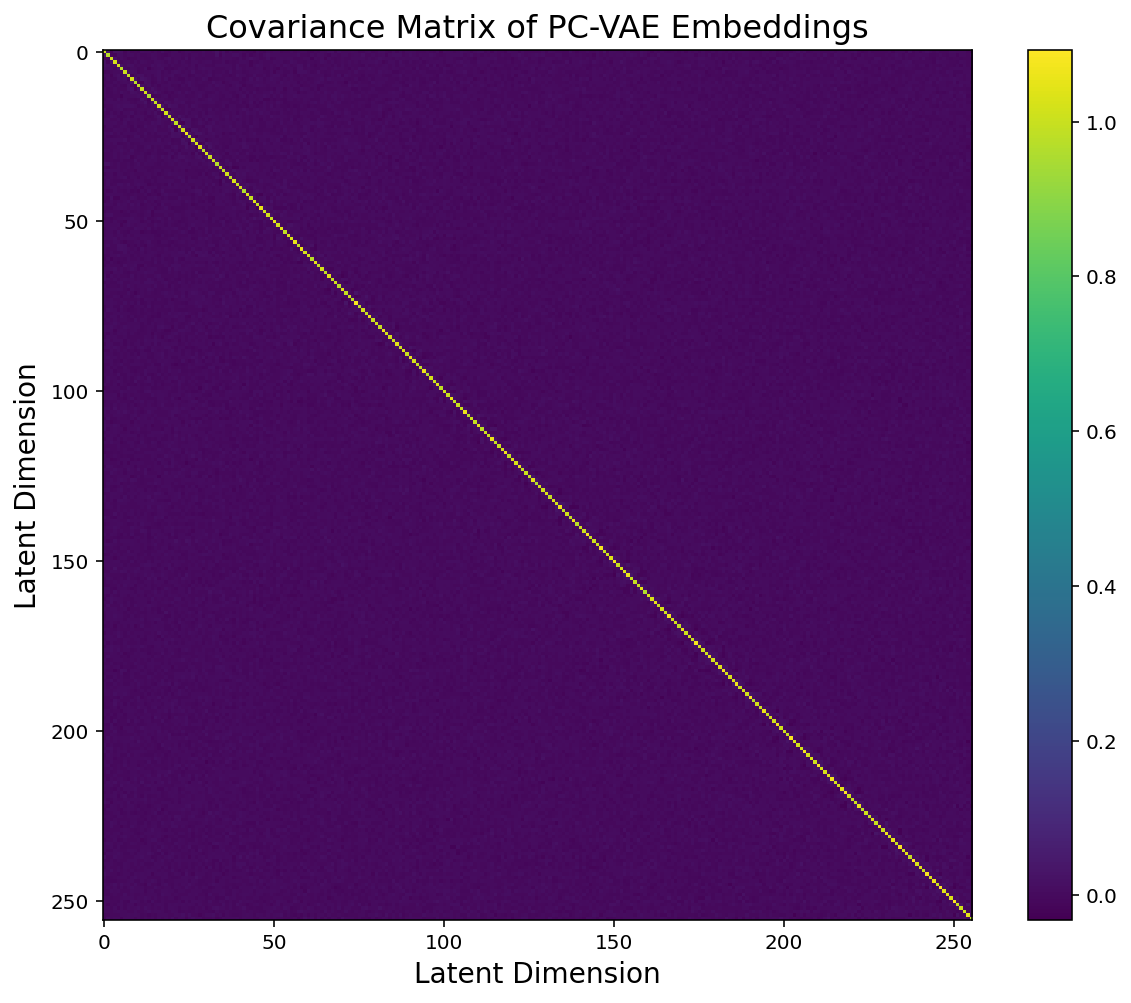}
    \caption{Empirical covariance matrix of PC-VAE embeddings, visualized as a heatmap.}
    \label{fig:pcvae_cov}
\end{figure}

\clearpage
\subsection{PC-VAE in Pixel Space}
Since the theoretical formulation of PC-VAE does not rely on having an encoder, we can consider a setting where we learn the WGF directly in pixel space (i.e., the initial distribution $\rvx_0 \sim p_0$ is the data distribution, and is flowed towards $q = \gN(0, \mathbf{I})$), and a ``decoder" learns to reconstruct $\rvx_0$ from the terminal image $\rvx_T = \Psi(\rvx_0,T)$. We demonstrate this on the MNIST dataset (Figure~\ref{fig:MNIST}).

Recall that Theorem~\ref{thm:convergence_to_gaussian} requires a finite initial KL divergence (i.e., $ \KL(p_0 \| q) < \infty$) in order for the WGF to converge. Furthermore, since our WGF involves a smooth velocity field (due to Gaussian smoothing), the ODE solution is well defined, and it cannot transport a low-dimensional distribution to a standard Gaussian. Since the MNIST data distribution is supported on a much smaller dimensional manifold (since a significant number of pixels are always black), it is necessary to add some noise to the data distribution first to ensure that the finite KL condition is satisfied. In our experiment, we first noise $\rvx_0 \sim p_0$ to $\widetilde\rvx_0 = 2(\rvx_0 - \E[\rvx_0]) + 0.8 \rvz$, and $\widetilde\rvx_0$ is the initial condition for the WGF. PC-VAE is then implemented with 20 Picard iterations (with $\epsilon = 0.2, T=5$), and a decoder is trained at the end using only $L_1$ reconstruction loss. Generation is done by sampling a Gaussian $\rvz \sim \gN(0, \mathbf{I})$ in the pixel space and applying the decoder.

To isolate the effect of the learned WGF, we also perform an ablation where we train a decoder to only reconstruct from the noised image $\widetilde\rvx_0$ (using $L_1$ reconstruction loss), and as we would expect, the generation quality is not good (see bottom of Figure~\ref{fig:MNIST}).

\begin{figure}[H]
    \centering
    \includegraphics[width=0.36 \textwidth]{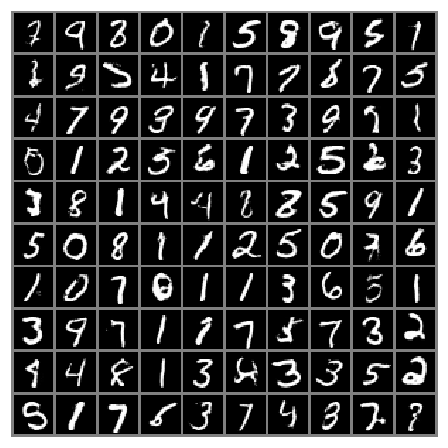}
    \vspace{0.5 em}
    \includegraphics[width=0.69 \textwidth]{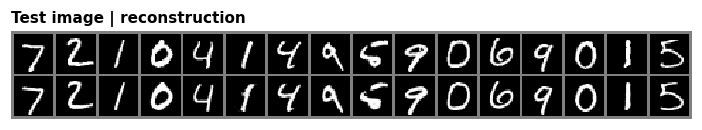}
    \vspace{0.5 em}
    \includegraphics[width=0.36 \textwidth]{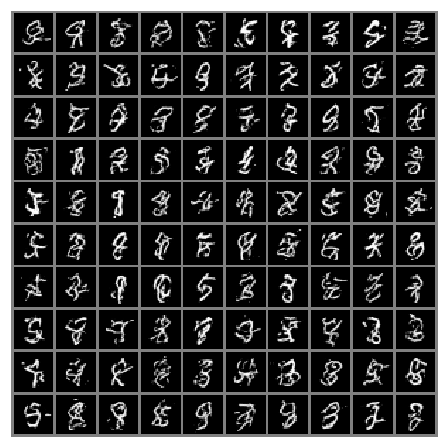}
    \caption{Pixel-space experiment on MNIST. Top: Generation using PC-VAE. Middle: Reconstruction using PC-VAE. Bottom: Generation using just a decoder trained on reconstructing noised images.}
    \label{fig:MNIST}
\end{figure}
}
\clearpage
\section{Generated Samples}
\label{app:more-generated-samples}

In this section we provide extended qualitative results for all 3 datasets used. The following figures contain uncurated, randomly generated images to illustrate the generation quality.

\begin{figure*}[!ht]
\centering
\setlength{\tabcolsep}{0pt} % Remove horizontal space between columns
\renewcommand{\arraystretch}{0} % Remove vertical space between rows

\begin{tabular}{*{8}{c}}
    % Row 1 (00 to 07)
    \includegraphics[width=0.125\linewidth]{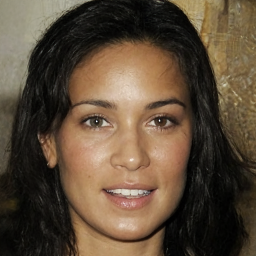} &
    \includegraphics[width=0.125\linewidth]{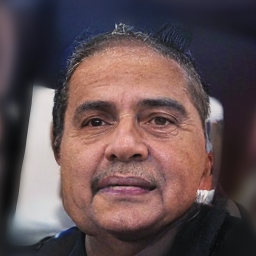} &
    \includegraphics[width=0.125\linewidth]{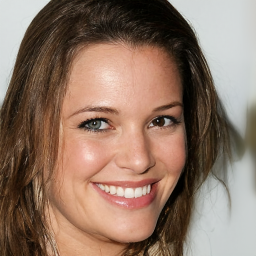} &
    \includegraphics[width=0.125\linewidth]{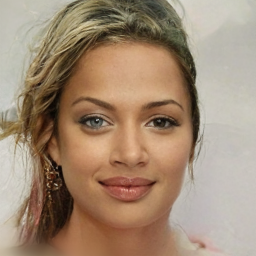} &
    \includegraphics[width=0.125\linewidth]{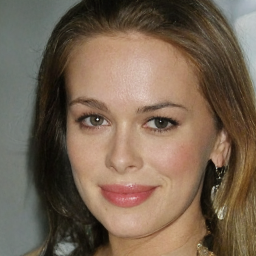} &
    \includegraphics[width=0.125\linewidth]{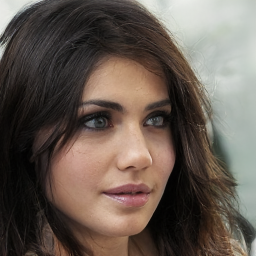} &
    \includegraphics[width=0.125\linewidth]{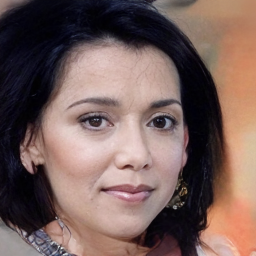} &
    \includegraphics[width=0.125\linewidth]{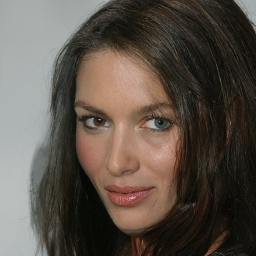} \\
    % Row 2 (08 to 15)
    \includegraphics[width=0.125\linewidth]{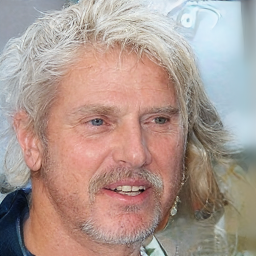} &
    \includegraphics[width=0.125\linewidth]{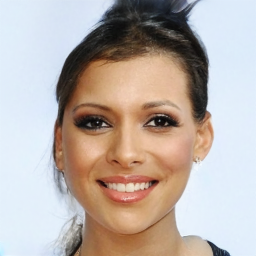} &
    \includegraphics[width=0.125\linewidth]{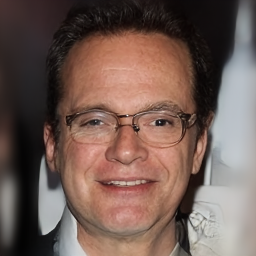} &
    \includegraphics[width=0.125\linewidth]{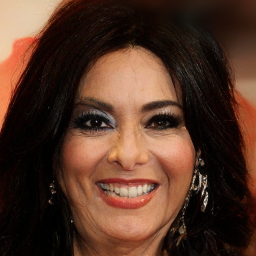} &
    \includegraphics[width=0.125\linewidth]{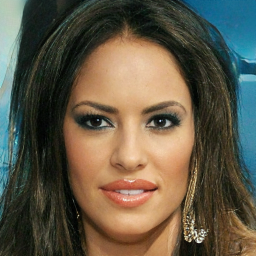} &
    \includegraphics[width=0.125\linewidth]{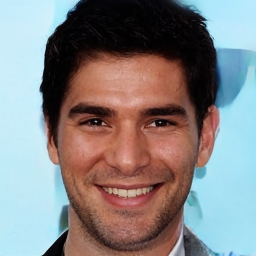} &
    \includegraphics[width=0.125\linewidth]{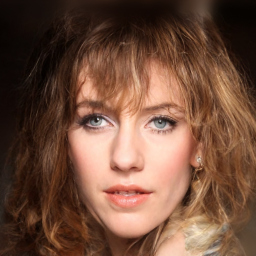} &
    \includegraphics[width=0.125\linewidth]{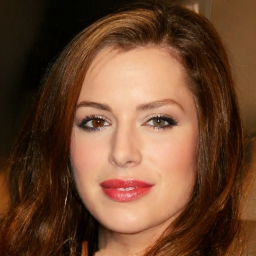} \\
    % Row 3 (16 to 23)
    \includegraphics[width=0.125\linewidth]{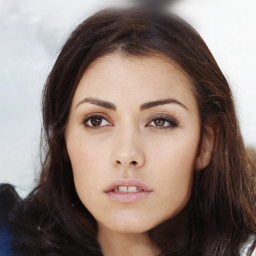} &
    \includegraphics[width=0.125\linewidth]{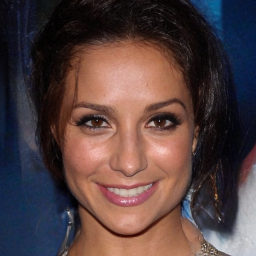} &
    \includegraphics[width=0.125\linewidth]{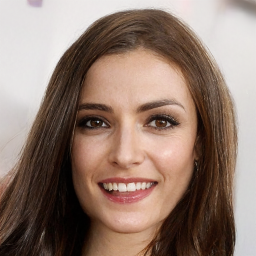} &
    \includegraphics[width=0.125\linewidth]{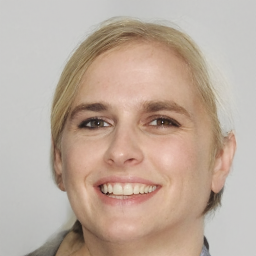} &
    \includegraphics[width=0.125\linewidth]{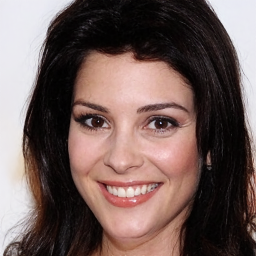} &
    \includegraphics[width=0.125\linewidth]{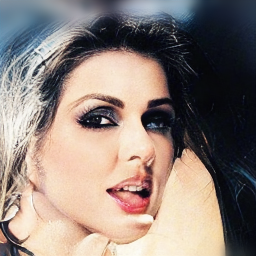} &
    \includegraphics[width=0.125\linewidth]{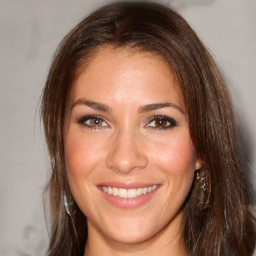} &
    \includegraphics[width=0.125\linewidth]{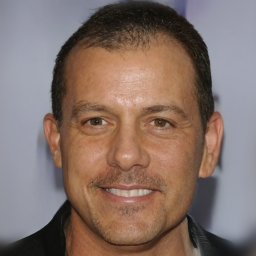} \\
    % Row 4 (24 to 31)
    \includegraphics[width=0.125\linewidth]{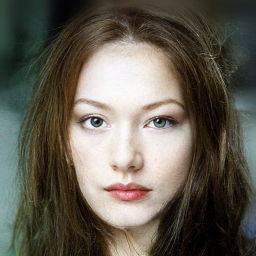} &
    \includegraphics[width=0.125\linewidth]{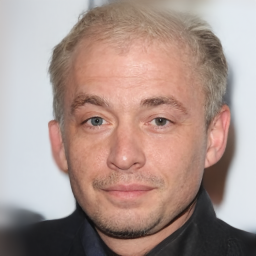} &
    \includegraphics[width=0.125\linewidth]{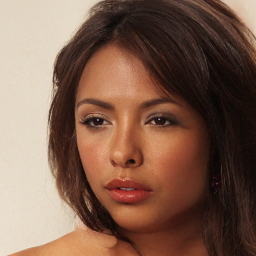} &
    \includegraphics[width=0.125\linewidth]{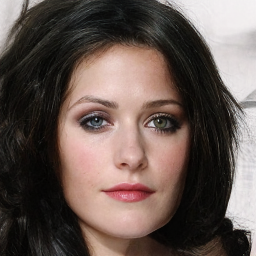} &
    \includegraphics[width=0.125\linewidth]{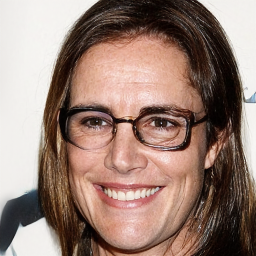} &
    \includegraphics[width=0.125\linewidth]{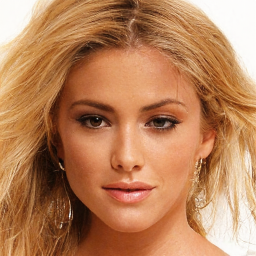} &
    \includegraphics[width=0.125\linewidth]{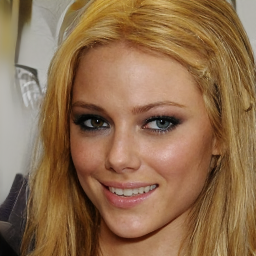} &
    \includegraphics[width=0.125\linewidth]{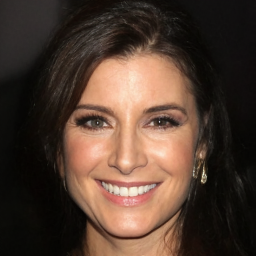} \\
    % Row 5 (32 to 39)
    \includegraphics[width=0.125\linewidth]{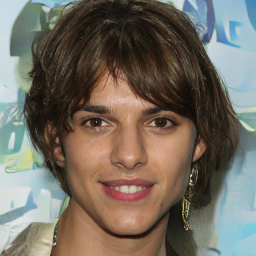} &
    \includegraphics[width=0.125\linewidth]{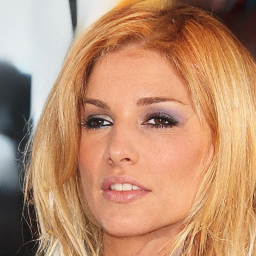} &
    \includegraphics[width=0.125\linewidth]{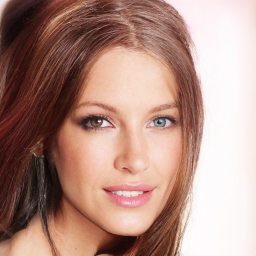} &
    \includegraphics[width=0.125\linewidth]{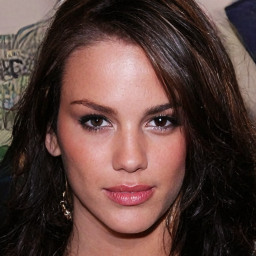} &
    \includegraphics[width=0.125\linewidth]{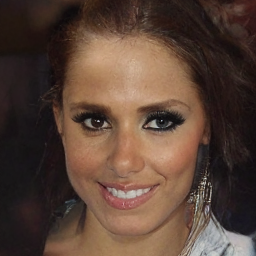} &
    \includegraphics[width=0.125\linewidth]{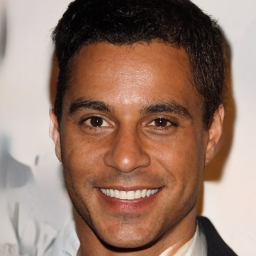} &
    \includegraphics[width=0.125\linewidth]{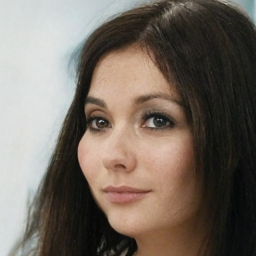} &
    \includegraphics[width=0.125\linewidth]{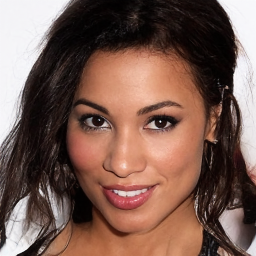} \\
    % Row 6 (40 to 47)
    \includegraphics[width=0.125\linewidth]{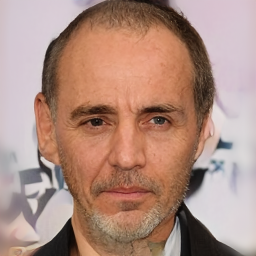} &
    \includegraphics[width=0.125\linewidth]{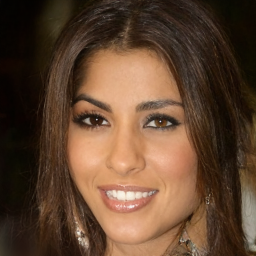} &
    \includegraphics[width=0.125\linewidth]{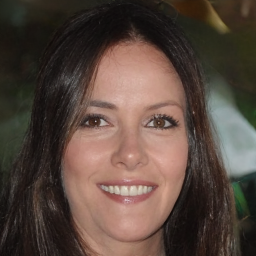} &
    \includegraphics[width=0.125\linewidth]{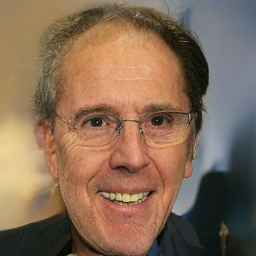} &
    \includegraphics[width=0.125\linewidth]{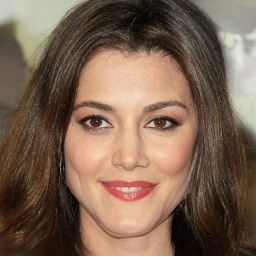} &
    \includegraphics[width=0.125\linewidth]{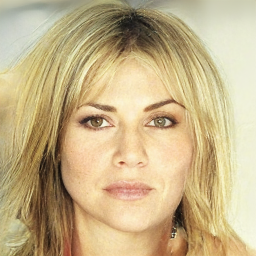} &
    \includegraphics[width=0.125\linewidth]{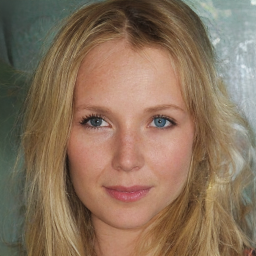} &
    \includegraphics[width=0.125\linewidth]{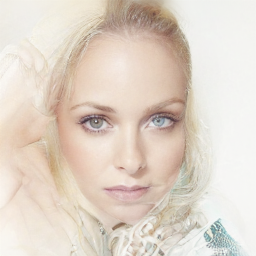} \\
    % Row 7 (48 to 55)
    \includegraphics[width=0.125\linewidth]{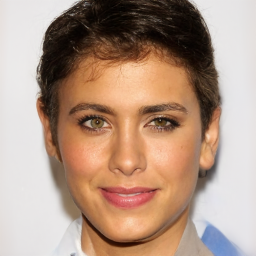} &
    \includegraphics[width=0.125\linewidth]{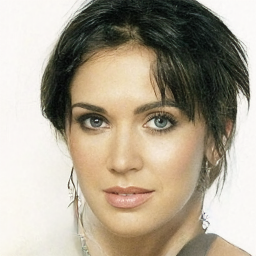} &
    \includegraphics[width=0.125\linewidth]{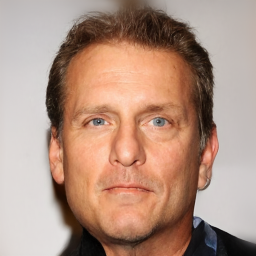} &
    \includegraphics[width=0.125\linewidth]{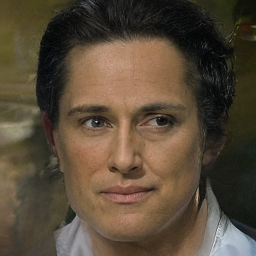} &
    \includegraphics[width=0.125\linewidth]{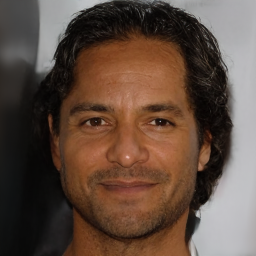} &
    \includegraphics[width=0.125\linewidth]{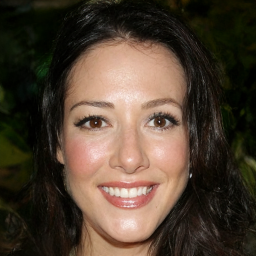} &
    \includegraphics[width=0.125\linewidth]{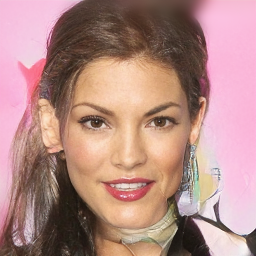} &
    \includegraphics[width=0.125\linewidth]{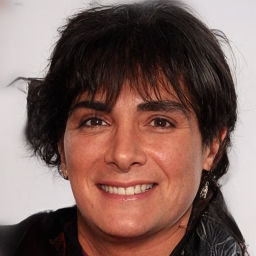} \\
    % Row 8 (56 to 63)
    \includegraphics[width=0.125\linewidth]{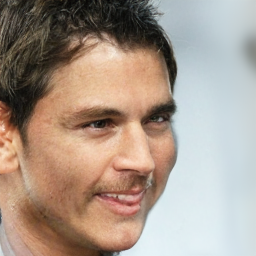} &
    \includegraphics[width=0.125\linewidth]{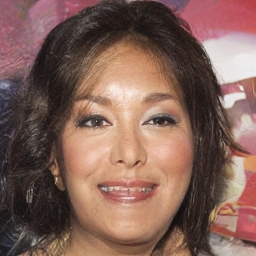} &
    \includegraphics[width=0.125\linewidth]{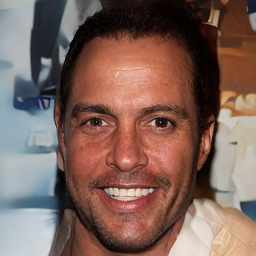} &
    \includegraphics[width=0.125\linewidth]{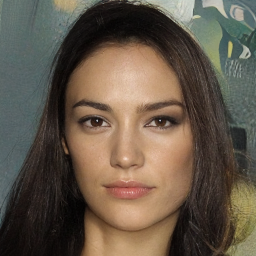} &
    \includegraphics[width=0.125\linewidth]{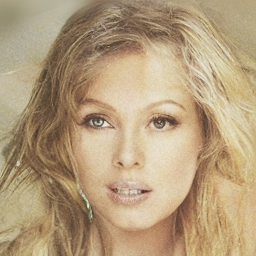} &
    \includegraphics[width=0.125\linewidth]{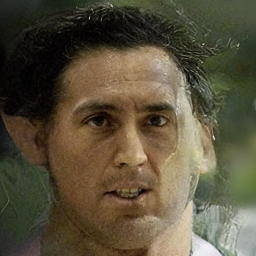} &
    \includegraphics[width=0.125\linewidth]{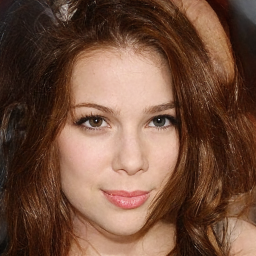} &
    \includegraphics[width=0.125\linewidth]{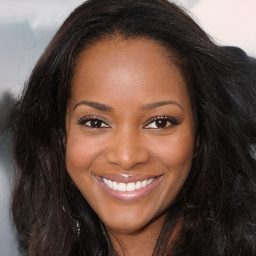}
\end{tabular}
\caption{Uncurated samples generated by PC-VAE model trained on \textbf{CelebA-HQ}. Samples are drawn randomly without cherry-picking or rejection sampling.}
\label{fig:celeba_grid}
\end{figure*}

\clearpage 

\begin{figure*}[!ht]
\centering
\setlength{\tabcolsep}{0pt} % Remove horizontal space between columns
\renewcommand{\arraystretch}{0} % Remove vertical space between rows

\begin{tabular}{*{8}{c}}
    % Row 1 (00 to 07)
    \includegraphics[width=0.125\linewidth]{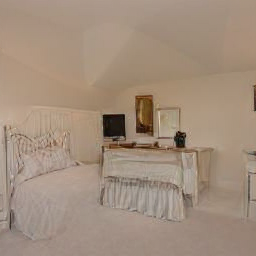} &
    \includegraphics[width=0.125\linewidth]{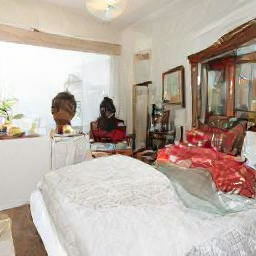} &
    \includegraphics[width=0.125\linewidth]{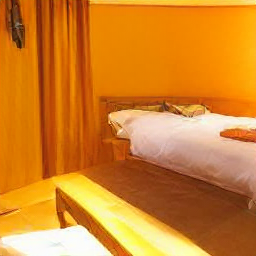} &
    \includegraphics[width=0.125\linewidth]{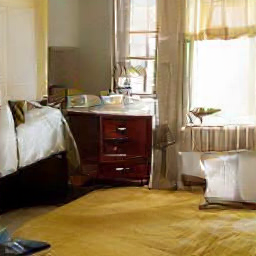} &
    \includegraphics[width=0.125\linewidth]{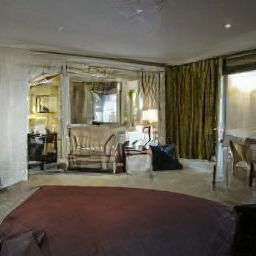} &
    \includegraphics[width=0.125\linewidth]{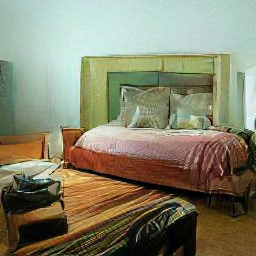} &
    \includegraphics[width=0.125\linewidth]{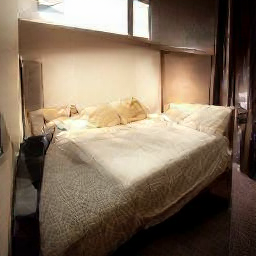} &
    \includegraphics[width=0.125\linewidth]{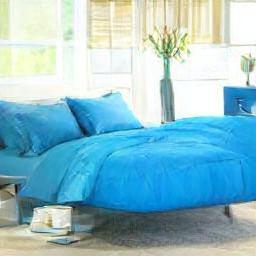} \\
    % Row 2 (08 to 15)
    \includegraphics[width=0.125\linewidth]{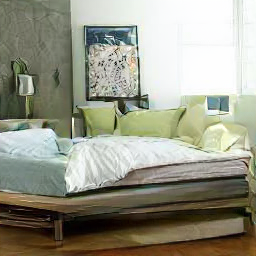} &
    \includegraphics[width=0.125\linewidth]{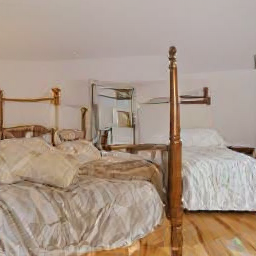} &
    \includegraphics[width=0.125\linewidth]{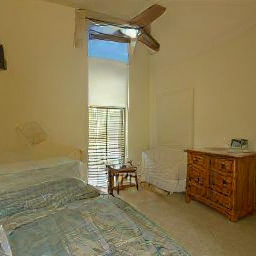} &
    \includegraphics[width=0.125\linewidth]{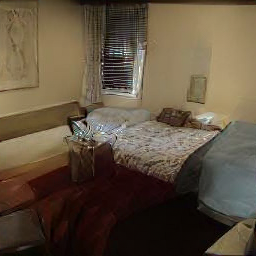} &
    \includegraphics[width=0.125\linewidth]{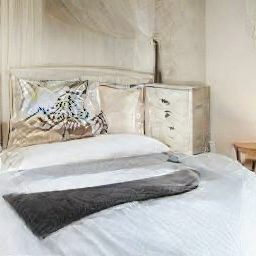} &
    \includegraphics[width=0.125\linewidth]{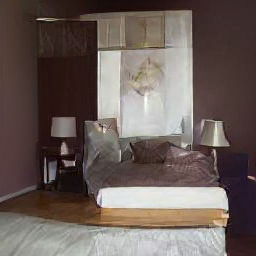} &
    \includegraphics[width=0.125\linewidth]{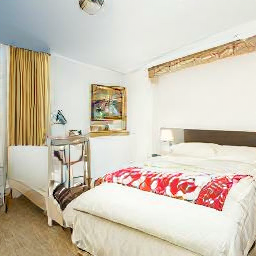} &
    \includegraphics[width=0.125\linewidth]{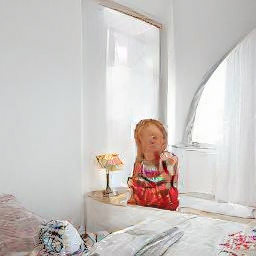} \\
    % Row 3 (16 to 23)
    \includegraphics[width=0.125\linewidth]{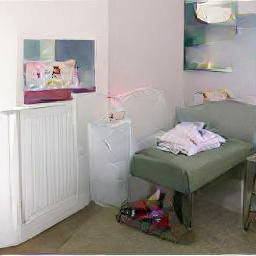} &
    \includegraphics[width=0.125\linewidth]{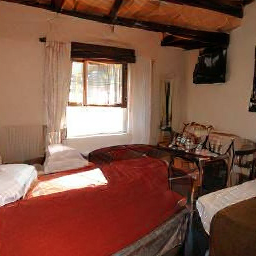} &
    \includegraphics[width=0.125\linewidth]{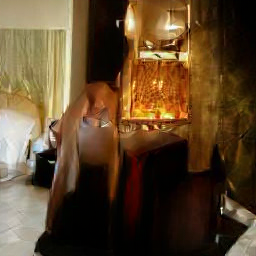} &
    \includegraphics[width=0.125\linewidth]{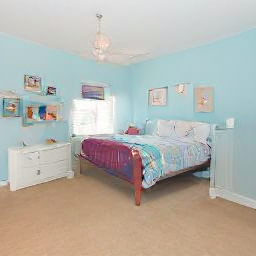} &
    \includegraphics[width=0.125\linewidth]{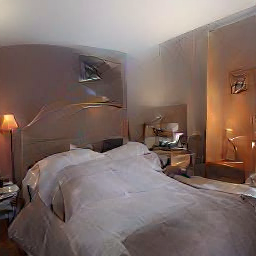} &
    \includegraphics[width=0.125\linewidth]{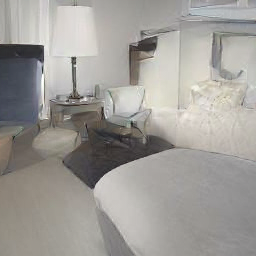} &
    \includegraphics[width=0.125\linewidth]{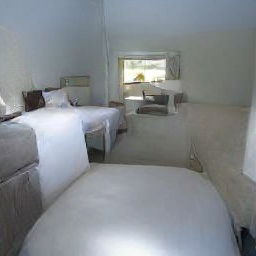} &
    \includegraphics[width=0.125\linewidth]{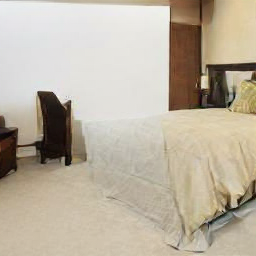} \\
    % Row 4 (24 to 31)
    \includegraphics[width=0.125\linewidth]{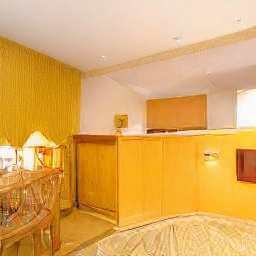} &
    \includegraphics[width=0.125\linewidth]{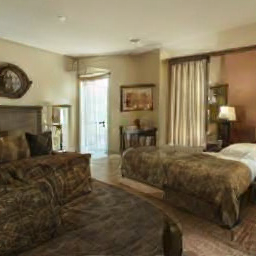} &
    \includegraphics[width=0.125\linewidth]{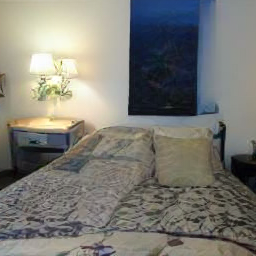} &
    \includegraphics[width=0.125\linewidth]{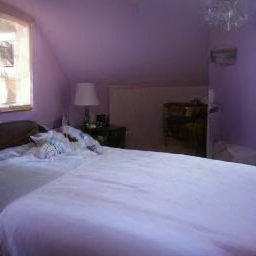} &
    \includegraphics[width=0.125\linewidth]{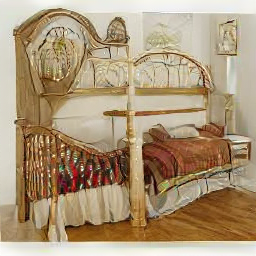} &
    \includegraphics[width=0.125\linewidth]{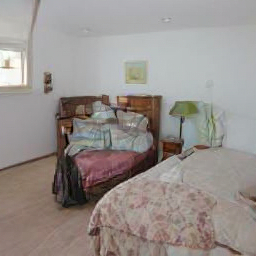} &
    \includegraphics[width=0.125\linewidth]{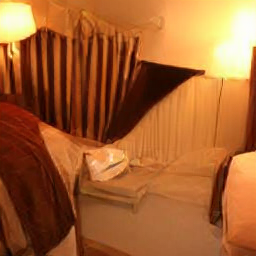} &
    \includegraphics[width=0.125\linewidth]{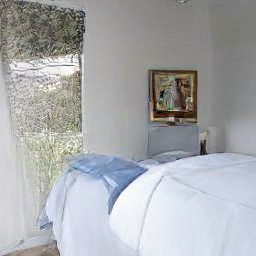} \\
    % Row 5 (32 to 39)
    \includegraphics[width=0.125\linewidth]{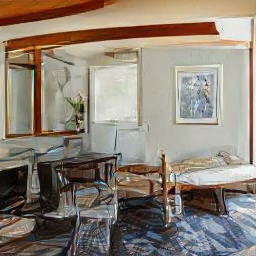} &
    \includegraphics[width=0.125\linewidth]{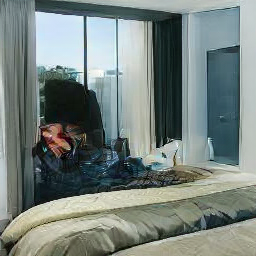} &
    \includegraphics[width=0.125\linewidth]{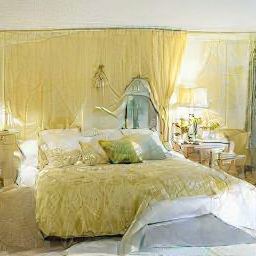} &
    \includegraphics[width=0.125\linewidth]{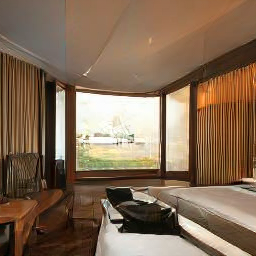} &
    \includegraphics[width=0.125\linewidth]{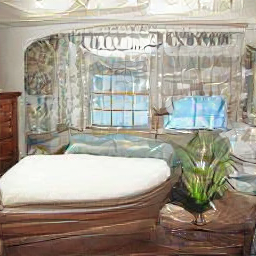} &
    \includegraphics[width=0.125\linewidth]{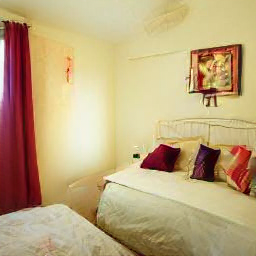} &
    \includegraphics[width=0.125\linewidth]{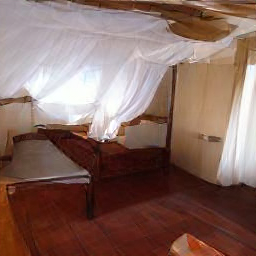} &
    \includegraphics[width=0.125\linewidth]{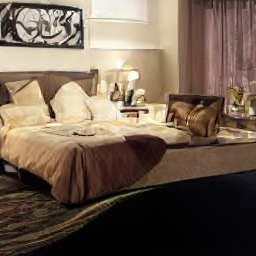} \\
    % Row 6 (40 to 47)
    \includegraphics[width=0.125\linewidth]{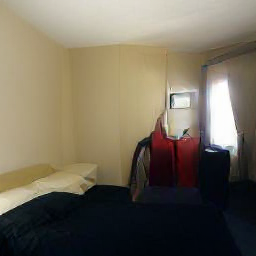} &
    \includegraphics[width=0.125\linewidth]{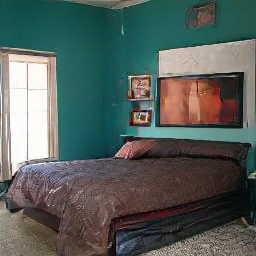} &
    \includegraphics[width=0.125\linewidth]{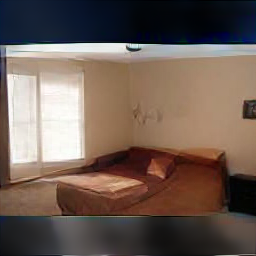} &
    \includegraphics[width=0.125\linewidth]{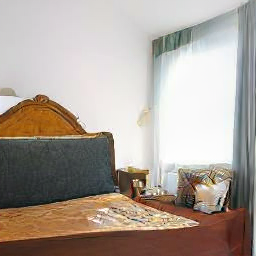} &
    \includegraphics[width=0.125\linewidth]{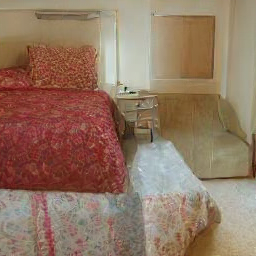} &
    \includegraphics[width=0.125\linewidth]{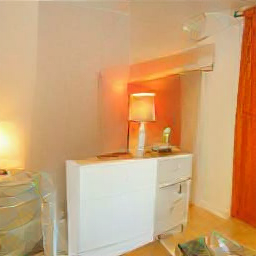} &
    \includegraphics[width=0.125\linewidth]{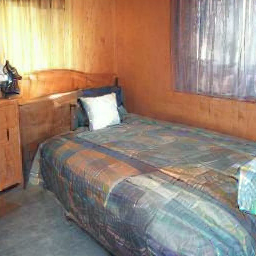} &
    \includegraphics[width=0.125\linewidth]{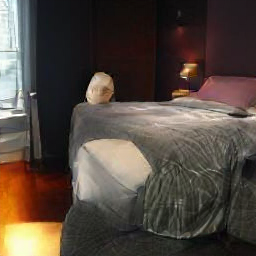} \\
    % Row 7 (48 to 55)
    \includegraphics[width=0.125\linewidth]{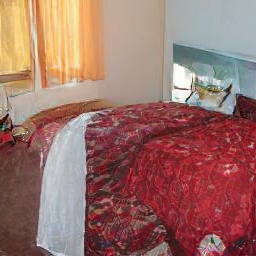} &
    \includegraphics[width=0.125\linewidth]{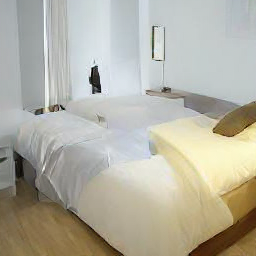} &
    \includegraphics[width=0.125\linewidth]{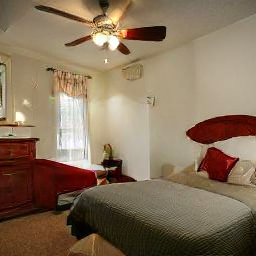} &
    \includegraphics[width=0.125\linewidth]{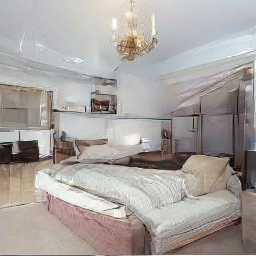} &
    \includegraphics[width=0.125\linewidth]{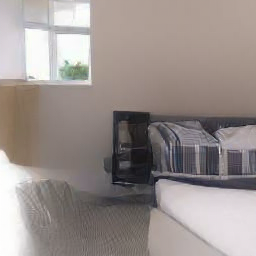} &
    \includegraphics[width=0.125\linewidth]{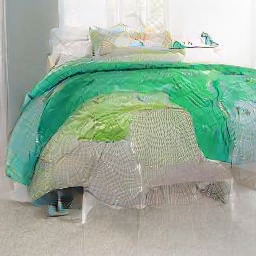} &
    \includegraphics[width=0.125\linewidth]{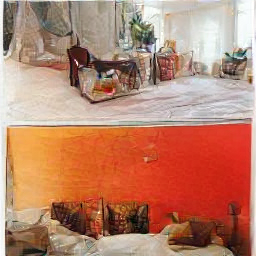} &
    \includegraphics[width=0.125\linewidth]{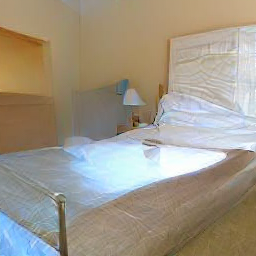} \\
    % Row 8 (56 to 63)
    \includegraphics[width=0.125\linewidth]{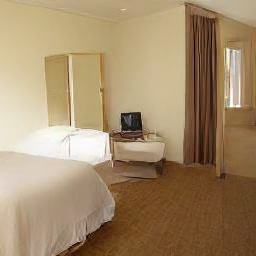} &
    \includegraphics[width=0.125\linewidth]{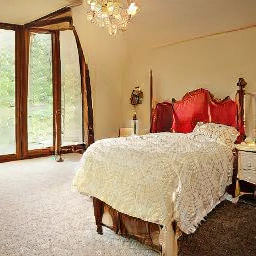} &
    \includegraphics[width=0.125\linewidth]{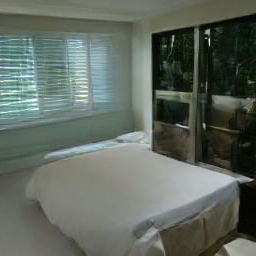} &
    \includegraphics[width=0.125\linewidth]{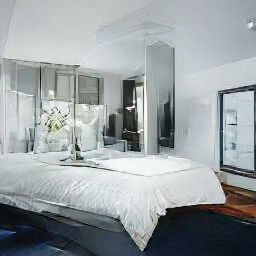} &
    \includegraphics[width=0.125\linewidth]{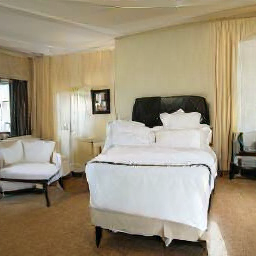} &
    \includegraphics[width=0.125\linewidth]{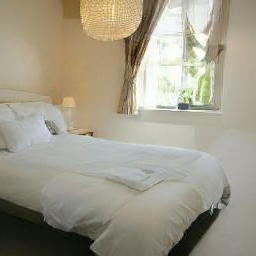} &
    \includegraphics[width=0.125\linewidth]{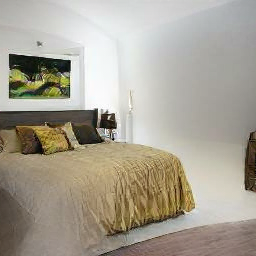} &
    \includegraphics[width=0.125\linewidth]{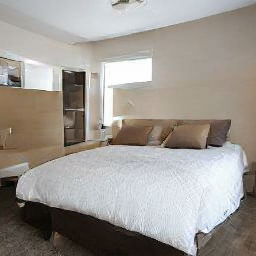}
\end{tabular}
\caption{Uncurated samples generated by PC-VAE model trained on \textbf{LSUN Bedroom}. Samples are drawn randomly without cherry-picking or rejection sampling.}
\label{fig:lsun_bedroom_grid}
\end{figure*}

\clearpage

\begin{figure*}[!ht]
\centering
\setlength{\tabcolsep}{0pt} % Remove horizontal space between columns
\renewcommand{\arraystretch}{0} % Remove vertical space between rows

\begin{tabular}{*{8}{c}}
    % Row 1 (00 to 07)
    \includegraphics[width=0.125\linewidth]{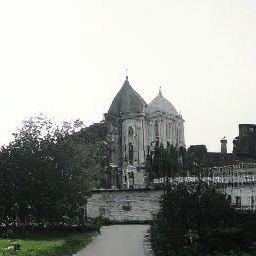} &
    \includegraphics[width=0.125\linewidth]{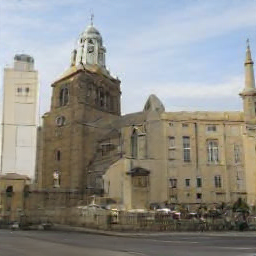} &
    \includegraphics[width=0.125\linewidth]{images/lsun_church/lsun_church_gen1.png} &
    \includegraphics[width=0.125\linewidth]{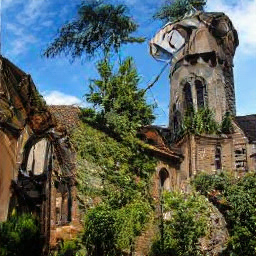} &
    \includegraphics[width=0.125\linewidth]{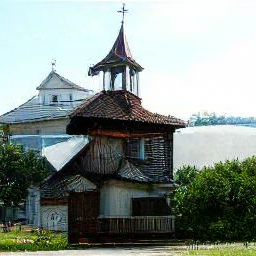} &
    \includegraphics[width=0.125\linewidth]{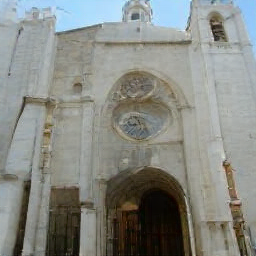} &
    \includegraphics[width=0.125\linewidth]{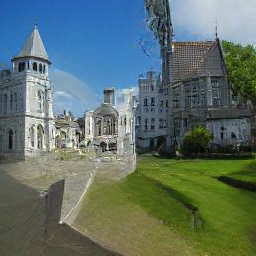} &
    \includegraphics[width=0.125\linewidth]{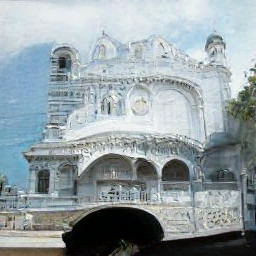} \\
    % Row 2 (08 to 15)
    \includegraphics[width=0.125\linewidth]{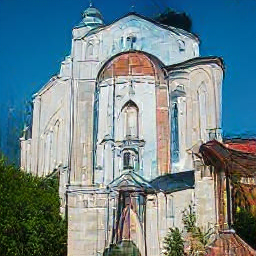} &
    \includegraphics[width=0.125\linewidth]{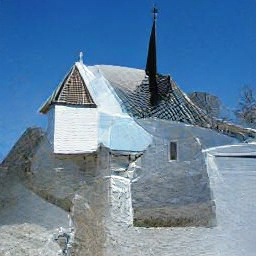} &
    \includegraphics[width=0.125\linewidth]{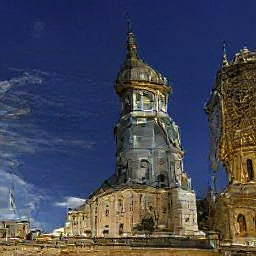} &
    \includegraphics[width=0.125\linewidth]{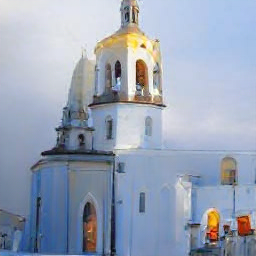} &
    \includegraphics[width=0.125\linewidth]{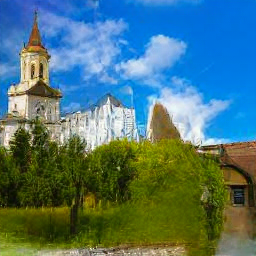} &
    \includegraphics[width=0.125\linewidth]{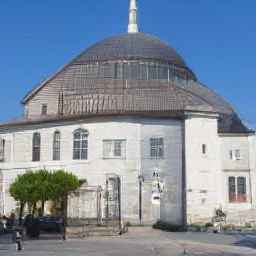} &
    \includegraphics[width=0.125\linewidth]{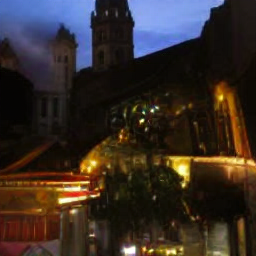} &
    \includegraphics[width=0.125\linewidth]{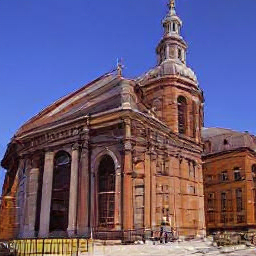} \\
    % Row 3 (16 to 23)
    \includegraphics[width=0.125\linewidth]{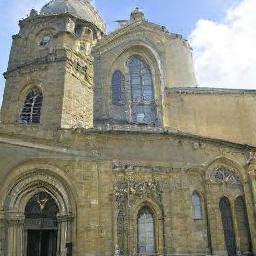} &
    \includegraphics[width=0.125\linewidth]{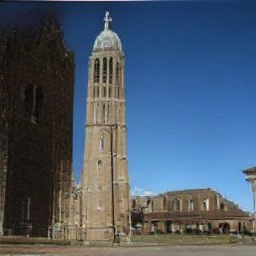} &
    \includegraphics[width=0.125\linewidth]{images/lsun_church/lsun_church_gen2.png} &
    \includegraphics[width=0.125\linewidth]{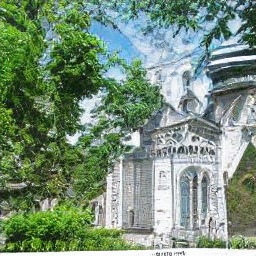} &
    \includegraphics[width=0.125\linewidth]{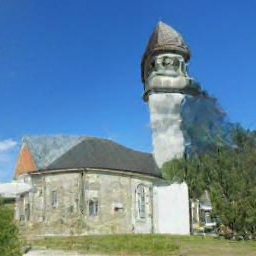} &
    \includegraphics[width=0.125\linewidth]{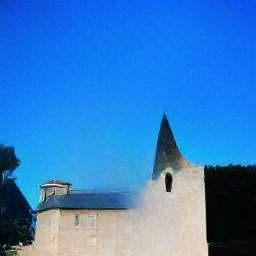} &
    \includegraphics[width=0.125\linewidth]{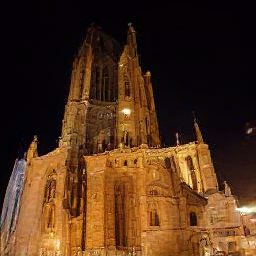} &
    \includegraphics[width=0.125\linewidth]{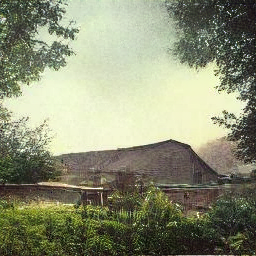} \\
    % Row 4 (24 to 31)
    \includegraphics[width=0.125\linewidth]{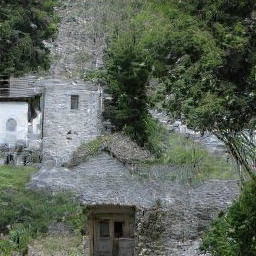} &
    \includegraphics[width=0.125\linewidth]{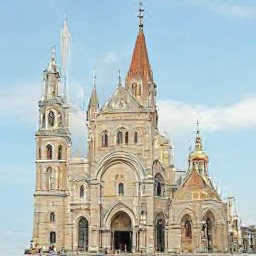} &
    \includegraphics[width=0.125\linewidth]{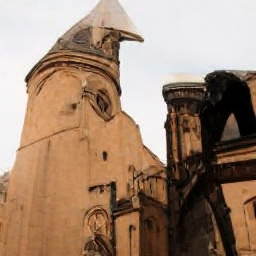} &
    \includegraphics[width=0.125\linewidth]{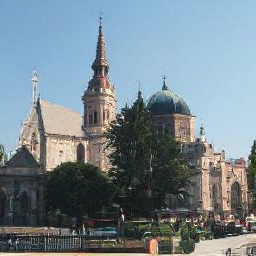} &
    \includegraphics[width=0.125\linewidth]{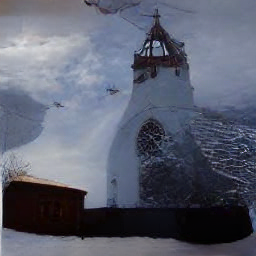} &
    \includegraphics[width=0.125\linewidth]{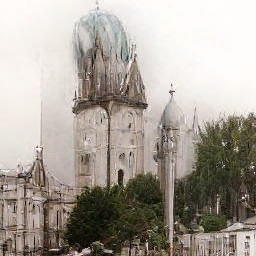} &
    \includegraphics[width=0.125\linewidth]{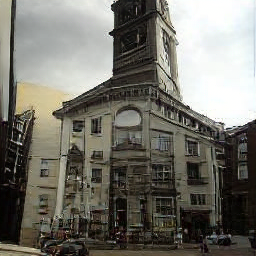} &
    \includegraphics[width=0.125\linewidth]{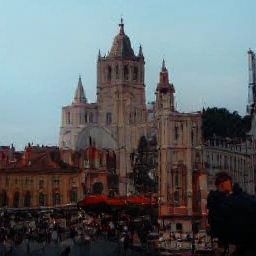} \\
    % Row 5 (32 to 39)
    \includegraphics[width=0.125\linewidth]{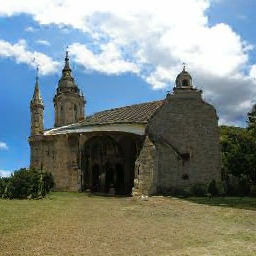} &
    \includegraphics[width=0.125\linewidth]{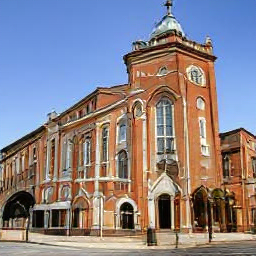} &
    \includegraphics[width=0.125\linewidth]{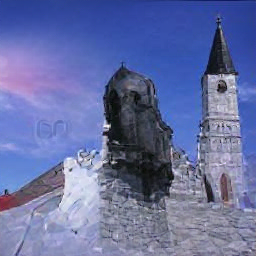} &
    \includegraphics[width=0.125\linewidth]{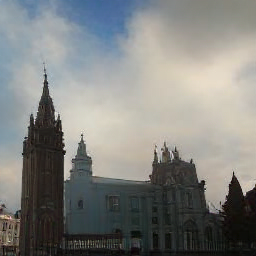} &
    \includegraphics[width=0.125\linewidth]{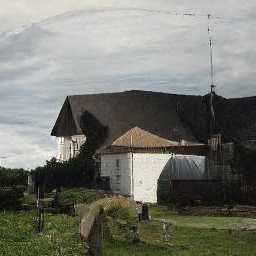} &
    \includegraphics[width=0.125\linewidth]{images/lsun_church/lsun_church_gen3.png} &
    \includegraphics[width=0.125\linewidth]{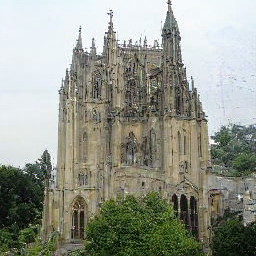} &
    \includegraphics[width=0.125\linewidth]{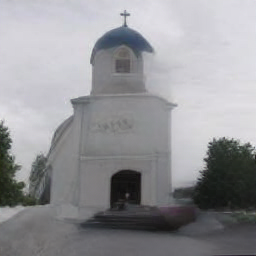} \\
    % Row 6 (40 to 47)
    \includegraphics[width=0.125\linewidth]{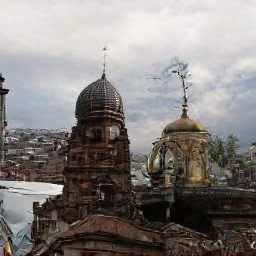} &
    \includegraphics[width=0.125\linewidth]{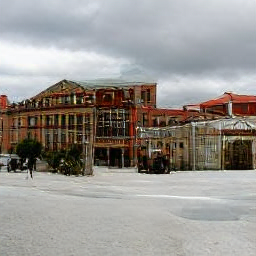} &
    \includegraphics[width=0.125\linewidth]{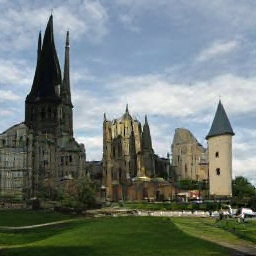} &
    \includegraphics[width=0.125\linewidth]{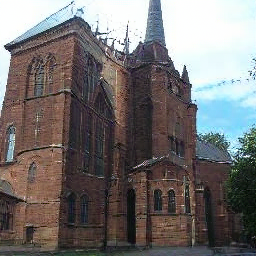} &
    \includegraphics[width=0.125\linewidth]{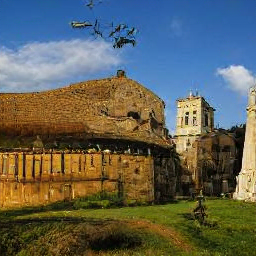} &
    \includegraphics[width=0.125\linewidth]{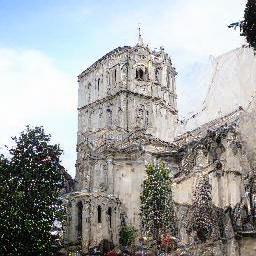} &
    \includegraphics[width=0.125\linewidth]{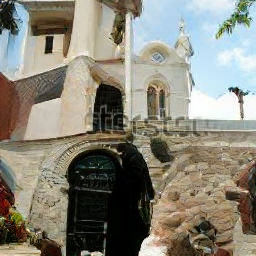} &
    \includegraphics[width=0.125\linewidth]{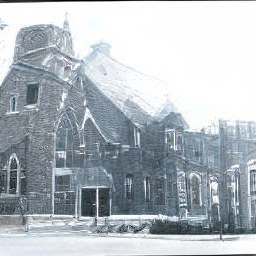} \\
    % Row 7 (48 to 55)
    \includegraphics[width=0.125\linewidth]{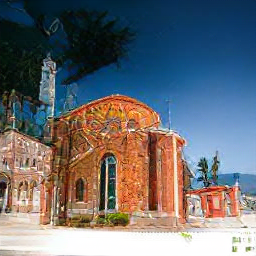} &
    \includegraphics[width=0.125\linewidth]{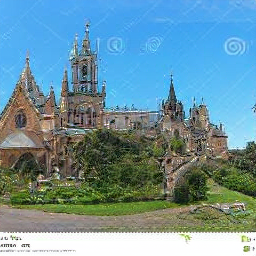} &
    \includegraphics[width=0.125\linewidth]{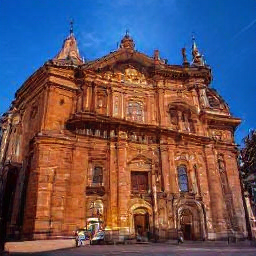} &
    \includegraphics[width=0.125\linewidth]{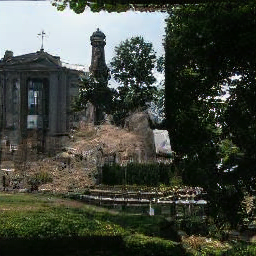} &
    \includegraphics[width=0.125\linewidth]{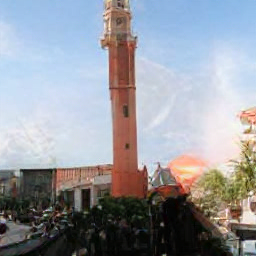} &
    \includegraphics[width=0.125\linewidth]{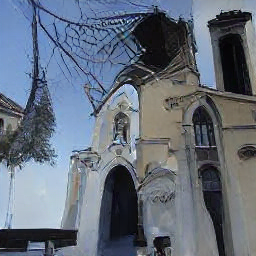} &
    \includegraphics[width=0.125\linewidth]{images/lsun_church/lsun_church_gen4.png} &
    \includegraphics[width=0.125\linewidth]{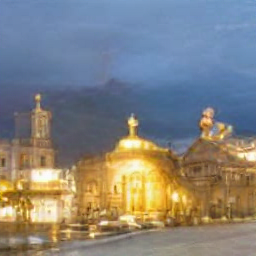} \\
    % Row 8 (56 to 63)
    \includegraphics[width=0.125\linewidth]{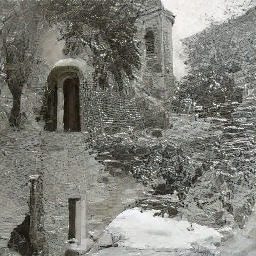} &
    \includegraphics[width=0.125\linewidth]{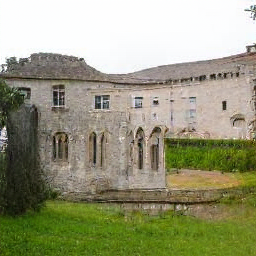} &
    \includegraphics[width=0.125\linewidth]{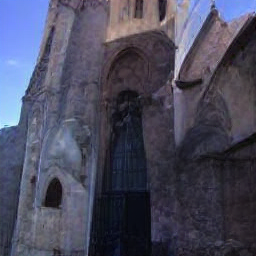} &
    \includegraphics[width=0.125\linewidth]{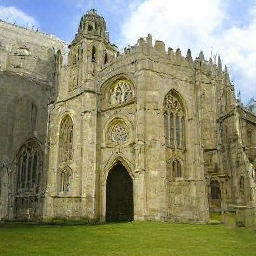} &
    \includegraphics[width=0.125\linewidth]{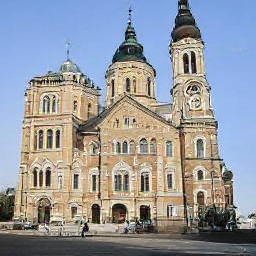} &
    \includegraphics[width=0.125\linewidth]{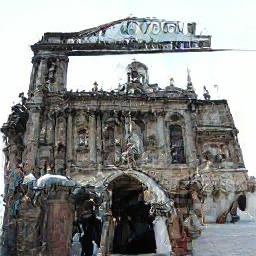} &
    \includegraphics[width=0.125\linewidth]{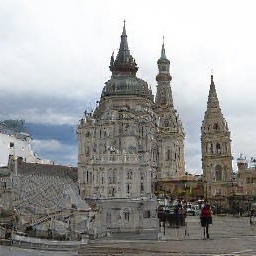} &
    \includegraphics[width=0.125\linewidth]{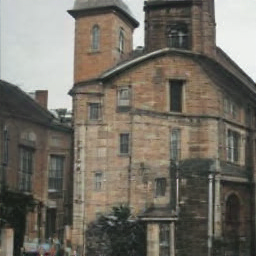}
\end{tabular}
\caption{Uncurated samples generated by PC-VAE model trained on \textbf{LSUN Church}. Samples are drawn randomly without cherry-picking or rejection sampling.}
\label{fig:lsun_church_grid}
\end{figure*}

\section{Lean Certification for Proofs of the Theorems}
\label{app:lean-certification}

Formal proofs of Theorems~\ref{thm:convergence_to_gaussian},~\ref{thm:picard_convergence} and \ref{thm:robustness}
in Lean~4 (based on the proof strategies in the paper), together with instructions for verifying them, are available
in our \href{https://github.com/Sai-Sanjay-Narayanan-UT/PCVAELean}{\textcolor{cyan}{GitHub repository}}.
\end{document}